%% file: main.tex
\documentclass{article}
\ifdefined\XeTeXversion\else\pdfoutput=1\fi

\usepackage[T1]{fontenc}
\usepackage[expansion=false]{microtype}
\usepackage{graphicx}
\usepackage{subcaption}
\usepackage{booktabs}
\usepackage{multirow}
\usepackage{xcolor}
\usepackage{colortbl}
\definecolor{solverOurs}{HTML}{FDEEEF}
\definecolor{solverApp}{HTML}{E1EFD9}
\definecolor{hdBest}{HTML}{FCE4E4}
\definecolor{hdSecond}{HTML}{E3F1FD}
\definecolor{hdHeader}{HTML}{EEF0F4}
\newcommand{\bestcell}[1]{\cellcolor{hdBest}{\boldmath\textbf{#1}}}
\newcommand{\secondcell}[1]{\cellcolor{hdSecond}#1}
\newcommand{\badgebest}[1]{\begingroup\setlength{\fboxsep}{1.2pt}\colorbox{hdBest}{\textbf{#1}}\endgroup}
\newcommand{\badgesecond}[1]{\begingroup\setlength{\fboxsep}{1.2pt}\colorbox{hdSecond}{#1}\endgroup}
\usepackage{enumitem}
\usepackage[colorlinks=true, citecolor=blue!65!black, linkcolor=blue!65!black, urlcolor=blue!65!black]{hyperref}

\usepackage[preprint]{icml2027}
\makeatletter
\renewcommand{\ICML@preprint}{\textit{Preprint.}}
\def\toptitlebar{\hrule height1pt \vskip .14in}
\def\bottomtitlebar{\vskip .14in \hrule height1pt \vskip .13in}
\makeatother
\hypersetup{pdfsubject={Preprint}}

\usepackage{amsmath}
\usepackage{amssymb}
\usepackage{mathtools}
\usepackage{amsthm}
\allowdisplaybreaks[2]
\theoremstyle{plain}
\newtheorem{theorem}{Theorem}[section]
\newtheorem{proposition}[theorem]{Proposition}
\newtheorem{lemma}[theorem]{Lemma}

\theoremstyle{definition}

\theoremstyle{remark}

\setlist[itemize]{leftmargin=1.2em,itemsep=0.5pt,topsep=1.5pt,beginpenalty=50}
\setlist[enumerate]{leftmargin=1.35em,itemsep=0.5pt,topsep=1.5pt,beginpenalty=50}
\makeatletter
\g@addto@macro\normalsize{%
  \setlength{\abovedisplayskip}{3.6pt plus 0.3pt minus 0.8pt}%
  \setlength{\belowdisplayskip}{3.6pt plus 0.3pt minus 0.8pt}%
  \setlength{\abovedisplayshortskip}{1.8pt plus 0.2pt minus 0.6pt}%
  \setlength{\belowdisplayshortskip}{2.4pt plus 0.3pt minus 0.6pt}%
}
\makeatother

\icmltitlerunning{\smash{Keep What You Know, Fix As You Go: Evolving VLA Models Beyond Demonstrations}}

\begin{document}

\twocolumn[
  \icmltitle{Keep What You Know, Fix As You Go:\texorpdfstring{\\}{ }Evolving Vision-Language-Action Models Beyond Demonstrations}

  \icmlsetsymbol{corr}{$\dagger$}

  \begin{icmlauthorlist}
    \icmlauthor{Mingxi Jiang}{zjui}
    \icmlauthor{Zikang Chen}{thu}
    \icmlauthor{Xinran Yu}{hzau}
    \icmlauthor{Yasutaka Narazaki}{zjui,corr}
    \icmlauthor{Ziying Song}{ntu,corr}
  \end{icmlauthorlist}

  \vskip 0.03in
  {\centering\scriptsize\texttt{mingxi.26@intl.zju.edu.cn}\quad \texttt{chen-zk25@mails.tsinghua.edu.cn}\quad \texttt{2024307120017@webmail.hzau.edu.cn}\par
  \texttt{narazaki@intl.zju.edu.cn}\quad \texttt{ziying.song@ntu.edu.sg}\par}

  \icmlaffiliation{zjui}{Zhejiang University-University of Illinois Urbana-Champaign Institute, Zhejiang University, Haining, Zhejiang, China}
  \icmlaffiliation{thu}{Tsinghua University}
  \icmlaffiliation{hzau}{College of Engineering, Huazhong Agricultural University, Wuhan 430070, China}
  \icmlaffiliation{ntu}{School of Mechanical and Aerospace Engineering, Nanyang Technological University}

  \icmlcorrespondingauthor{Yasutaka Narazaki}{narazaki@intl.zju.edu.cn}
  \icmlcorrespondingauthor{Ziying Song}{ziying.song@ntu.edu.sg}
  \icmlkeywords{Vision-Language-Action Models, Recursive Self-Improvement, Flow Matching, Continual Robot Learning}

  \vskip 0.16in
]

\printAffiliationsAndNotice{\textsuperscript{$\dagger$}Corresponding authors. }

\input{sections/01_abstract_intro.tex}
\input{sections/02_related_work.tex}
\input{sections/02_preliminaries.tex}
\input{sections/03_method_theory.tex}
\input{sections/04_experiments.tex}
\input{sections/05_related_work_conclusion.tex}

\clearpage
\section*{Impact Statement}
This paper advances autonomous post-training for generalist Vision-Language-Action (VLA) robot policies using only verifiable binary task outcomes, without external Vision-Language Model verifiers or inference-time overhead ($1.0\times$ standalone deployment). Eliminating test-time VLM loops lowers energy consumption and control latency. All experiments are conducted in physics simulators (\textsc{MuJoCo} and \textsc{SAPIEN~3.0}). Deploying recursive self-improvement on physical hardware requires workspace safety barriers, joint velocity and force-torque limits, and emergency-stop supervision during autonomous practice.

\section*{AI Use Statement}
Large language model assistants were used solely for editorial proofreading, LaTeX formatting checks, and code-linting verification. All scientific hypotheses, mathematical proofs, experimental protocols, numerical results, and claims were designed, audited against raw artifacts, and verified by the authors, who take full responsibility for the paper.

\bibliography{references}
\bibliographystyle{icml2027}

\newpage
\appendix
\onecolumn
\raggedbottom
\setlength{\parskip}{3.2pt plus 0.6pt minus 0.4pt}
\input{sections/07_appendix_proofs.tex}
\input{sections/08_appendix_details.tex}

\end{document}

%% file: sections/01_abstract_intro.tex
\begin{abstract}
Self-training from verifiable outcome rewards has substantially improved the reasoning capabilities of large language models, yet directly applying this paradigm to recursive self-improvement (RSI) of generalist Vision-Language-Action (VLA) policies often induces performance degradation and skill forgetting.
We trace this collapse to two coupled mechanisms: binary outcomes confound valid prefixes with post-divergence errors, driving prefix erosion under clipped outcome-broadcast RL; meanwhile, self-collected wins skew toward easy tasks and bend shared velocity fields inside a single Action Expert.
We propose \textbf{\textsc{SOLVER}}, a scale-free framework updating a single Action-Expert LoRA from binary outcomes without test-time overhead by uniting divergence splitting with a proprioceptive gripper guard, competence-gated velocity anchoring under a Flow-ODE Gr\"onwall bound, and multi-anchor polar-cone dual-QP consolidation.
Across diverse VLA scales, manipulation suites, and zero-shot counterfactual transfer, \textsc{SOLVER} sustains monotonic recursive gains while curbing forgetting and compact-model collapse.
\end{abstract}

\vspace{-20.5pt}
\section{Introduction}
\label{sec:intro}

\begin{figure*}[t]
    \centering
    \includegraphics[width=\textwidth]{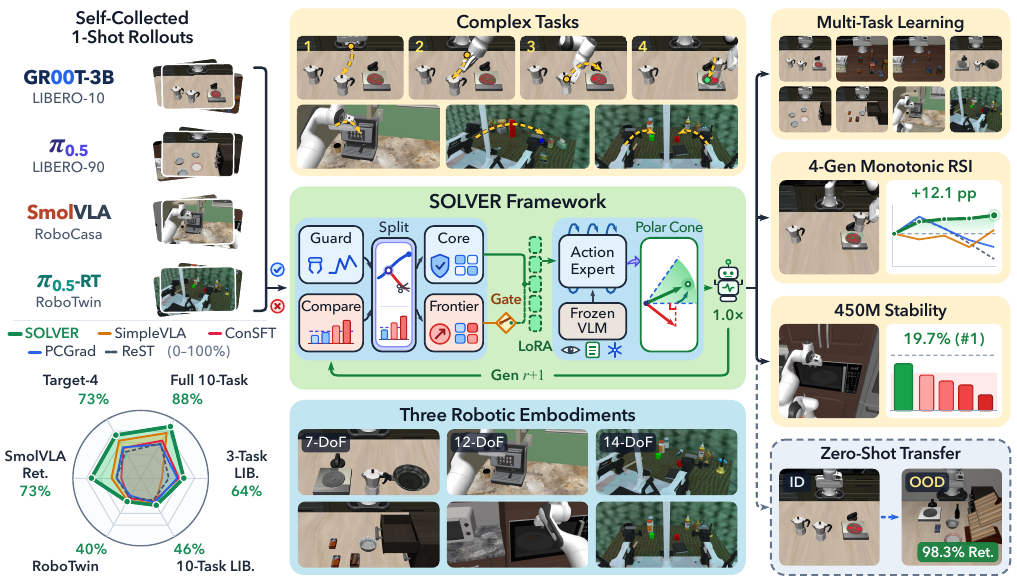}
    \vspace{-5.5pt}
    \caption{\textbf{Overview of \textsc{SOLVER} for $1$-shot self-collected VLA recursive self-improvement ($1.0\times$ inference).} Binary-outcome rollouts and a six-evaluation radar summary (unseen SR; \textsc{SmolVLA} Base retention; seeds per Tables~\ref{tab:cross_backbone_embodiment}--\ref{tab:libero_main_ablation}) (\textbf{Left}) pair with our three-stage closed-loop framework across $7$/$12$/$14$-DoF embodiments (\textbf{Center}) to sustain multi-generation gains, curb skill forgetting, and preserve zero-shot transfer across $450$M--$3.3$B backbones (\textbf{Right}).}
    \label{fig:teaser}
\end{figure*}

Self-training from verifiable outcome rewards has substantially improved the reasoning capabilities of large language models, yet directly applying this paradigm to recursive self-improvement (RSI) of generalist Vision-Language-Action (VLA) policies often induces performance degradation and skill forgetting~\citep{gulcehre2023rest,shao2024deepseekmath}.
Despite large-scale robotic corpora~\citep{oneill2024openx,walke2023bridgedatav2} and generalist VLAs~\citep{brohan2023rt1,brohan2023rt2,kim2024openvla,octo2024,huang2025otter,pertsch2025fast,liu2025rdt1b,black2024pi0,black2025pi05,bjorck2025groot,shukor2025smolvla}, pretrained policies still fail on $35\%\text{--}80\%$ of multi-stage, OOD, and bimanual tasks~\citep{liu2023libero,fei2025liberoplus,zhou2025liberopro,nasiriany2026robocasa365,chen2025robotwin2}.
Prior post-training relies on human interventions~\citep{ross2011dagger,liu2023sirius,shi2024yell,amin2025pi06}, VLM judges~\citep{kwok2025cover,dai2025racer}, process rewards~\citep{zhang2025rewind,liu2026lifelongrft}, video world models or transfer~\citep{jang2025dreamgen,zhu2025wmpo,yang2026rise,hui2026seeingrealism}, or retrieval~\citep{jang2026ravla}.
We study \emph{Embodied RSI} (Figure~\ref{fig:teaser}): evolving a VLA purely from self-collected binary-outcome rollouts at $1.0\times$ inference.

Unlike unverified model collapse~\citep{shumailov2024collapse,alemohammad2024mad}---where verification or archiving suffices---VLAs still degrade under physical verification and cumulative archiving: across \textsc{GR00T-3B}, $\pi_{0.5}$, and $450$M \textsc{SmolVLA}, positive self-training (\textsc{ReST}, \textsc{ReST+PCGrad}~\citep{yu2020pcgrad}, \textsc{ConSFT}~\citep{zhang2026consft}) and outcome-broadcast RL (\textsc{SimpleVLA-RL}~\citep{li2026simplevlarl,hu2026naturalcontinual}, \textsc{FPO}~\citep{mcallister2025fpo}, \textsc{Diffusion-DPO}~\citep{wallace2024diffusiondpo}) regress below $\theta_0$, wipe out core anchors, or collapse under tight capacity (Figure~\ref{fig:main_results}).
This stems from two coupled levels:
(1)~\textbf{Trajectory Level:} binary outcomes broadcast uniform credit across full rollouts---reinforcing hesitation on successes (while naive stall cuts mis-truncate Subgoal~$1$ grasps) and eroding shared prefixes on failures via \emph{shared-prefix clipping asymmetry} and a \emph{cross-generation reference-reset ratchet} (Propositions~\ref{prop:prefix_asymmetry}--\ref{prop:ratchet}); and
(2)~\textbf{Parameter Level:} self-collected wins skew toward easy tasks while sparse frontier wins inject variance, bending the shared velocity field $v_\theta$ inside one Action Expert as recursion depth ($R=4$), task count ($K=10$), or capacity ($450$M) tightens.\looseness=-1

We propose \textbf{\textsc{SOLVER}} (\textbf{S}elf-Improving \textbf{O}utcome-driven \textbf{L}anguage-\textbf{V}ision-Action \textbf{E}xpert \textbf{R}ecursion), a scale-free framework updating one Action-Expert LoRA~\citep{hu2022lora} at $1.0\times$ inference:
\begin{itemize}
    \item \textbf{Collapse Theory (Section~\ref{sec:preliminaries}):} Propositions~\ref{prop:prefix_asymmetry}--\ref{prop:ratchet} prove how clipping asymmetry and cross-generation reference resets compound shared-prefix erosion in outcome-broadcast RL.
    \item \textbf{\textsc{SOLVER} Framework (Section~\ref{sec:method}):} We unite dimensionless divergence splitting with a proprioceptive gripper guard, competence-gated ($\mathbb{I}_{\mathrm{exp}}=\mathbb{I}[\bar{p}_0\le\tfrac{1}{2}]$) $C_p$-admissible velocity anchoring (Proposition~\ref{prop:gronwall_tr}), and multi-anchor polar-cone dual-QP consolidation with a Lyapunov barrier (Proposition~\ref{prop:polar_cone}).
    \item \textbf{Cross-Scale Results (Section~\ref{sec:experiments}):} Across \textsc{GR00T-3B}, $\pi_{0.5}$, and $450$M \textsc{SmolVLA} vs.\ seven baselines, \textsc{SOLVER} sustains monotonic $4$-gen \textsc{GR00T-3B} gains ($\mathbf{73.33\%}$; $\mathbf{88.00\%}$ full $10$-task Seed-$1$ [S1], $\mathbf{5.17\%}$ fgt.), leads $3$-seed ($3$s) \textsc{LIBERO} ($\mathbf{63.75\%}$ / $\mathbf{46.21\%}$), \textsc{RoboTwin~2.0} ($\mathbf{40.00\%}$ S1; $36.67\%$ $3$s), \textsc{SmolVLA} ($\mathbf{19.72\%}$), and $10$-task zero-shot \textsc{LIBERO-PRO} ($\mathbf{45.83\%}$, $\mathbf{98.31\%}$ ret.).
\end{itemize}

%% file: sections/02_related_work.tex
\vspace{-2.5pt}
\section{Related Work}
\label{sec:related_work}

\noindent\textbf{Generalist VLAs, Embodied Reasoning, and Adaptation.}
Recent VLAs advance visual-language alignment, spatial/latent action tokenization, and diffusion decoding~\citep{huang2025otter,qu2025spatialvla,bu2025univla,pertsch2025fast,liang2026discretediffusionvla,liu2025rdt1b,kim2025openvlaoft}, alongside explicit textual or visual Chain-of-Thought~\citep{zawalski2025ecot,wen2025diffusionvla,zhao2025cotvla,shou2026halo}, continuous latent reasoning with early exit~\citep{bai2026laravla,lei2026avavla}, future-oriented token adaptation~\citep{nguyen2026foca}, and sim-to-real video augmentation~\citep{hui2026seeingrealism}.
These advances target representation, data synthesis, or inference-time reasoning, whereas \textsc{SOLVER} addresses multi-generation closed-loop weight evolution purely from binary outcomes without external verifiers at $1.0\times$ base latency.

\noindent\textbf{Embodied RSI, Failure Credit, and Continual Optimization.}
Embodied self-improvement spans code evolution over frozen motor weights~\citep{wang2026pyruareal}, video world-model flywheels~\citep{jang2025dreamgen,zhu2025wmpo,yang2026rise}, episodic self-training~\citep{bousmalis2024robocat,gulcehre2023rest,ghosh2021learning,zhou2024soar,zhang2024grape}, and policy-weight RL via flow RL~\citep{zhang2025reinflow,li2026rfm,gao2026entropyfm}, latent/residual steering~\citep{xiao2025pld,wagenmaker2025dsrl}, advantage conditioning~\citep{amin2025pi06}, continual RL~\citep{hu2026naturalcontinual,liu2026lifelongrft,kim2026accrue}, or clipped outcome surrogates~\citep{mcallister2025fpo,li2026simplevlarl,tan2025riptvla,shao2024deepseekmath,wallace2024diffusiondpo}---where uniform trajectory-level negative updates trigger the prefix ratchet proved in Section~\ref{sec:preliminaries} (Propositions~\ref{prop:prefix_asymmetry}--\ref{prop:ratchet}).
Unlike external failure supervision~\citep{dai2025racer,zhang2025rewind,liu2023sirius,ross2011dagger,shi2024yell,kwok2025cover}, gradient surgery~\citep{yu2020pcgrad,liu2021cagrad,lopezpaz2017gem,chaudhry2019agem,saha2021gpm}, weight/bridge priors~\citep{li2018l2sp,zhang2026consft,zhong2026resvla}, or test-time retrieval~\citep{jang2026ravla}, \textsc{SOLVER} localizes post-divergence failure credit from proprioception alone and consolidates multi-task updates via an $M$-anchor velocity polar cone with a dissipative Lyapunov barrier (Section~\ref{sec:method}; Appendix~\ref{app:extended_related}).

%% file: sections/02_preliminaries.tex
\vspace{-2.0pt}
\section{Problem Formulation and Diagnosis}
\label{sec:preliminaries}

\noindent\textbf{Multi-Task Embodied RSI Protocol.}
Each task $g \in \mathcal{G}$ specifies initial distribution $\rho_g$ and instruction $\ell_g$; every rollout $\tau = \{(s_t, a_t)\}_{t=0}^{L-1}$ observes only binary outcome $R(\tau) \in \{0, 1\}$ within horizon $T_{\max}$.
From pretrained $\theta_0$, generation $r \in \{1,\dots,R\}$ executes $1$-shot practice rollouts over $\mathcal{S}_g^{\mathrm{prac}}$ under equal budget $B_r = \sum_g |\mathcal{S}_g^{\mathrm{prac}}|$, partitioning into $\mathcal{D}_{r,g}^+, \mathcal{D}_{r,g}^-$.
Checkpoints $\theta_r$ deploy at $1.0\times$ inference on disjoint unseen seeds $\mathcal{S}_g^{\mathrm{test}}$ under SHA-$256$-paired Common-Random-Numbers (CRN) noise.
We report \textbf{unseen success rate (SR)} and paired \textbf{skill forgetting}: $\mathrm{Fgt}_{\mathrm{base}} = \Pr[\text{fail at }\theta_r \mid \text{succeed at }\theta_0]$ and $\mathrm{Fgt}_{1\to 2} = \Pr[\text{fail at }\theta_2 \mid \text{succeed at }\theta_1]$.\looseness=-1

\noindent\textbf{Continuous Action-Chunk Flow-Matching VLAs.}
Flow- and diffusion-based VLAs~\citep{lipman2023flow,black2024pi0,black2025pi05,bjorck2025groot,shukor2025smolvla,chi2023diffusion} map $s_t = (I_t^{(1:V)}, q_t, \ell_g)$ and noise $\xi \sim \mathcal{N}(0, I_{H \times d_{\max}})$ to $H$-step chunks $A_t \in \mathbb{R}^{H \times d_{\max}}$ via velocity field $v_\theta(x_u, u \mid s_t)$ over $u \in [0, 1]$ (backward flow $u=1\to 0$; forward-time \textsc{GR00T-3B} reflects $u'=1-u$, Appendix~\ref{app:proof_gronwall}):
\begin{equation}
\label{eq:linear_flow_path}
x_u = u\,\xi + (1 - u)\,A_t, \qquad \nu_u(A_t, \xi) = \xi - A_t,
\end{equation}
sampled under $p_{\mathrm{Beta}} = 0.001 + 0.999\,\mathrm{Beta}(1.5, 1.0)$ (and $p_{\mathrm{unif}} = \mathrm{Unif}(0.001, 0.999)$ for PyTorch negative/Phase-II anchoring; Appendices~\ref{app:proof_gronwall} and~\ref{app:proof_assumptions}).
Over active channels $\mathcal{I}_{\mathrm{act}}$ ($|\mathcal{I}_{\mathrm{act}}|\in\{7, 12, 14\}\le d_{\max}$) and valid mask $m_{t,h} \in \{0,1\}$, masked conditional flow matching (CFM) is
\begin{multline}
\label{eq:masked_cfm}
\ell_{\mathrm{CFM}}(\theta; s_t, A_t) = \mathbb{E}_{u, \xi}\!\Bigg[\frac{1}{\max\!\big(1, |\mathcal{I}_{\mathrm{act}}|\sum_{h=0}^{H-1} m_{t,h}\big)}\\
\times \sum_{h=0}^{H-1}\sum_{j \in \mathcal{I}_{\mathrm{act}}} m_{t,h}\big(v_\theta(x_u, u \mid s_t)_{h,j} - \nu_{u,h,j}\big)^2\Bigg].
\end{multline}
At inference, $\hat{A}_\theta(s_t, \xi)$ integrates $N_{\mathrm{ODE}} \in \{4, 10\}$ Euler steps and executes $K_{\mathrm{rep}} \le H$ actions before replanning; all compared methods share identical FP32 Action-Expert LoRA placement, active-DoF masking, and hygiene controls (Appendix~\ref{app:baseline_table_sec}, Table~\ref{tab:app_baselines}).\looseness=-1

\noindent\textbf{Shared-Prefix Clipping Asymmetry and Reference-Reset Ratchet.}
Without tractable log-densities, outcome RL (\textsc{FPO}~\citep{mcallister2025fpo}, \textsc{SimpleVLA-RL}~\citep{li2026simplevlarl,hu2026naturalcontinual}) substitutes a clipped CFM loss-reduction ratio against frozen $\theta_{\mathrm{ref}}$ ($\tau_r > 0$, shared $(u, \xi)$),
\begin{equation}
\label{eq:cfm_ratio}
r_\theta(s,A) \triangleq \exp\!\Big(\mathrm{clip}\!\big(\tfrac{\ell_{\mathrm{CFM}}(\theta_{\mathrm{ref}})-\ell_{\mathrm{CFM}}(\theta)}{\tau_r}, -2, 2\big)\Big),
\end{equation}
broadcasting $A_g^+ = \sqrt{(1-\hat{p}_g)/\hat{p}_g} > 0$ and $A_g^- = -\sqrt{\hat{p}_g/(1-\hat{p}_g)} < 0$ uniformly across all steps even when failures share valid approaches or Subgoal~$1$ with successes.

\begin{proposition}[Shared-Prefix Clipping Asymmetry]
\label{prop:prefix_asymmetry}
Let $\mu_{\mathrm{pre}}$ be a shared pre-divergence distribution visited by $\mathcal{D}_{r,g}^+$ (frequency $\hat{p}_g \in (0, 1)$, advantage $A_g^+$) and $\mathcal{D}_{r,g}^-$ ($1-\hat{p}_g$, $A_g^-$).
Under $J_{\mathrm{clip}}(\theta; s, A, A_g) = \min\!\big(r_\theta A_g,\, \mathrm{clip}(r_\theta, 1-\varepsilon, 1+\varepsilon) A_g\big)$ with $\varepsilon \in (0, 1 - e^{-2})$ and $r_\theta \in (e^{-2}, e^2)$:
\begin{enumerate}
    \item \emph{(Neutral Band \& Lower Guard)} On $(1-\varepsilon, 1+\varepsilon)$, $\hat{p}_g A_g^+ + (1-\hat{p}_g) A_g^- = 0$ cancels expected gradients; on $(e^{-2}, 1-\varepsilon)$ under exact $\mu_{\mathrm{pre}}$, negative clipping yields restoring gradient $+\sqrt{\hat{p}_g(1-\hat{p}_g)}\,\nabla_\theta r_\theta$.
    \item \emph{(Upper Clipping Asymmetry)} Whenever prefix fit enters $r_\theta(s, A) \in (1+\varepsilon, e^2)$, $\nabla_\theta J_{\mathrm{clip}}^+ = 0$ while $J_{\mathrm{clip}}^- = r_\theta A_g^-$ stays unclipped:
    \begin{multline}
    \label{eq:asymmetry_grad}
    \nabla_\theta\!\big[\hat{p}_g J_{\mathrm{clip}}^+ + (1-\hat{p}_g) J_{\mathrm{clip}}^-\big] =\\
    -\sqrt{\hat{p}_g(1-\hat{p}_g)}\,\nabla_\theta r_\theta(s, A).
    \end{multline}
    Ascending $J_{\mathrm{clip}}$ raises shared-prefix $\ell_{\mathrm{CFM}}$ for $r_\theta > 1+\varepsilon$ (peaking at $\hat{p}_g = \tfrac{1}{2}$), capping fit at $1+\varepsilon$.
\end{enumerate}
\end{proposition}

\begin{proposition}[Cross-Generation Reference-Reset Ratchet]
\label{prop:ratchet}
Suppose $\tau_r > 0$, $\varepsilon \in (0, 1 - e^{-2})$, and each generation $k \in \{1,\dots,R\}$ resets $\theta_{\mathrm{ref}}^{(k)} = \theta_{k-1}$ in Eq.~\eqref{eq:cfm_ratio}.
If a valid pre-divergence pair $(s, A)$ faces empirical negative excess each round (support mismatch $(s, A) \in \mathrm{supp}(\mathcal{D}_{k,g}^{-,\mathrm{pre}}) \setminus \mathrm{supp}(\mathcal{A}_{k,g})$ [or $\mathcal{D}_{k,g}^+$; Section~\ref{sec:detour_archive}] or trailing negative minibatches after saturation at $1+\varepsilon$) driving $r_{\theta_k}^{(k)}(s, A) = 1 - \delta_k$ ($\delta_k \in (0, \varepsilon]$), resetting $\theta_{\mathrm{ref}}^{(k+1)} \leftarrow \theta_k$ re-centers $r_{\theta_k}^{(k+1)} \equiv 1$ at the degraded loss, compounding over $R$ rounds to
\begin{equation}
\label{eq:ratchet_bound}
\ell_{\mathrm{CFM}}(\theta_R; s, A) = \ell_{\mathrm{CFM}}(\theta_0; s, A) + \tau_r \sum_{k=1}^{R} \ln\!\big(\tfrac{1}{1 - \delta_k}\big).
\end{equation}
\end{proposition}
\noindent\emph{Intuition.} Once prefix fit hits $1+\varepsilon$, positive clipping halts reinforcement while later-failing rollouts still push that prefix down; resetting $\theta_{\mathrm{ref}}^{(k+1)}\leftarrow\theta_k$ locks in each round's erosion as a one-way ratchet, explaining the Gen-$2$ collapses of clipped \textsc{SimpleVLA-RL}/\textsc{FPO} (while unclipped \textsc{Diffusion-DPO} erodes shared prefixes in Gen~$1$; Appendices~\ref{app:proof_asymmetry}, \ref{app:failures}).\looseness=-1

\begin{figure*}[t]
    \centering
    \includegraphics[width=\textwidth]{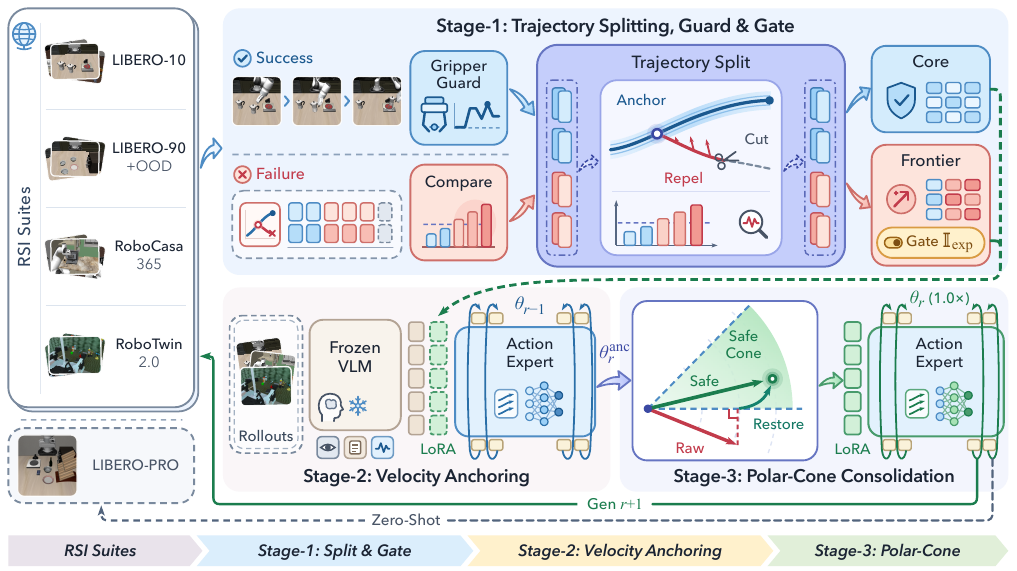}
    \caption{\textbf{The \textsc{SOLVER} closed-loop RSI architecture.} \textbf{Stage-1} applies a proprioceptive \emph{Gripper Guard} to successes (blue), splits failures (coral) into anchored prefixes, repelled divergence windows, and excised tails, and partitions tasks into \emph{Core} and \emph{Frontier} sets. \textbf{Stage-2} updates one Action-Expert LoRA under $C_p$-admissible velocity anchoring ($\to\theta_r^{\mathrm{anc}}$), and \textbf{Stage-3} projects frontier steps onto the multi-anchor polar cone with Lyapunov restoration ($\to\theta_r$, $1.0\times$ inference).}
    \label{fig:arch}
\end{figure*}

%% file: sections/03_method_theory.tex
\section{Methodology: \textsc{SOLVER}}
\label{sec:method}

\textsc{SOLVER} (Figure~\ref{fig:arch}, Algorithm~\ref{alg:solver}) resolves trajectory credit ambiguity and multi-task velocity drift via three scale-free operators (defaults and subroutines in Appendix~\ref{app:details}, Table~\ref{tab:solver_defaults}, Algorithm~\ref{alg:solver_full}).\looseness=-1

\subsection{Operator 1: Trajectory-Divergence Splitting and Causal Archiving}
\label{sec:detour_archive}

\noindent\textbf{Dimensionless Divergence Localization ($t_{\mathrm{div}}$).}
To eliminate shared-prefix asymmetry (Propositions~\ref{prop:prefix_asymmetry}--\ref{prop:ratchet}) without external judges, we localize where failure $\tau^- = \{q_t^-\}_{t=0}^{L^--1}$ departs from archived successes $\{\tau_i^+\}_{i=1}^{N_g^+}$ ($L_{\mathrm{ref}} = \min(L^-, L_{\mathrm{med}}^+)$) via standardized proprioception $\tilde{q} = q / \max(\sigma^+, 10^{-3})$ across $7$/$12$/$14$-DoF arms.
Over $t \in [0.08, 0.55]L_{\mathrm{ref}}$, $t_{\mathrm{div}}$ is the first of three consecutive steps where $d_t = \min_i \|\tilde{q}_t^- - \tilde{q}_{\min(t, L_i^+-1)}^{(i)}\|_2$ exceeds $\max(1.15\bar{\rho}_t, \mathrm{median}(\bar{\rho}), 0.35)$ ($\bar{\rho}_t$: intra-archive dispersion, Algorithm~\ref{alg:solver_full}).
Each failure splits into:
(1)~\emph{shared prefix} $\mathcal{D}_{r,g}^{-,\mathrm{pre}} = [0, c_{\mathrm{pre}})$ ($c_{\mathrm{pre}} = \max(t_{\mathrm{div}}, \lfloor 0.45 L_{\mathrm{ref}} \rfloor)$),
(2)~\emph{active error window} $\mathcal{D}_{r,g}^{-,\mathrm{fail}} = [t_{\mathrm{div}}, t_{\mathrm{end}})$ ($t_{\mathrm{end}} = \min(L^-, \lceil 1.60 L_{\mathrm{ref}} \rceil)$), and
(3)~\emph{excised tail} $[t_{\mathrm{end}}, L^-)$.
Core Anchors set $w_{\mathrm{rep}} \equiv 0$ ($|\mathcal{G}|>4$) and anchor $[0, c_{\mathrm{pre}})$, while Frontiers repel strictly on $[t_{\mathrm{div}}, t_{\mathrm{end}})$.\looseness=-1

\noindent\textbf{Gripper Causal-Chain Guard and Monotone Archive.}
On successes $\tau^+ \in \mathcal{D}_{r,g}^+$, we detect hesitation $t_{\mathrm{commit}}$ (Appendix~\ref{app:hyperparams}) and apply a \emph{gripper causal guard}: prefixes with $\ge 6$ closed frames or a grasp--release cycle mark valid Subgoal~$1$ grasps ($\omega_t \equiv 1$, $\mathbb{I}_{\mathrm{det}}=0$); only empty-handed hesitation ($\mathbb{I}_{\mathrm{det}}=1$) attenuates $t < t_{\mathrm{commit}}$ to $\epsilon_{\mathrm{pre}}$ with Legendre seam filtering (Lemma~\ref{lem:legendre_seam}).
Solved seeds enter the monotone Pareto-shortest archive $\mathcal{A}_{r,g}$ ($\mathrm{supp}(\mathcal{A}_{r,g}) \supseteq \mathrm{supp}(\mathcal{A}_{r-1,g})$) and retire from $\mathcal{D}_{r,g}^-$.\looseness=-1

\begin{figure*}[t]
    \centering
    \includegraphics[width=\textwidth]{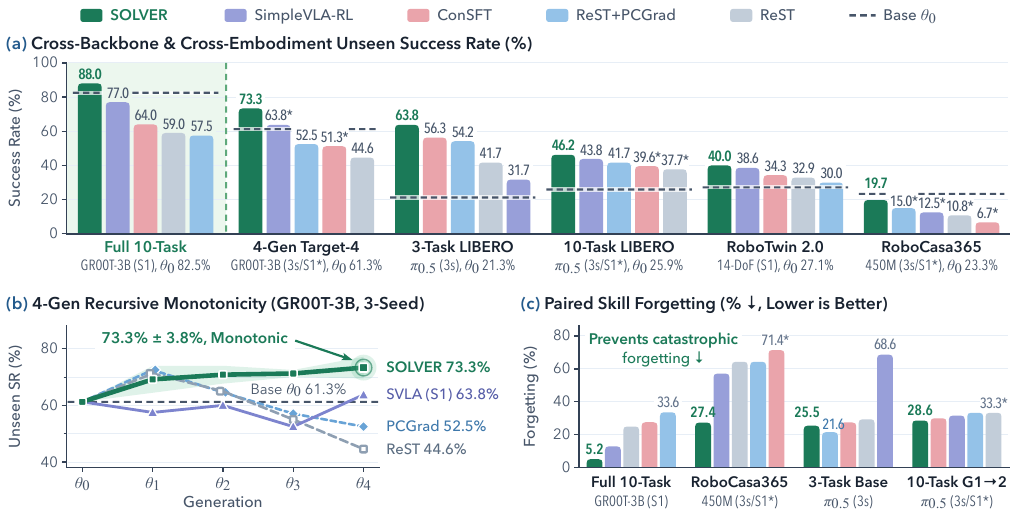}
    \caption{\textbf{\textsc{SOLVER} across backbones, embodiments, and $3$-seed RSI ($1.0\times$ inference).} \textbf{(a)}~Unseen SR across six RSI evaluations (dashed $\theta_0$; *~$=$~$1$-seed CRN; full seeds in Tables~\ref{tab:cross_backbone_embodiment}--\ref{tab:libero_main_ablation}): \#1 among RSI baselines in all six. \textbf{(b)}~$4$-gen \textsc{GR00T-3B} (\textsc{SOLVER} $3$s $\pm 1\,\mathrm{SD}$; S1 \textsc{SimpleVLA-RL}): monotonic $61.3\%\to\mathbf{73.3\%}$. \textbf{(c)}~Paired skill forgetting ($\downarrow$) across four suites.}
    \label{fig:main_results}
\end{figure*}

\subsection{Operator 2: Empirical-Bayes Partition and Velocity Trust-Region (TR)}
\label{sec:phase1_gronwall}

\noindent\textbf{Scale-Free Empirical-Bayes Partition.}
Because self-collected wins skew toward easy tasks while sparse frontiers add variance, adaptive weights derive from outcomes $(S_g, E_g)$, archive counts $N_g^+ = |\mathcal{A}_{r,g}|$ ($N_{\mathrm{tot}}^+ = \sum_g N_g^+$), detour fraction $f_{\mathrm{det}}(g)$, and generation $r$ (Table~\ref{tab:solver_defaults}):
\begin{align}
\label{eq:eb_stats}
\hat{p}_g &= \frac{S_g + 1}{E_g + 2}, \quad u_g = \frac{N_{\mathrm{task}}}{N_g^+ + N_{\mathrm{task}}}, \nonumber\\
s_{\mathrm{epi}} &= \frac{N_0}{N_{\mathrm{tot}}^+ + N_0}, \quad \gamma_r = \frac{r - 1}{r}.
\end{align}
With $A_g^+ = \mathrm{clip}(\sqrt{(1-\hat{p}_g)/\hat{p}_g}, a_{\min}, a_{\max})$, tasks partition into $\mathcal{G} = \mathcal{G}_{\mathrm{anc}} \sqcup \mathcal{G}_{\mathrm{front}}$ ($\rho_{\mathrm{anc}}=0.895$):
\begin{multline}
\label{eq:anchor_partition}
\mathcal{G}_{\mathrm{anc}} = \big\{g \in \mathcal{G} : N_g^+ \ge 2 \\
\land (\hat{p}_g \ge \rho_{\mathrm{anc}} \max_k \hat{p}_k \lor \hat{p}_g \ge \tfrac{2}{3})\big\},
\end{multline}
defaulting to $\arg\max_g \hat{p}_g$ if empty (releasing $\arg\min_g \hat{p}_g$ if all qualify).

\noindent\textbf{Base-Competence Gate, Objective, and Velocity TR.}
From generation-$1$ practice competence $\bar{p}_0 \triangleq |\mathcal{G}|^{-1}\sum_{g\in\mathcal{G}}\hat{p}_{0,g}$, $\mathbb{I}_{\mathrm{exp}} \triangleq \mathbb{I}[\bar{p}_0 \le \tfrac{1}{2}]$ separates under-solved exploration suites ($\mathbb{I}_{\mathrm{exp}}=1$: $\pi_{0.5}$ \textsc{LIBERO}, \textsc{RoboTwin~2.0}, \textsc{SmolVLA}) from majority-solved \textsc{GR00T-3B} ($\mathbb{I}_{\mathrm{exp}}=0$, $\bar{p}_0=0.607$).
With $J_{\mathrm{clip}}^+ \triangleq \min(r_\theta, 1+\varepsilon)A_g^+$, each task minimizes ($w_{\mathrm{ratio}} = 0.50\,\mathbb{I}_{\mathrm{exp}}$, $w_{\mathrm{cfm}} = 1 - 0.88\,\mathbb{I}_{\mathrm{exp}}$; $\omega_t$-weighted on $\mathcal{A}_{r,g}$):
\begin{equation}
\label{eq:pos_imp}
\mathcal{L}_{\mathrm{imp}}^+(\theta; g) = w_{\mathrm{cfm}}\mathbb{E}_{\mathcal{A}_{r,g}}[\ell_{\mathrm{CFM}}] - w_{\mathrm{ratio}}\mathbb{E}_{\mathcal{A}_{r,g}}[J_{\mathrm{clip}}^+].
\end{equation}
Core Anchors ($g \in \mathcal{G}_{\mathrm{anc}}$) anchor $\mathcal{A}_{r,g} \cup \mathcal{D}_{r,g}^{-,\mathrm{pre}}$ with $\lambda_{\mathrm{TR}}^+(g) = \min(\lambda_{\mathrm{cap}},\, \lambda_0 u_g^2 + \gamma_r(\lambda_c \hat{p}_g^2 + \lambda_{\mathrm{det}} f_{\mathrm{det}}(g)))$ (matched $\lambda_{\mathrm{TR}}^-$ in Eq.~\eqref{eq:app_lambda_neg}); Frontiers ($g \in \mathcal{G}_{\mathrm{front}}$) use epistemic shrinkage $\lambda_{\mathrm{TR}}^+(g) = \min(\lambda_{\mathrm{cap}},\, \mathbb{I}[r\ge 2 \lor N_{\mathrm{tot}}^+ \le N_0] \lambda_0 s_{\mathrm{epi}}^2 u_g^2)$ with gated post-divergence repulsion on $\mathcal{D}_{r,g}^{-,\mathrm{fail}}$:
\begin{gather}
\label{eq:fail_repulsion}
\mathcal{L}_{\mathrm{rep}}(\theta; g) = w_{\mathrm{rep}}(g)\,\mathbb{E}_{\mathcal{D}_{r,g}^{-,\mathrm{fail}}}\!\big[\rho_{\mathrm{rep}}(r_\theta)\big], \\
w_{\mathrm{rep}}(g) = \mathbb{I}_{\mathrm{exp}}\mathbb{I}_{g\in\mathcal{G}_{\mathrm{front}}}\!w_{\mathrm{neg}}\tfrac{N_g^+}{N_g^++1}\mathrm{clip}_{[a_{\min},a_{\max}]}\!\big(\!\sqrt{\tfrac{\hat{p}_g}{1-\hat{p}_g}}\big)\!. \nonumber
\end{gather}
With $w_{\mathrm{neg}} = 0.48$ and $\rho_{\mathrm{rep}}(r_\theta) = \max(r_\theta, 1-\varepsilon)$, Eq.~\eqref{eq:fail_repulsion} repels post-divergence errors when $\mathbb{I}_{\mathrm{exp}}=1$, while $\mathbb{I}_{\mathrm{exp}}=0$ runs pure-CFM consolidation (regime schedules, including compact $|\mathcal{G}|\le 4$, in Appendix~\ref{app:hyperparams}, Table~\ref{tab:solver_defaults}).

Velocity anchoring bounds masked drift $\Delta v_\theta \triangleq v_\theta - v_{\theta_{\mathrm{ref}}}$ ($Z_t \triangleq \max(1, |\mathcal{I}_{\mathrm{act}}|\sum_{h} m_{t,h})$) on batch $\mathcal{B}$ under $u \sim p$:
\begin{multline}
\label{eq:vel_tr}
\mathcal{R}_{\mathrm{vel}}(\theta; \mathcal{B}, p) \triangleq \mathbb{E}_{\mathcal{B},\, u \sim p,\, \xi}\!\Bigg[\frac{1}{Z_t}\\
\times \sum_{h=0}^{H-1}\sum_{j \in \mathcal{I}_{\mathrm{act}}} m_{t,h}\big(\Delta v_\theta(x_u, u \mid s_t)_{h,j}\big)^2\Bigg].
\end{multline}

\begin{proposition}[Flow-ODE Gr\"onwall Bound and Bridge Coupling]
\label{prop:gronwall_tr}
Suppose $x \mapsto v_\theta(x, u \mid s)$ and $v_{\theta_{\mathrm{ref}}}$ are locally $L_v$-Lipschitz along $x_u^{\mathrm{ref}}$ on $\mathcal{I}_{\mathrm{act}}$ for $u \in [0, 1]$ and $C_p \triangleq (\int_0^1 p(u)^{-1}du)^{1/2} < \infty$ ($C_p=1$ for $\mathrm{Unif}(0,1)$, $2/\sqrt{3}\approx 1.155$ for $\mathrm{Beta}(1.5,1.0)$; $u_0=10^{-3}$ shift/truncation adds $\mathcal{O}(u_0 e^{L_v})$, Appendix~\ref{app:proof_gronwall}).
For every $s \in \mathcal{A}_{r,g} \cup \mathcal{D}_{r,g}^{-,\mathrm{pre}}$ and shared $\xi$ (with $(\mathbb{E}[\|\Delta v_\theta\|_2^2])^{1/2} = \sqrt{H|\mathcal{I}_{\mathrm{act}}|}\,\mathcal{R}_{\mathrm{vel}}^{1/2}$ on full horizons),
\begin{multline}
\label{eq:gronwall_bound}
\big\|\hat{A}_\theta(s, \xi) - \hat{A}_{\theta_{\mathrm{ref}}}(s, \xi)\big\|_2 \\
\le C_p\, e^{L_v}\!\left(\mathbb{E}_{u \sim p}\!\big[\|\Delta v_\theta(x_u^{\mathrm{ref}}, u \mid s)\|_2^2\big]\right)^{\!1/2}\!\!.
\end{multline}
Replacing ODE marginal $q_u^{\mathrm{ref}}$ by bridge $p_u^{\mathrm{ref}}$ shifts $L^2(\xi)$ error by $\le 2 C_p e^{L_v} L_v (\mathbb{E}_{u\sim p}[W_2^2])^{1/2}$ ($0$ for straight flows); $N_{\mathrm{ODE}}$-step Euler holds with $(1+L_v/N_{\mathrm{ODE}})^{N_{\mathrm{ODE}}}\le e^{L_v}$.
\end{proposition}
\noindent\emph{Intuition.} Finite-$C_p$ velocity anchoring directly bounds integrated $H$-step action-chunk drift $\hat{A}_\theta(s,\xi)$, protecting both solved rollouts ($\mathcal{A}_{r,g}$) and shared failure prefixes ($\mathcal{D}_{r,g}^{-,\mathrm{pre}}$).
Phase~I minimizes $\mathcal{L}_g^{\mathrm{P1}} = \mathcal{L}_{\mathrm{imp}}^+ + \mathcal{L}_{\mathrm{rep}} + \lambda_{\mathrm{TR}}^+\mathcal{R}_{\mathrm{vel}}^+ + \lambda_{\mathrm{TR}}^-\mathcal{R}_{\mathrm{vel}}^-$ vs.\ $\theta_{r-1}$ (Gram \textsc{PCGrad}~\citep{yu2020pcgrad} for $|\mathcal{G}|\le 4$; $\tilde{\omega}_g \propto N_g^+/(N_g^+ + \kappa_{\mathrm{supp}})$ for $|\mathcal{G}|>4$), giving EMA anchor $\theta_r^{\mathrm{anc}}$.\looseness=-1

\begin{algorithm}[t]
  \caption{\textsc{SOLVER} (Generation $r \ge 1$)}
  \label{alg:solver}
  {\footnotesize
  \begin{algorithmic}[1]
    \STATE {\bfseries Input:} $\theta_{r-1}$, practice pools $\{\mathcal{S}_g^{\mathrm{prac}}\}$, archives $\{\mathcal{A}_{r-1,g}\}$ ($\mathcal{A}_{0,g}=\emptyset$).
    \STATE Collect $1$-shot rollouts $\to \mathcal{D}_{r,g}^+, \mathcal{D}_{r,g}^-$ by $R(\tau)\in\{0,1\}$.
    \STATE Guard successes, update $\mathcal{A}_{r,g}$; split $\mathcal{D}_{r,g}^-$ at $t_{\mathrm{div}}$ into $\mathcal{D}^{-,\mathrm{pre}}, \mathcal{D}^{-,\mathrm{fail}}$, excised tail (Alg.~\ref{alg:solver_full}).
    \STATE Compute EB stats (Eq.~\eqref{eq:eb_stats}), $\mathbb{I}_{\mathrm{exp}}$, $\mathcal{G}_{\mathrm{anc}}\sqcup\mathcal{G}_{\mathrm{front}}$ (Eq.~\eqref{eq:anchor_partition}), and $w_{\mathrm{rep}}$ (Eq.~\eqref{eq:fail_repulsion}).
    \STATE \textbf{Phase I:} Minimize $\mathcal{L}_g^{\mathrm{P1}}$ vs.\ $\theta_{r-1}$ with $C_p$-TR (Eq.~\eqref{eq:vel_tr}) $\to$ EMA anchor $\theta_r^{\mathrm{anc}}$.
    \STATE \textbf{Phase II:} Solve $M\times M$ dual QP (Eq.~\eqref{eq:polar_cone_qp}) from $\theta_r^{\mathrm{anc}}$; step $-\tilde{g}_{\mathrm{step}} = -(g_{\mathrm{pos}}^\perp + \eta_{\mathrm{null}}\bar{g}_{\mathrm{null}})$ $\to$ $1.0\times$ LoRA $\theta_r$.
  \end{algorithmic}}
\end{algorithm}

\input{tables/tab2_cross_embodiment.tex}

\subsection{Operator 3: Multi-Anchor Polar-Cone QP}
\label{sec:phase2_nullspace}

To keep frontier updates from bending mastered skills after Phase~I, Phase~II starts at $\theta_r^{\mathrm{anc}}$ and forms weighted gradient $g_{\mathrm{pos}} = \nabla_\theta \sum_{g \in \mathcal{G}} w_g^{\mathrm{P2}}(\mathcal{L}_{\mathrm{imp}}^+ + \mathbb{I}[|\mathcal{G}|>4]\mathcal{L}_{\mathrm{rep}})$ ($w_g^{\mathrm{P2}} \propto \tilde{\omega}_g(\beta_{\mathrm{anc}}\mathbb{I}[g\in\mathcal{G}_{\mathrm{anc}}] + \mathbb{I}[g\in\mathcal{G}_{\mathrm{front}}])$) and $M = |\mathcal{G}_{\mathrm{anc}}|$ per-anchor velocity-drift gradients $G_{\mathrm{anc}} = [g_{\mathrm{null}}^{(1)}, \dots, g_{\mathrm{null}}^{(M)}] \in \mathbb{R}^{d_\theta \times M}$ on $\mathcal{A}_{r,m} \cup \mathcal{D}_{r,m}^{-,\mathrm{pre}}$ against $\theta_r^{\mathrm{anc}}$, with $\bar{\mathcal{L}}_{\mathrm{null}} = \frac{1}{M}\sum_{m=1}^M \mathcal{R}_{\mathrm{vel}}^{(m)}$ and $\bar{g}_{\mathrm{null}} = \nabla_\theta \bar{\mathcal{L}}_{\mathrm{null}}$.
Solving the $M \times M$ dual QP ($50\text{--}150$ cyclic coordinate-descent [CCD] sweeps, $\epsilon=10^{-12}$, $<0.1$\,ms; Algorithm~\ref{alg:solver_full}),
\begin{equation}
\label{eq:polar_cone_qp}
\lambda^\star = \arg\min_{\lambda \ge 0}\tfrac{1}{2}\lambda^\top\!(G_{\mathrm{anc}}^\top G_{\mathrm{anc}}{+}\epsilon I)\lambda + \lambda^\top\! G_{\mathrm{anc}}^\top g_{\mathrm{pos}},
\end{equation}
gives $g_{\mathrm{pos}}^\perp = g_{\mathrm{pos}} + G_{\mathrm{anc}}\lambda^\star$ and restoring step $\tilde{g}_{\mathrm{step}} = g_{\mathrm{pos}}^\perp + \eta_{\mathrm{null}}\bar{g}_{\mathrm{null}}$ ($\eta_{\mathrm{null}}>0$, $\theta_{r,k+1}=\theta_{r,k}-\alpha_k\tilde{g}_{\mathrm{step}}$ from $\theta_{r,0}=\theta_r^{\mathrm{anc}}$).

\input{tables/tab1_main_progression.tex}

\begin{proposition}[Polar-Cone Feasibility, Tube Invariance, and Barrier Necessity]
\label{prop:polar_cone}
Suppose $\bar{\mathcal{L}}_{\mathrm{null}}(\theta)$ is $L_{\mathrm{null}}$-smooth on the LoRA subspace, $\|g_{\mathrm{pos}}^\perp\|_2 \le G_{\max}$, and Phase~II iterates $\theta_{r,k+1}=\theta_{r,k}-\alpha_k\tilde{g}_{\mathrm{step}}$ from $\theta_{r,0}=\theta_r^{\mathrm{anc}}$ with $0 < \alpha_k \le \alpha_{\max} \le 1/(L_{\mathrm{null}}\eta_{\mathrm{null}})$. For KKT $\lambda^\star$ of Eq.~\eqref{eq:polar_cone_qp} ($\epsilon \to 0^+$) and $\eta_{\mathrm{null}} > 0$:
\begin{enumerate}
    \item \emph{(Simultaneous Non-Interference)} ${\langle g_{\mathrm{null}}^{(m)}, g_{\mathrm{pos}}^\perp \rangle \ge 0}$ for all $m \in \{1,\dots,M\}$.
    \item \emph{(Dissipative Tube \& $\eta_{\mathrm{null}} > 0$ Necessity)} At every step $k$,
    \begin{multline}
    \label{eq:invariant_tube}
    \bar{\mathcal{L}}_{\mathrm{null}}(\theta_{r,k+1}) \le \bar{\mathcal{L}}_{\mathrm{null}}(\theta_{r,k}) \\
    - \frac{\alpha_k \eta_{\mathrm{null}}}{2}\|\bar{g}_{\mathrm{null}}\|_2^2 + \frac{L_{\mathrm{null}}\alpha_k^2}{2}\|g_{\mathrm{pos}}^\perp\|_2^2,
    \end{multline}
    valid at $\bar{g}_{\mathrm{null}}=0$; under $\mu_{\mathrm{null}}$-Polyak--\L{}ojasiewicz (PL), $\bar{\mathcal{L}}_{\mathrm{null}}(\theta_{r,k}) \le \frac{L_{\mathrm{null}}\alpha_{\max}}{2\eta_{\mathrm{null}}\mu_{\mathrm{null}}}G_{\max}^2$. At $\eta_{\mathrm{null}}=0$, worst-case $\mathcal{O}(\alpha_{\max}^2)$ step drift accumulates linearly in $k$.
    \item \emph{(Positive Descent)} $\langle g_{\mathrm{pos}}, -\tilde{g}_{\mathrm{step}} \rangle = -\|g_{\mathrm{pos}}^\perp\|_2^2 - \eta_{\mathrm{null}}\langle g_{\mathrm{pos}}, \bar{g}_{\mathrm{null}} \rangle < 0$ whenever $\|g_{\mathrm{pos}}^\perp\|_2^2 > \eta_{\mathrm{null}}|\langle g_{\mathrm{pos}}, \bar{g}_{\mathrm{null}} \rangle|$.
\end{enumerate}
\end{proposition}
\noindent\emph{Intuition.} Unlike rank-$1$ \textsc{PCGrad}/\textsc{A-GEM} or positive-loss \textsc{GEM}~\citep{lopezpaz2017gem} ($\eta_{\mathrm{null}}=0$), Eq.~\eqref{eq:polar_cone_qp} guards all $M$ anchor velocity fields jointly while $\eta_{\mathrm{null}}\bar{g}_{\mathrm{null}}$ cancels second-order drift (Appendix~\ref{app:proof_polar_cone}).\looseness=-1

%% file: tables/tab2_cross_embodiment.tex
\begin{table*}[t]
\centering
\caption{\textbf{Cross-backbone, cross-embodiment, $4$-gen scaling, and forgetting ($1.0\times$ inference).} \textbf{A:} \textsc{GR00T-3B} \textsc{LIBERO-10}. \textbf{B:} $450$M \textsc{SmolVLA} \textsc{RoboCasa365}. \textbf{C:} $14$-DoF \textsc{RoboTwin~2.0}. Entries with $\pm$ report $3$-seed mean\,$\pm$\,SD; single values denote $1$-seed paired CRN audits. Best in \badgebest{bold}, 2nd in \badgesecond{blue} (excl.\ ablations).}
\label{tab:cross_backbone_embodiment}
\vspace{2pt}
{\footnotesize
\newcommand{\tstrut}{\rule{0pt}{7.4pt}}%
\newcommand{\bstrut}{\rule[-1.4pt]{0pt}{0pt}}%
\setlength{\tabcolsep}{5.6pt}%
\setlength{\aboverulesep}{0pt}%
\setlength{\belowrulesep}{0pt}%
\setlength{\extrarowheight}{0.2pt}%
\renewcommand{\arraystretch}{0.74}%
\resizebox{\textwidth}{!}{%
\begin{tabular}{l c c c c c c}
\toprule
\rowcolor{hdHeader}
\tstrut\textbf{Method} & \textbf{Gen~1 ($\theta_1$)} & \textbf{Gen~2 ($\theta_2$)} & \textbf{Gen~3 ($\theta_3$)} & \textbf{Gen~4 ($\theta_4$)} & \textbf{Full 10-Task} & \textbf{M6 Fgt.\ $\downarrow$}\bstrut \\
\midrule
\multicolumn{7}{l}{\tstrut\textit{\textbf{A.} $3.0$B DiT \textsc{GR00T-N1.5-3B} on $4$-Gen \textsc{LIBERO-10} (Target-$4$ Base $61.25\%$; Full $10$-Task Base $82.50\%$, Mastered-$6$ $96.67\%$)}\rule[-1.8pt]{0pt}{0pt}} \\
\textsc{ReST}~\citep{gulcehre2023rest} & $71.25 \pm 8.75$ & $65.00 \pm 4.51$ & $55.00 \pm 1.25$ & $44.58 \pm 8.13$ & $59.00$ & $25.00$ \\
\textsc{ReST + PCGrad}~\citep{yu2020pcgrad} & \secondcell{$72.50 \pm 6.61$} & $64.58 \pm 5.05$ & $57.08 \pm 7.64$ & $52.50 \pm 10.90$ & $57.50$ & $33.62$ \\
\textsc{ConSFT}~\citep{zhang2026consft} & \bestcell{$76.25$} & $60.00$ & \secondcell{$62.50$} & $51.25$ & $64.00$ & $27.59$ \\
\textsc{SimpleVLA-RL}~\citep{li2026simplevlarl} & $57.50$ & $60.00$ & $52.50$ & \secondcell{$63.75$} & \secondcell{$77.00$} & \secondcell{$12.93$} \\
\textsc{FPO}~\citep{mcallister2025fpo} & $43.75$ & \secondcell{$67.50$} & $48.75$ & $41.25$ & --- & --- \\
\textsc{Diffusion-DPO}~\citep{wallace2024diffusiondpo} & $26.25$ & $21.25$ & --- & --- & --- & --- \\
\textbf{\textsc{SOLVER}} & $69.17 \pm 4.73$ & \bestcell{$70.83 \pm 3.15$} & \bestcell{$71.25 \pm 1.25$} & \bestcell{$73.33 \pm 3.82$} & \bestcell{$88.00$}\textsuperscript{*} & \bestcell{$5.17$}\textsuperscript{*} \\
\cmidrule{1-7}
\quad \textit{w/o Gripper Guard} & $66.25$ & $61.25$ & --- & --- & --- & --- \\
\quad \textit{w/ Forced Repulsion} ($w_{\mathrm{neg}}{=}0.48$) & $58.75$ & --- & --- & --- & --- & ---\bstrut \\
\midrule
\multicolumn{7}{l}{\tstrut\textit{\textbf{B.} $450$M \textsc{SmolVLA} on $12$-DoF Unseen-Kitchen \textsc{RoboCasa365} ($6$ Tasks, $N=120$/seed; Base $\theta_0 = 23.33\%$)}\rule[-1.8pt]{0pt}{0pt}} \\
\rowcolor{hdHeader}
\tstrut\textbf{Method} & \textbf{Gen~1 ($\theta_1$)} & \textbf{Gen~2 ($\theta_2$)} & \textbf{G1$\to$2 $\Delta$} & \textbf{$\Delta$ Base} & \textbf{Paired W/L} & \textbf{Base Fgt.\ $\downarrow$}\bstrut \\
\midrule
\textsc{ConSFT}~\citep{zhang2026consft} & $10.00$ & $6.67$ & $-3.33$ & $-16.67$ & $0 / 20$ & $71.43$ \\
\textsc{Diffusion-DPO}~\citep{wallace2024diffusiondpo} & \bestcell{$21.67$} & $9.17$ & $-12.50$ & $-14.17$ & $4 / 21$ & $75.00$ \\
\textsc{ReST}~\citep{gulcehre2023rest} & \secondcell{$20.83$} & $10.83$ & $-10.00$ & $-12.50$ & $3 / 18$ & $64.29$ \\
\textsc{SimpleVLA-RL}~\citep{li2026simplevlarl} & $17.50$ & $12.50$ & $-5.00$ & $-10.83$ & $3 / 16$ & \secondcell{$57.14$} \\
\textsc{ReST + L2-SP}~\citep{li2018l2sp} & $15.83$ & $12.50$ & $-3.33$ & $-10.83$ & $3 / 16$ & \secondcell{$57.14$} \\
\textsc{FPO}~\citep{mcallister2025fpo} & $17.50$ & $13.33$ & $-4.17$ & $-10.00$ & $4 / 16$ & \secondcell{$57.14$} \\
\textsc{ReST + PCGrad}~\citep{yu2020pcgrad} & $16.67$ & \secondcell{$15.00$} & \secondcell{$-1.67$} & \secondcell{$-8.33$} & \secondcell{$8 / 18$} & $64.29$ \\
\textbf{\textsc{SOLVER}} & $20.00 \pm 1.44$ & \bestcell{$19.72 \pm 1.92$} & \bestcell{$-0.28$}\textsuperscript{$\dagger$} & \bestcell{$-3.61$}\textsuperscript{$\dagger$} & \bestcell{$10 / 23$}\textsuperscript{$\dagger$} & \bestcell{$27.38 \pm 7.43$}\textsuperscript{$\dagger$} \\
\cmidrule{1-7}
\quad \textit{w/o Failure Repulsion} ($w_{\mathrm{neg}}{=}0$) & $20.00$ & $23.33$ & $+3.33$ & $0.00$ & $5 / 5$ & $17.86$\bstrut \\
\midrule
\multicolumn{7}{l}{\tstrut\textit{\textbf{C.} $3.3$B $\pi_{0.5}$-RT on $14$-DoF Bimanual \textsc{RoboTwin~2.0} (\textsc{SAPIEN~3.0}, $5$ Tasks, $N=70$/seed; Base $\theta_0 = 27.14\%$)}\rule[-1.8pt]{0pt}{0pt}} \\
Pos.-Only Vel.\ TR & \secondcell{$31.43$} & $28.57$ & $-2.86$ & $+1.43$ & $4 / 3$ & \secondcell{$15.79$} \\
\textsc{ReST + PCGrad}~\citep{yu2020pcgrad} & \secondcell{$31.43$} & $30.00$ & $-1.43$ & $+2.86$ & $6 / 4$ & $21.05$ \\
\textsc{ReST}~\citep{gulcehre2023rest} & $28.57$ & $32.86$ & \secondcell{$+4.29$} & $+5.71$ & $6 / 2$ & \bestcell{$10.53$} \\
\textsc{ConSFT}~\citep{zhang2026consft} & $30.00$ & $34.29$ & \secondcell{$+4.29$} & $+7.14$ & $8 / 3$ & \secondcell{$15.79$} \\
\textsc{SimpleVLA-RL}~\citep{li2026simplevlarl} & \bestcell{$34.29$} & \secondcell{$38.57$} & \secondcell{$+4.29$} & \secondcell{$+11.43$} & \secondcell{$11 / 3$} & \secondcell{$15.79$} \\
\textbf{\textsc{SOLVER}} & $28.57$ {\scriptsize($29.52{\pm}0.82$)} & \cellcolor{hdBest}{\boldmath\textbf{$40.00$}} {\scriptsize($36.67{\pm}2.97$)\textsuperscript{$\ddagger$}} & \bestcell{$+11.43$} & \bestcell{$+12.86$} & \bestcell{$12 / 3$} & \secondcell{$15.79$} \\
\cmidrule{1-7}
\quad \textit{w/o Failure Repulsion} ($w_{\mathrm{neg}}{=}0$) & $32.86$ & $31.43$ & $-1.43$ & $+4.29$ & $4 / 1$ & $5.26$\bstrut \\
\bottomrule
\end{tabular}%
}}
\vspace{1pt}
\noindent\begin{minipage}{\textwidth}\scriptsize
Values in \% / pp. *A: S1 G4 Full $10$T audit ($N{=}200$, $p_1{=}0.035$; full paired $p$-values in Table~\ref{tab:app_statistical_tests}). \textsuperscript{$\dagger$}B: pooled $3$-seed $\Delta$, W/L ($360$ eps; S1 $N{=}120$: $20.83\%$, $3/6$ W/L, $21.43\%$ Fgt.); $3/3$ seeds beat all baselines. \textsuperscript{$\ddagger$}C: S1 CRN ($N{=}70$); $3$-seed \textsc{SOLVER} ($210$ eps): $29.52{\pm}0.82\%\to 36.67{\pm}2.97\%$ ($+9.52$\,pp, $p{=}0.0029$; Table~\ref{tab:app_per_seed}D).
\end{minipage}
\end{table*}

%% file: tables/tab1_main_progression.tex
\begin{table*}[t]
\centering
\caption{\textbf{Multi-gen progression, baselines, and ablations on $\pi_{0.5}$ ($3.3$B) \textsc{LIBERO} ($1.0\times$ inference).} \textbf{A:} $3$-task ($N=80$/seed). \textbf{B:} $10$-task ($N=220$/seed). Mean\,$\pm$\,SD over $3$ seeds (single values: $1$-seed CRN); \badgebest{best}, \badgesecond{2nd} (excl.\ $\theta_0$, ablations).}
\label{tab:libero_main_ablation}
\vspace{2pt}
{\footnotesize
\newcommand{\tstrut}{\rule{0pt}{7.4pt}}%
\newcommand{\bstrut}{\rule[-1.4pt]{0pt}{0pt}}%
\setlength{\tabcolsep}{5.2pt}%
\setlength{\aboverulesep}{0pt}%
\setlength{\belowrulesep}{0pt}%
\setlength{\extrarowheight}{0.2pt}%
\renewcommand{\arraystretch}{0.75}%
\resizebox{\textwidth}{!}{%
\begin{tabular}{l c c c c c c}
\toprule
\rowcolor{hdHeader}
\tstrut\textbf{Method} & \textbf{Gen~1 Micro} & \textbf{Gen~2 Micro} & \textbf{Gen~2 Macro} & \textbf{Base Fgt.\ $\downarrow$} & \textbf{G1$\to$2 Fgt.\ $\downarrow$} & \textbf{Task~38 (Core)}\bstrut \\
\midrule
\multicolumn{7}{l}{\tstrut\textit{\textbf{A.} $3$-Task \textsc{LIBERO} Suite ($N=80$ paired CRN episodes/seed; values in \%)}\rule[-2.0pt]{0pt}{0pt}} \\
Pretrained Base $\pi_{0.5}$ ($\theta_0$) & \multicolumn{2}{c}{$21.25$ ($17/80$)} & $17.50$ & $0.0$ & --- & $32.5$ \\
\textsc{ReST}~\citep{gulcehre2023rest} & $37.92 \pm 3.15$ & $41.67 \pm 2.60$ & $40.00 \pm 3.33$ & $29.4$ & --- & $46.7 \pm 7.6$ \\
\textsc{Diffusion-DPO}~\citep{wallace2024diffusiondpo} & $3.75$ & $0.00$ & $0.00$ & $100.0$ & $100.0$ & $0.0$ \\
\textsc{FPO}~\citep{mcallister2025fpo} & $46.25$ & $25.00$ & $31.67$ & $82.4$ & $73.0$ & $5.0$ \\
\textsc{SimpleVLA-RL}~\citep{li2026simplevlarl,hu2026naturalcontinual} & \secondcell{$52.92 \pm 1.91$} & $31.67 \pm 11.81$ & $35.28 \pm 10.42$ & $68.6$ & $66.8$ & $20.8 \pm 19.4$ \\
\textsc{ReST + L2-SP}~\citep{li2018l2sp} & $41.25$ & $42.50$ & $31.67$ & $35.3$ & \bestcell{$18.2$} & \bestcell{$75.0$} \\
\textsc{ReST + PCGrad}~\citep{yu2020pcgrad} & $46.25 \pm 4.33$ & $54.17 \pm 2.89$ & $54.72 \pm 2.10$ & \bestcell{$21.6$} & \secondcell{$25.6$*} & $52.5 \pm 7.5$ \\
\textsc{ConSFT}~\citep{zhang2026consft} & $42.08 \pm 2.89$ & \secondcell{$56.25 \pm 8.75$} & \secondcell{$57.78 \pm 7.74$} & $27.5$ & $35.5$* & $51.7 \pm 11.8$ \\
Archive-Only Control & $40.00$ & $43.75$ & $38.33$ & $29.4$ & --- & $60.0$ \\
\textbf{\textsc{SOLVER}} & \bestcell{$53.75 \pm 6.96$} & \bestcell{$63.75 \pm 5.45$} & \bestcell{$60.00 \pm 5.07$} & \secondcell{$25.5$} ($17.6$*) & $27.3$ & \bestcell{$75.0 \pm 6.6$} \\
\cmidrule{1-7}
\multicolumn{7}{l}{\tstrut\textit{Causal Component Ablations ($1$-seed ablations vs.\ S1 $w_{\mathrm{neg}}{=}0$ Ref.\ $55.00\%$ Micro/Macro, Table~\ref{tab:four_gen_boundary})}\rule[-2.0pt]{0pt}{0pt}} \\
\quad \textit{w/o Failure Repulsion} ($w_{\mathrm{neg}}{=}0$) & $49.58 \pm 2.89$ & $52.08 \pm 5.05$ & $51.94 \pm 6.03$ & $29.4$* & --- & $52.5 \pm 2.5$ ($55.0$*) \\
\quad \textit{w/o Polar-Cone Projection} & $48.75$ & $50.00$ & $50.83$ & $41.2$ & $18.0$ & $47.5$ \\
\quad \textit{w/o Causal Prefix Guard} & $48.75$ & $53.75$ & $51.67$ & $17.6$ & $25.6$ & $60.0$ \\
\quad \textit{w/o Competence Gating} & $48.75$ & $53.75$ & $53.33$ & $29.4$ & $20.5$ & $55.0$\bstrut \\
\midrule
\multicolumn{7}{l}{\tstrut\textit{\textbf{B.} $10$-Task Generalist \textsc{LIBERO} Suite ($5$ \textsc{LIBERO-90} + $4$ Goal-OOD + $1$ Spatial-OOD; $N=220$ episodes/seed; values in \%)}\rule[-2.0pt]{0pt}{0pt}} \\
Pretrained Base $\pi_{0.5}$ ($\theta_0$) & \multicolumn{2}{c}{$25.91$ ($57/220$)} & $25.25$ & $0.0$ & --- & $32.5$ \\
\textsc{ReST}~\citep{gulcehre2023rest} & $35.45$ & $37.73$ & $35.75$ & $47.4$ & $33.3$ & $57.5$ \\
\textsc{ConSFT}~\citep{zhang2026consft} & $36.36$ & $39.55$ & $37.25$ & $43.9$ & \secondcell{$30.0$} & $62.5$ \\
\textsc{ReST + PCGrad}~\citep{yu2020pcgrad} & $39.09 \pm 0.79$ & $41.67 \pm 2.58$ & $39.50 \pm 1.52$ & \bestcell{$33.3$} & $33.3$ & \secondcell{$63.3 \pm 13.8$} \\
\textsc{SimpleVLA-RL}~\citep{li2026simplevlarl,hu2026naturalcontinual} & \bestcell{$46.06 \pm 2.33$} & \secondcell{$43.79 \pm 6.53$} & \bestcell{$45.00 \pm 4.51$} & \secondcell{$34.5$} & $31.6$ & $31.7 \pm 27.4$ \\
\textbf{\textsc{SOLVER}} & \secondcell{$40.76 \pm 0.26$} & \bestcell{$46.21 \pm 2.05$} & \secondcell{$43.92 \pm 2.50$} & \secondcell{$34.5$} & \bestcell{$28.6$} ($23.3$*) & \bestcell{$69.2 \pm 3.8$} \\
\cmidrule{1-7}
\quad \textit{w/o Failure Repulsion} ($w_{\mathrm{neg}}{=}0$) & $37.27 \pm 2.08$ & $39.09 \pm 2.08$ & $36.75 \pm 1.75$ & $36.8$* & --- & $62.5 \pm 6.6$ ($70.0$*)\bstrut \\
\bottomrule
\end{tabular}%
}}
\vspace{1pt}
\noindent\begin{minipage}{\textwidth}\scriptsize
*Matched S1 for $3$-seed rows; Fgt.\ columns report $3$-seed means without SD (full per-seed counts and paired McNemar/Bootstrap $p$-values in Tables~\ref{tab:app_per_seed}--\ref{tab:app_statistical_tests}).
\end{minipage}
\end{table*}

%% file: sections/04_experiments.tex
\section{Experiments}
\label{sec:experiments}

We evaluate four questions: (i)~whether \textsc{SOLVER} breaks the reference-reset ratchet for monotonic multi-generation gains; (ii)~how it scales across multi-task and zero-shot counterfactual suites; (iii)~whether it transfers across $12$/$14$-DoF embodiments down to $450$M capacity; and (iv)~how each operator contributes at $1.0\times$ inference.\looseness=-1

\begin{figure*}[t]
    \centering
    \includegraphics[width=\textwidth]{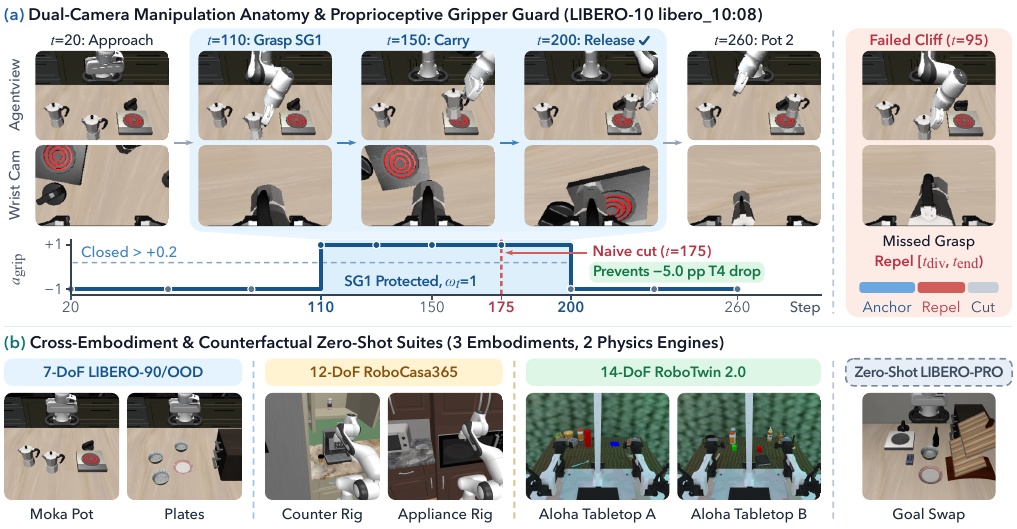}
    \caption{\textbf{Gripper Guard and cross-embodiment suites.} \textbf{(a)}~Two-stage \texttt{libero\_10:08}: closed gripper ($t\in[110,200)$) keeps $\omega_t{=}1$ (avoiding $-5.0$\,pp T4 drop); cliff ($t{=}95$) repels $[t_{\mathrm{div}}, t_{\mathrm{end}})$ (Figure~\ref{fig:app_failure_forensics}). \textbf{(b)}~Representative $7$/$12$/$14$-DoF rigs and \textsc{LIBERO-PRO} scene.}
    \label{fig:qualitative_embodiments}
\end{figure*}

\subsection{Experimental Setup}
\label{sec:exp_setup}

\noindent\textbf{Backbones, Suites, and Protocol.}
We test three flow-matching VLAs spanning $7\times$ in scale---$3.0$B \textsc{GR00T-N1.5-3B}, $3.3$B $\pi_{0.5}$, and $450$M \textsc{SmolVLA}~\citep{cadene2024lerobot}---across five RSI suites plus $24$-task zero-shot \textsc{LIBERO-PRO}~\citep{zhou2025liberopro} on \textsc{MuJoCo}~\citep{todorov2012mujoco} and \textsc{SAPIEN~3.0}~\citep{xiang2020sapien} ($7$-DoF Franka, $12$-DoF \textsc{RoboCasa365}~\citep{nasiriany2024robocasa,nasiriany2026robocasa365}, $14$-DoF bimanual \textsc{RoboTwin~2.0}~\citep{zhao2023act,liu2025rdt1b}; Figures~\ref{fig:qualitative_embodiments}b, \ref{fig:app_camera_atlas}).
We benchmark seven baselines (\textsc{ReST}, \textsc{ReST+L2-SP}~\citep{li2018l2sp}, \textsc{ReST+PCGrad}, \textsc{ConSFT}, \textsc{Diffusion-DPO}, \textsc{FPO}, \textsc{SimpleVLA-RL}), \emph{Archive-Only}, and operator ablations under identical FP32 Action-Expert LoRAs, equal $1$-shot budgets $B_r$, SHA-$256$ CRN unseen seeds, and $1.0\times$ inference (Appendices~\ref{app:benchmarks}--\ref{app:baselines}, Table~\ref{tab:app_baselines}).

\subsection{Multi-Gen Scaling and \textsc{LIBERO}}
\label{sec:exp_q1}
\label{sec:exp_q3}

\noindent\textbf{$4$-Generation Monotonicity (\textsc{GR00T-3B}).}
Across four generations on Target-$4$ \textsc{LIBERO-10} (Table~\ref{tab:cross_backbone_embodiment}A, Figure~\ref{fig:main_results}a--b; $240$ eps/gen, $\bar{p}_0 = 0.607 \Rightarrow \mathbb{I}_{\mathrm{exp}}=0$), \textsc{SOLVER} is the sole monotonic method, rising from $61.25\%$ to $\mathbf{73.33\%\pm 3.82\%}$ ($+12.08$\,pp vs.\ $\theta_0$, $p=0.00034$; Figure~\ref{fig:app_seeds_heatmaps}a).
All positive-only baselines regress after Gen~$1$ ($p<10^{-9}$ vs.\ \textsc{PCGrad}; $p<10^{-13}$ vs.\ \textsc{ReST}), while unanchored RL oscillates or collapses.
On the full $10$-task audit ($N=200$, Base $82.50\%$, S1 G4), only \textsc{SOLVER} beats $\theta_0$ at $\mathbf{88.00\%}$ ($+5.50$\,pp, one-sided McNemar $p_1=0.035$) with $\mathbf{5.17\%}$ Mastered-$6$ forgetting ($3.45\%$ at G2), whereas baselines drop to $57.50\%\text{--}77.00\%$ ($12.93\%\text{--}33.62\%$ fgt.).\looseness=-1

\noindent\textbf{$3$-Seed \textsc{LIBERO} and Zero-Shot \textsc{LIBERO-PRO}.}
On $3$-task \textsc{LIBERO} ($N=80$/seed, Table~\ref{tab:libero_main_ablation}A), unsplit negative-push baselines collapse via prefix erosion (unclipped \textsc{Diffusion-DPO} in Gen~$1$; clipped \textsc{FPO} and $3$-seed \textsc{SimpleVLA-RL} [$68.6\%$ fgt.] in Gen~$2$, Propositions~\ref{prop:prefix_asymmetry}--\ref{prop:ratchet}).
Three-seed \textsc{SOLVER} ($240$ eps) leads both rounds at $\mathbf{63.75\%\pm 5.45\%}$ Micro ($+42.50$\,pp vs.\ Base, $p<10^{-20}$), $\mathbf{60.00\%\pm 5.07\%}$ Macro, and $\mathbf{75.0\%\pm 6.6\%}$ Core Task~$38$, with every seed beating every $3$-seed baseline mean (\textsc{ConSFT} $p_1=0.044$, \textsc{PCGrad} $p=0.019$, \textsc{SimpleVLA-RL} $p<10^{-11}$).

On $10$-task \textsc{LIBERO} ($N=220$/seed, Table~\ref{tab:libero_main_ablation}B, Figure~\ref{fig:app_stats_pertask}b), $3$-seed \textsc{SimpleVLA-RL} ($660$ eps) regresses in Gen~$2$ and crashes Core Task~$38$ by $-40.0$\,pp ($71.7\%\to 31.7\%\pm 27.4\%$, $0.0\%$ Seed-$2$ wipe).
Three-seed \textsc{SOLVER} climbs monotonically on $3/3$ seeds to $\mathbf{46.21\%\pm 2.05\%}$ Micro ($+20.30$\,pp vs.\ Base, $p<10^{-17}$; beats \textsc{PCGrad} $p=0.042$) while holding Task~$38$ at $\mathbf{69.2\%\pm 3.8\%}$ ($+37.5$\,pp over \textsc{SimpleVLA-RL}, $p=6.3\times 10^{-8}$).
On $24$-task zero-shot \textsc{LIBERO-PRO} ($N=144$, Table~\ref{tab:libero_pro}), $10$-task \textsc{SOLVER} reaches $\mathbf{45.83\%}$ ($+4.86$\,pp, $p=0.039$, $\mathbf{98.31\%}$ ret., $5\text{W}/0\text{L}$ vs.\ \textsc{ReST}); under narrow $3$-task training, repulsion ($42.36\%$) trails $w_{\mathrm{neg}}=0$ ($45.83\%$) and Pos.-Only Vel.\ TR ($46.53\%$), showing broad multi-task diversity enables repulsion to aid OOD transfer.\looseness=-1

\input{tables/tab3_scale_arch_robustness.tex}

\subsection{Cross-Embodiment and Capacity Transfer}
\label{sec:exp_q2}

\noindent\textbf{$450$M \textsc{SmolVLA} ($12$-DoF \textsc{RoboCasa365}).}
Across six unseen kitchens ($N=120$/seed, Table~\ref{tab:cross_backbone_embodiment}B), all seven baselines collapse from $23.33\%$ to $6.67\%\text{--}15.00\%$ ($57.1\%\text{--}75.0\%$ fgt.).
Epistemic shrinkage $s_{\mathrm{epi}}$ keeps $3$-seed \textsc{SOLVER} ($360$ eps) \#1 at $\mathbf{19.72\%\pm 1.92\%}$ ($27.38\%\pm 7.43\%$ fgt.), with every seed ($17.50\%\text{--}20.83\%$) beating all baselines; $w_{\mathrm{neg}}=0$ holds $23.33\%$ S1 ($17.86\%$ fgt.).

\noindent\textbf{$3.3$B $\pi_{0.5}$-RT ($14$-DoF Bimanual \textsc{RoboTwin~2.0}).}
Across five \textsc{SAPIEN~3.0} tasks ($N=70$/seed, Table~\ref{tab:cross_backbone_embodiment}C), Pos.-Only Vel.\ TR and \textsc{PCGrad} regress in Gen~$2$; \textsc{SOLVER} leads S1 at $\mathbf{40.00\%}$ ($+12.86$\,pp, $15.79\%$ fgt.) and climbs monotonically across $3/3$ seeds ($210$ eps) to $\mathbf{36.67\%\pm 2.97\%}$ ($+9.52$\,pp, $p=0.0029$).

\subsection{Ablations, Forensics, and Efficiency}
\label{sec:exp_ablation}

\noindent\textbf{Causal Operator Ablations and $\mathbb{I}_{\mathrm{exp}}$ Gate.}
Ablations verify every operator (Tables~\ref{tab:cross_backbone_embodiment}--\ref{tab:libero_main_ablation}): disabling repulsion ($w_{\mathrm{neg}}=0$) on $3.3$B under-solved suites ($\bar{p}_0\le 0.50$) drops $-11.67$\,pp ($p=0.0056$, $3$-task), $-7.12$\,pp ($10$-task), and $-8.57$\,pp S1 (\textsc{RoboTwin~2.0}), whereas forcing ungated repulsion ($w_{\mathrm{neg}}=0.48$, S1) on \textsc{GR00T-3B} ($\bar{p}_0=0.607$) cuts Gen-$1$ SR by $-12.50$\,pp (S1: $71.25\%\to 58.75\%$, Table~\ref{tab:app_per_seed}A).
\emph{Archive-Only} trails $3$-seed \textsc{SOLVER} by $-20.00$\,pp ($-22.50$\,pp S1); ablating the Gripper Guard causes a $-5.00$\,pp Gen-$1{\to}2$ drop on \textsc{GR00T-3B} (\texttt{libero\_10:09}: $70\%\to 40\%$ vs.\ $75\%$ guarded); relative to matched S1 $w_{\mathrm{neg}}{=}0$ ($55.00\%$, Table~\ref{tab:libero_main_ablation}A), ablating Polar-Cone Dual-QP drops $-5.00$\,pp ($+11.8$\,pp Base fgt.), and removing Causal Prefix Guard or Competence Gating lowers Macro SR by $-3.33$ / $-1.67$\,pp.

\noindent\textbf{Qualitative Forensics and $1.0\times$ Efficiency.}
Figure~\ref{fig:qualitative_embodiments}a shows kinematic credit assignment on two-stage \texttt{libero\_10:08}: closed-gripper frames ($t\in[110,200)$) protect Subgoal~$1$ ($\omega_t=1$), while failure cliffs ($t=95$) restrict repulsion to $[t_{\mathrm{div}}, t_{\mathrm{end}})$ (Figure~\ref{fig:app_failure_forensics}).
Consolidating into one Action-Expert LoRA keeps $1.0\times$ base latency (zero test-time VLM or retrieval cost), while $M\times M$ dual-QP adds $<0.1$\,ms/step ($1.4\text{--}2.3\times$ offline cost; Appendix~\ref{app:cross_scale}).

%% file: tables/tab3_scale_arch_robustness.tex
\begin{table}[tb]
\centering
\caption{\textbf{Zero-shot \textsc{LIBERO-PRO}} ($N{=}144$; \badgebest{best}, \badgesecond{2nd} vs.\ $\theta_0$).}
\label{tab:libero_pro}
\vspace{2pt}
{\footnotesize
\newcommand{\tstrut}{\rule{0pt}{7.6pt}}%
\newcommand{\bstrut}{\rule[-1.4pt]{0pt}{0pt}}%
\setlength{\tabcolsep}{2.9pt}%
\setlength{\aboverulesep}{0pt}%
\setlength{\belowrulesep}{0pt}%
\setlength{\extrarowheight}{0.2pt}%
\renewcommand{\arraystretch}{0.78}%
\resizebox{\columnwidth}{!}{%
\begin{tabular}{l c c c c}
\toprule
\rowcolor{hdHeader}
\tstrut\textbf{Method} & \textbf{SR (\%)} & \textbf{$\Delta$ Base (pp, 95\% CI)} & \textbf{W/L} & \textbf{Ret.\ (\%)}\bstrut \\
\midrule
\tstrut Base $\pi_{0.5}$ ($\theta_0$) & $40.97$ & $0.00$ & --- & $100.00$\bstrut \\
\midrule
\multicolumn{5}{l}{\tstrut\textit{$10$-Task Consolidated Checkpoints ($\theta_2$)}\rule[-2.0pt]{0pt}{0pt}} \\
\textsc{ReST}~\citep{gulcehre2023rest} & $42.36$ & $+1.39$ [$-2.08, +4.86$] & $4/2$ & $96.61$ \\
\quad \textit{w/o Failure Repulsion} & \secondcell{$43.06$} & \secondcell{$+2.08$} [$-0.69, +5.56$] & \secondcell{$4/1$} & \bestcell{$98.31$} \\
\textbf{\textsc{SOLVER}} & \bestcell{$45.83$} & \bestcell{$+4.86$} [$+1.39, +9.03$] & \bestcell{$8/1$}* & \bestcell{$98.31$}\bstrut \\
\midrule
\multicolumn{5}{l}{\tstrut\textit{$3$-Task Consolidated Checkpoints ($\theta_2$)}\rule[-2.0pt]{0pt}{0pt}} \\
\textsc{ReST}~\citep{gulcehre2023rest} & $43.75$ & $+2.78$ [$-1.39, +6.94$] & $7/3$ & $94.92$ \\
Pos.-Only Vel.\ TR & \bestcell{$46.53$} & \bestcell{$+5.56$} [$+1.39, +10.42$] & \bestcell{$10/2$} & \bestcell{$96.61$} \\
\quad \textit{w/o Failure Repulsion} & \secondcell{$45.83$} & \secondcell{$+4.86$} [$+0.69, +9.72$] & \secondcell{$9/2$}* & \bestcell{$96.61$} \\
\textbf{\textsc{SOLVER}} & $42.36$ & $+1.39$ [$-2.78, +5.56$] & $6/4$ & $93.22$\bstrut \\
\bottomrule
\end{tabular}%
}}
\vspace{1.5pt}
\noindent\begin{minipage}{\columnwidth}\scriptsize
*vs.\ \textsc{ReST}: $5/0$ (\textsc{SOLVER}, $p{=}0.039$ vs.\ Base); $5/2$ ($3$-task $w_{\mathrm{neg}}{=}0$). \textit{w/o Failure Repulsion} evaluates matched $w_{\mathrm{neg}}{=}0$ consolidation checkpoints ($\theta_2$).
\end{minipage}
\end{table}

%% file: sections/05_related_work_conclusion.tex
\vspace{-4.1pt}
\section{Conclusion and Limitations}
\label{sec:conclusion}

We identified two coupled causes of VLA collapse under outcome-verified RSI---shared-prefix clipping ratchets and multi-task velocity-field drift---and introduced \textsc{SOLVER}, a scale-free $1.0\times$ Action-Expert LoRA framework uniting divergence splitting, competence-gated velocity anchoring, and polar-cone dual-QP consolidation.
By confining repulsion to post-divergence failure suffixes while anchoring mastered velocity fields in one adapter, \textsc{SOLVER} sustains monotonic gains on $3.0$B--$3.3$B policies across three embodiments and zero-shot counterfactual transfer, while curbing skill forgetting and $450$M compact-model collapse without external VLM verifiers or test-time overhead.

\noindent\textbf{Limitations and Future Work.}
(1)~On $450$M \textsc{SmolVLA}, automatic epistemic shrinkage prevents baseline collapse on unseen $12$-DoF mobile manipulation without exceeding $\theta_0$ in two $1$-shot rounds, motivating capacity-aware curriculum warmup.
(2)~Divergence localization requires non-zero base support ($\bar{p}_0 > 0$) and does not yet resolve mirror-symmetric task interference (Appendix~\ref{app:failures}).
(3)~Primary progressions use $3$-seed CRN pools whereas secondary ablations use $1$-seed CRN audits across $2\text{--}4$ simulated rounds; extending to longer horizons and force-safe physical deployment remains open future work (Appendix~\ref{app:reproducibility}).

%% file: sections/07_appendix_proofs.tex
\section*{Appendix Overview}
\vspace{-4pt}
\begin{small}
\begin{itemize}[leftmargin=1.4em,itemsep=1pt,topsep=2pt]
    \item \textbf{Appendix~\ref{app:proofs}:} Complete proofs of Propositions~\ref{prop:prefix_asymmetry}--\ref{prop:polar_cone}, Lemma~\ref{lem:legendre_seam}, and assumption remarks.
    \item \textbf{Appendix~\ref{app:details}:} Universal scale-free defaults (Table~\ref{tab:solver_defaults}), auxiliary formulas, and full Divergence-Splitting / Dual-QP pseudocode (Algorithm~\ref{alg:solver_full}).
    \item \textbf{Appendix~\ref{app:benchmarks}:} Backbone/benchmark specifications (Table~\ref{tab:app_benchmark_matrix}), full task and instruction inventory (Table~\ref{tab:app_task_inventory}), multi-camera observation atlas (Figure~\ref{fig:app_camera_atlas}), and SHA-$256$ CRN protocol.
    \item \textbf{Appendix~\ref{app:baselines}:} Extended related-work positioning (Appendix~\ref{app:extended_related}), fair baseline objectives, flow-matching adaptations, and shared hygiene controls (Table~\ref{tab:app_baselines}).
    \item \textbf{Appendix~\ref{app:full_results}:} Complete per-seed raw tables (Table~\ref{tab:app_per_seed}), paired Bootstrap/McNemar significance audit (Table~\ref{tab:app_statistical_tests}, Figure~\ref{fig:app_stats_pertask}), and per-task/per-seed breakdowns across \textsc{LIBERO}, \textsc{RoboCasa365}, and \textsc{RoboTwin~2.0} (Table~\ref{tab:app_per_task_suites}, Figure~\ref{fig:app_seeds_heatmaps}).
    \item \textbf{Appendix~\ref{app:cross_scale}:} Code-level mechanistic verification (Table~\ref{tab:app_code_audit}), wall-clock efficiency, LoRA rank sensitivity, and $4$-generation regime boundary (Table~\ref{tab:four_gen_boundary}).
    \item \textbf{Appendix~\ref{app:failures}:} Intermediate dual-camera rollout transitions, real failure-cliff forensics (Figure~\ref{fig:app_failure_forensics}), baseline collapse taxonomy, and remaining failure modes of \textsc{SOLVER}.
    \item \textbf{Appendix~\ref{app:reproducibility}:} Reproducibility summary, software/model licenses, and physical deployment safety considerations.
\end{itemize}
\end{small}
\vspace{4pt}

\section{Complete Theoretical Proofs and Formal Extensions}
\label{app:proofs}

\subsection{Proofs of Propositions~\ref{prop:prefix_asymmetry} and~\ref{prop:ratchet}}
\label{app:proof_asymmetry}

\noindent\textbf{Proposition~\ref{prop:prefix_asymmetry} (Restated: Shared-Prefix Clipping Asymmetry).}
\emph{Let $\mu_{\mathrm{pre}}$ be a shared pre-divergence distribution visited by $\mathcal{D}_{r,g}^+$ (frequency $\hat{p}_g \in (0, 1)$, advantage $A_g^+$) and $\mathcal{D}_{r,g}^-$ (frequency $1-\hat{p}_g$, advantage $A_g^-$). Under $J_{\mathrm{clip}}(\theta; s, A, A_g) = \min\!\big(r_\theta A_g,\, \mathrm{clip}(r_\theta, 1-\varepsilon, 1+\varepsilon) A_g\big)$ with $\varepsilon \in (0, 1 - e^{-2})$ and $r_\theta \in (e^{-2}, e^2)$: (1)~on $(1-\varepsilon, 1+\varepsilon)$, $\hat{p}_g A_g^+ + (1-\hat{p}_g) A_g^- = 0$ cancels expected prefix gradients, and on $(e^{-2}, 1-\varepsilon)$ under exact $\mu_{\mathrm{pre}}$, negative clipping yields restoring gradient $+\sqrt{\hat{p}_g(1-\hat{p}_g)}\nabla_\theta r_\theta$; (2)~whenever $r_\theta(s, A) \in (1+\varepsilon, e^2)$, $\nabla_\theta J_{\mathrm{clip}}^+ = 0$ while $J_{\mathrm{clip}}^- = r_\theta A_g^-$ stays unclipped, giving $\nabla_\theta[\hat{p}_g J_{\mathrm{clip}}^+ + (1-\hat{p}_g) J_{\mathrm{clip}}^-] = -\sqrt{\hat{p}_g(1-\hat{p}_g)}\nabla_\theta r_\theta(s, A)$, so ascending $J_{\mathrm{clip}}$ raises shared-prefix $\ell_{\mathrm{CFM}}$ for $r_\theta > 1+\varepsilon$ (peaking at $\hat{p}_g = \tfrac{1}{2}$) and caps fit at $1+\varepsilon$.}

\noindent\textbf{Proposition~\ref{prop:ratchet} (Restated: Cross-Generation Reference-Reset Ratchet).}
\emph{Suppose $\tau_r > 0$, $\varepsilon \in (0, 1 - e^{-2})$, and each generation $k \in \{1,\dots,R\}$ resets $\theta_{\mathrm{ref}}^{(k)} = \theta_{k-1}$ with ratio $r_\theta^{(k)}$ defined by Eq.~\eqref{eq:cfm_ratio}. If a valid pre-divergence pair $(s, A)$ faces empirical negative excess in each generation $k$ (support mismatch $(s, A) \in \mathrm{supp}(\mathcal{D}_{k,g}^{-,\mathrm{pre}}) \setminus \mathrm{supp}(\mathcal{A}_{k,g})$ [or $\mathcal{D}_{k,g}^+$] or trailing negative minibatches after saturation at $1+\varepsilon$) driving $r_{\theta_k}^{(k)}(s, A) = 1 - \delta_k$ ($\delta_k \in (0, \varepsilon]$), resetting $\theta_{\mathrm{ref}}^{(k+1)} \leftarrow \theta_k$ re-centers $r_{\theta_k}^{(k+1)} \equiv 1$ at the degraded loss, compounding over $R$ generations to $\ell_{\mathrm{CFM}}(\theta_R; s, A) = \ell_{\mathrm{CFM}}(\theta_0; s, A) + \tau_r \sum_{k=1}^{R} \ln\!\big(\tfrac{1}{1-\delta_k}\big)$.}

\begin{proof}
Fix $(s, A) \sim \mu_{\mathrm{pre}}$ visited by $\mathcal{D}_{r,g}^+$ (frequency $\hat{p}_g \in (0, 1)$, $A_g^+ = \sqrt{(1-\hat{p}_g)/\hat{p}_g} > 0$) and $\mathcal{D}_{r,g}^-$ (frequency $1-\hat{p}_g$, $A_g^- = -\sqrt{\hat{p}_g/(1-\hat{p}_g)} < 0$), with $J_{\mathrm{clip}}(\theta; s, A, A_g) = \min\!\big(r_\theta A_g,\, \mathrm{clip}(r_\theta, 1-\varepsilon, 1+\varepsilon) A_g\big)$, $\tau_r > 0$, $\varepsilon \in (0, 1-e^{-2})$, and non-saturated interior $r_\theta = \exp(\mathrm{clip}(-(\ell_{\mathrm{CFM}}(\theta) - \ell_{\mathrm{CFM}}(\theta_{\mathrm{ref}}))/\tau_r, -2, 2)) \in (e^{-2}, e^2) \subset [e^{-2}, e^2]$.
Because $A_g^- < 0$ reverses the minimum, $J_{\mathrm{clip}}^- = \max(r_\theta, 1-\varepsilon)\,A_g^-$, whereas $J_{\mathrm{clip}}^+ = \min(r_\theta, 1+\varepsilon)\,A_g^+$.
\begin{enumerate}
    \item \emph{Neutral Band \& Lower Restoring Guard:} For $r_\theta \in (1-\varepsilon, 1+\varepsilon)$, both terms are linear and $\hat{p}_g A_g^+ + (1-\hat{p}_g) A_g^- = 0$ cancels expected gradients identically. For $r_\theta \in (e^{-2}, 1-\varepsilon)$ on exact $\mu_{\mathrm{pre}}$, $J_{\mathrm{clip}}^- = (1-\varepsilon)A_g^-$ is constant ($\nabla_\theta J_{\mathrm{clip}}^- = 0$) while $\nabla_\theta J_{\mathrm{clip}}^+ = A_g^+\nabla_\theta r_\theta$, yielding restoring gradient $+\sqrt{\hat{p}_g(1-\hat{p}_g)}\nabla_\theta r_\theta$.
    \item \emph{Upper Clipping Asymmetry:} Whenever updates improve prefix fit to $r_\theta \in (1+\varepsilon, e^2)$, $J_{\mathrm{clip}}^+ = (1+\varepsilon)A_g^+$ is constant ($\nabla_\theta J_{\mathrm{clip}}^+ = 0$) while $J_{\mathrm{clip}}^- = r_\theta A_g^-$ stays strictly unclipped, giving
    \[
    \nabla_\theta\!\big[\hat{p}_g J_{\mathrm{clip}}^+ + (1-\hat{p}_g) J_{\mathrm{clip}}^-\big] = (1-\hat{p}_g) A_g^- \nabla_\theta r_\theta = -\sqrt{\hat{p}_g(1-\hat{p}_g)}\,\nabla_\theta r_\theta.
    \]
    Since $\nabla_\theta r_\theta = -\frac{r_\theta}{\tau_r}\nabla_\theta \ell_{\mathrm{CFM}}(\theta; s, A)$, ascending $J_{\mathrm{clip}}$ steps along $+\frac{r_\theta}{\tau_r}\sqrt{\hat{p}_g(1-\hat{p}_g)}\nabla_\theta \ell_{\mathrm{CFM}}$ (with $\sqrt{\hat{p}_g(1-\hat{p}_g)}$ peaking at $\tfrac{1}{2}$ when $\hat{p}_g = \tfrac{1}{2}$), capping shared-prefix improvement at $1+\varepsilon$.
\end{enumerate}

\emph{Proof of Proposition~\ref{prop:ratchet} (Cross-Generation Reference-Reset Ratchet):}
Suppose $\tau_r > 0$, $\varepsilon \in (0, 1-e^{-2})$, and in each generation $k \in \{1,\dots,R\}$ with reference reset $\theta_{\mathrm{ref}}^{(k)} = \theta_{k-1}$, $(s, A)$ experiences empirical negative excess---either $(s, A) \in \mathrm{supp}(\mathcal{D}_{k,g}^{-,\mathrm{pre}})\setminus\mathrm{supp}(\mathcal{A}_{k,g})$ (zero positive gradient on $(s, A)$) or a trailing negative-dominant minibatch after positive saturation at $1+\varepsilon$---so ascending $J_{\mathrm{clip}}^-$ drives $r_{\theta_k}^{(k)}(s, A) = 1 - \delta_k$ with $\delta_k \in (0, \varepsilon]$. Inside the non-saturated log-ratio interior ($1-\varepsilon > e^{-2}$), inverting Eq.~\eqref{eq:cfm_ratio} gives
\[
\ell_{\mathrm{CFM}}(\theta_k; s, A) - \ell_{\mathrm{CFM}}(\theta_{k-1}; s, A) = -\tau_r \ln(1 - \delta_k) = \tau_r \ln\!\Big(\frac{1}{1-\delta_k}\Big) > 0.
\]
Generation $k+1$ resets $\theta_{\mathrm{ref}}^{(k+1)} \leftarrow \theta_k$, re-centering $r_{\theta_k}^{(k+1)}(s, A) \equiv 1$ at the degraded loss $\ell_{\mathrm{CFM}}(\theta_k; s, A)$. Telescoping from $k=1$ to $R$ proves Eq.~\eqref{eq:ratchet_bound}.
\end{proof}

\subsection{Auxiliary Kinematic Hygiene: Legendre Seam Projection}
\label{app:proof_legendre}
\begin{lemma}[Continuous-Channel Legendre Seam Hygiene]
\label{lem:legendre_seam}
Let $\Psi \in \mathbb{R}^{W \times (d+1)}$ ($W = H + 2\Delta$, $d=3$) be the QR-orthonormalized discrete Legendre basis on $[-1, 1]$ with rows $\psi_\ell^\top$ ($\ell \in \{1,\dots,W\}$), and define the in-window seam index set $\mathcal{S}_{\mathrm{seam}}^{(t)} \triangleq \{\ell \in \{1,\dots,W\} : j_\ell \in \mathcal{S}_{\mathrm{seam}}\}$ where $j_\ell = t - \Delta + \ell - 1$ and $\mathcal{S}_{\mathrm{seam}} = \{j > 0 : j \equiv 0 \pmod{K_{\mathrm{rep}}}\}$ ($|\mathcal{S}_{\mathrm{seam}}^{(t)}| \le \lceil W / K_{\mathrm{rep}} \rceil$). Let $D_\alpha = \mathrm{diag}(d_1,\dots,d_W)$ set $d_\ell = \alpha_{\mathrm{seam}} \in (0, 1)$ for $\ell \in \mathcal{S}_{\mathrm{seam}}^{(t)}$ and $1$ elsewhere, and let $S \triangleq \sum_{\ell \in \mathcal{S}_{\mathrm{seam}}^{(t)}} \psi_\ell\psi_\ell^\top$ satisfy $(1-\alpha_{\mathrm{seam}})\|S\|_2 < 1$. Applied only to continuous channels $\mathcal{I}_{\mathrm{cont}}$ of flagged hesitation episodes ($\mathbb{I}_{\mathrm{det}}=1$; used on $\pi_{0.5}$ \textsc{LIBERO}, $H=10$, whereas $H=50/16$ suites use local $3$-/$2$-tap boundary kernels, Appendix~\ref{app:arch_specs}), $\Pi_\alpha = \Psi_{\mathrm{center}}(\Psi^\top D_\alpha \Psi)^{-1}\Psi^\top D_\alpha$ reproduces degree-$\le d$ polynomials exactly and attenuates uncorrelated zero-mean seam-impulse variance by $\alpha_{\mathrm{seam}}^2$ to leading order.
\end{lemma}
\begin{proof}
Since $d_\ell \ge \alpha_{\mathrm{seam}} > 0$ and $\mathrm{rank}(\Psi)=d+1$, $G_\alpha = \Psi^\top D_\alpha \Psi \succeq \alpha_{\mathrm{seam}} I_{d+1} \succ 0$ is invertible. For $y = \Psi c$, $\Pi_\alpha y = \Psi_{\mathrm{center}} G_\alpha^{-1}(\Psi^\top D_\alpha \Psi)c = \Psi_{\mathrm{center}} c$. For uncorrelated zero-mean seam impulses $\eta$ with $\mathrm{Cov}(\eta) = \sigma_{\mathrm{seam}}^2 P_{\mathcal{S}_{\mathrm{seam}}^{(t)}}$, $\Pi_\alpha \eta = \alpha_{\mathrm{seam}}\Psi_{\mathrm{center}} G_\alpha^{-1}\Psi^\top \eta$, and expanding $G_\alpha^{-1} = (I_{d+1} - (1-\alpha_{\mathrm{seam}})S)^{-1}$ via Neumann series under $(1-\alpha_{\mathrm{seam}})\|S\|_2 < 1$ gives $\mathrm{Tr}\,\mathrm{Cov}(\Pi_\alpha\eta) = \alpha_{\mathrm{seam}}^2\,\mathrm{Tr}\,\mathrm{Cov}(\Pi_1\eta)\big(1 + \mathcal{O}((1-\alpha_{\mathrm{seam}})\|S\|_2)\big) = \alpha_{\mathrm{seam}}^2\,\mathrm{Tr}\,\mathrm{Cov}(\Pi_1\eta) + \mathcal{O}\big(\alpha_{\mathrm{seam}}^2(1-\alpha_{\mathrm{seam}})\sigma_{\mathrm{seam}}^2(|\mathcal{S}_{\mathrm{seam}}^{(t)}|/W)^2\big)$, while leaving discrete gripper channels unmodified.
\end{proof}

\subsection{Proof of Proposition~\ref{prop:gronwall_tr} (Flow-ODE Gr\"onwall Bound, Shifted/Truncated Support, Euler Recursion, and Bridge Coupling)}
\label{app:proof_gronwall}

\noindent\textbf{Proposition~\ref{prop:gronwall_tr} (Restated: Flow-ODE Gr\"onwall Bound and Bridge Coupling).}
\emph{Suppose $x \mapsto v_\theta(x, u \mid s)$ and $v_{\theta_{\mathrm{ref}}}$ are locally $L_v$-Lipschitz along $x_u^{\mathrm{ref}}$ on $\mathcal{I}_{\mathrm{act}}$ for $u \in [0, 1]$ and $C_p \triangleq (\int_0^1 p(u)^{-1}du)^{1/2} < \infty$ ($C_p=1$ for $\mathrm{Unif}(0,1)$, $2/\sqrt{3}\approx 1.155$ for $\mathrm{Beta}(1.5,1.0)$). For every $s \in \mathcal{A}_{r,g} \cup \mathcal{D}_{r,g}^{-,\mathrm{pre}}$ and shared $\xi$ (with $(\mathbb{E}[\|\Delta v_\theta\|_2^2])^{1/2} = \sqrt{H|\mathcal{I}_{\mathrm{act}}|}\,\mathcal{R}_{\mathrm{vel}}^{1/2}$ on full horizons), $\|\hat{A}_\theta(s, \xi) - \hat{A}_{\theta_{\mathrm{ref}}}(s, \xi)\|_2 \le C_p\, e^{L_v}(\mathbb{E}_{u\sim p}[\|\Delta v_\theta(x_u^{\mathrm{ref}}, u \mid s)\|_2^2])^{1/2}$, with an $\mathcal{O}(u_0 e^{L_v})$ endpoint remainder under $u_0=10^{-3}$ shift/truncation, $N_{\mathrm{ODE}}$-step Euler factor $(1+L_v/N_{\mathrm{ODE}})^{N_{\mathrm{ODE}}}\le e^{L_v}$, and bridge-to-ODE $L^2(\xi)$ coupling shift $\le 2 C_p e^{L_v} L_v (\mathbb{E}_{u\sim p}[W_2(p_u^{\mathrm{ref}}, q_u^{\mathrm{ref}})^2])^{1/2}$ ($0$ for straight flows).}

\begin{proof}
Fix $s$ and shared noise $\xi$ at $u = 1$, and reparameterize $w = 1 - u \in [0, 1]$ so $\tilde{x}_w^\theta = x_{1-w}^\theta$, $\tilde{x}_0^\theta = \tilde{x}_0^{\mathrm{ref}} = \xi$, and $\frac{d\tilde{x}_w^\theta}{dw} = -v_\theta(\tilde{x}_w^\theta, 1-w \mid s)$.
On active channels $\mathcal{I}_{\mathrm{act}}$ (vectorized Euclidean norm $\|\cdot\|_2$, assuming inactive padded channels do not couple into active velocity outputs), let $\Delta(w) = \|\tilde{x}_w^\theta - \tilde{x}_w^{\mathrm{ref}}\|_2$ and $e(w) = \|\Delta v_\theta(\tilde{x}_w^{\mathrm{ref}}, 1-w \mid s)\|_2$. Local $L_v$-Lipschitz continuity yields $\Delta(w) \le \int_0^w (L_v \Delta(z) + e(z))\,dz$; Gr\"onwall's inequality with $\Delta(0)=0$ gives $\Delta(1) \le e^{L_v}\int_0^1 e(1-u)\,du$.
For any unshifted density $p(u) > 0$ on $(0, 1]$ with $C_p = (\int_0^1 p(u)^{-1}\,du)^{1/2} < \infty$, Cauchy--Schwarz yields
\[
\int_0^1 e(1-u)\,du \le C_p\!\left(\mathbb{E}_{u\sim p}\big[\|\Delta v_\theta(x_u^{\mathrm{ref}}, u \mid s)\|_2^2\big]\right)^{\!1/2}\!\!,
\]
proving Eq.~\eqref{eq:gronwall_bound}: $C_p = 1$ for $\mathrm{Unif}(0,1)$, and $C_p = (\int_0^1 \frac{2}{3}u^{-1/2}du)^{1/2} = 2/\sqrt{3} \approx 1.155$ for $\mathrm{Beta}(1.5, 1.0)$.
On full unmasked horizons ($\sum_{h=0}^{H-1} m_{t,h} = H$, $Z_t = H|\mathcal{I}_{\mathrm{act}}|$), multiplying Eq.~\eqref{eq:vel_tr} by $H|\mathcal{I}_{\mathrm{act}}|$ gives $(\mathbb{E}_{\mathcal{B}, u\sim p, \xi}[\|\Delta v_\theta\|_2^2])^{1/2} = \sqrt{H|\mathcal{I}_{\mathrm{act}}|}\,\mathcal{R}_{\mathrm{vel}}(\theta; \mathcal{B}, p)^{1/2}$.
Under forward-time reflection $u' = 1 - u$ (\textsc{GR00T-3B}), the ODE direction reverses identically ($w = u'$) with the same Gr\"onwall bound ($C_p=1$ on $\mathrm{Unif}(0,1)$, mapping kernel $\psi_n = 2(1-u')$ to $\psi^-(u)=2u$).
For the shifted draw $p_{\mathrm{Beta}}: u = u_0 + (1-u_0)z$ ($u_0 = 0.001$, $z \sim \mathrm{Beta}(1.5, 1.0)$), splitting $[0, 1] = [0, u_0) \cup [u_0, 1]$ adds at most $e^{L_v}u_0 \sup_{u \in [0, u_0)}e(1-u) = \mathcal{O}(u_0 e^{L_v})$ while $(\int_{u_0}^1 p_{\mathrm{Beta}}(u)^{-1}\,du)^{1/2} = (1-u_0)\frac{2}{\sqrt{3}} < \frac{2}{\sqrt{3}}$.
Likewise, for truncated $p_{\mathrm{unif}} = \mathrm{Unif}(u_0, 1-u_0)$, splitting $[0, 1] = [0, u_0) \cup [u_0, 1-u_0] \cup (1-u_0, 1]$ adds a two-sided endpoint remainder $\le 2u_0 e^{L_v}\sup_{u\in[0,u_0)\cup(1-u_0,1]}e(1-u) = \mathcal{O}(u_0 e^{L_v})$ while $(\int_{u_0}^{1-u_0} p_{\mathrm{unif}}(u)^{-1}\,du)^{1/2} = 1 - 2u_0 = 0.998 < 1$.

\emph{Discrete $N_{\mathrm{ODE}}$-Step Euler Recursion:} With step $\Delta u = 1/N_{\mathrm{ODE}}$ and grid $\tilde{u}_k = 1 - k\Delta u$, $\Delta_{k+1} \le (1 + \Delta u\, L_v)\Delta_k + \Delta u\, e_k$ ($\Delta_0=0$) unrolls via Cauchy--Schwarz to
\[
\Delta_{N_{\mathrm{ODE}}} \le \left(1 + \frac{L_v}{N_{\mathrm{ODE}}}\right)^{\!N_{\mathrm{ODE}}}\!\left(\frac{1}{N_{\mathrm{ODE}}}\sum_{k=0}^{N_{\mathrm{ODE}}-1}e_k^2\right)^{\!1/2} \le e^{L_v}\!\left(\frac{1}{N_{\mathrm{ODE}}}\sum_{k=0}^{N_{\mathrm{ODE}}-1}e_k^2\right)^{\!1/2}\!\!.
\]
\emph{Bridge-to-ODE Coupling:} Since both $v_\theta$ and $v_{\theta_{\mathrm{ref}}}$ are locally $L_v$-Lipschitz on the coupling support of $(p_u^{\mathrm{ref}}, q_u^{\mathrm{ref}})$, $\|\Delta v_\theta\|_2$ is $2L_v$-Lipschitz; under an optimal $W_2$-coupling of ODE marginal $q_u^{\mathrm{ref}}$ and linear bridge marginal $p_u^{\mathrm{ref}}$ (taking $L^2(\xi)$ expectation), $(\mathbb{E}_{q_u^{\mathrm{ref}}}\|\Delta v_\theta\|_2^2)^{1/2} \le (\mathbb{E}_{p_u^{\mathrm{ref}}}\|\Delta v_\theta\|_2^2)^{1/2} + 2L_v W_2(p_u^{\mathrm{ref}}, q_u^{\mathrm{ref}})$ (zero for straight flows). Propagating through Eq.~\eqref{eq:gronwall_bound} via Minkowski's inequality shifts the $L^2(\xi)$ ODE action-chunk error bound by at most $2 C_p e^{L_v} L_v \big(\mathbb{E}_{u\sim p}[W_2(p_u^{\mathrm{ref}}, q_u^{\mathrm{ref}})^2]\big)^{1/2}$. Anchoring $\mathcal{A}_{r,g} \cup \mathcal{D}_{r,g}^{-,\mathrm{pre}}$ bounds drift across both distributions jointly.
\end{proof}

\subsection{Proof of Proposition~\ref{prop:polar_cone} (Polar-Cone Feasibility, Tube Invariance, and Preconditioning)}
\label{app:proof_polar_cone}

\noindent\textbf{Proposition~\ref{prop:polar_cone} (Restated: Polar-Cone Feasibility, Tube Invariance, and Barrier Necessity).}
\emph{Suppose $\bar{\mathcal{L}}_{\mathrm{null}}(\theta)$ is $L_{\mathrm{null}}$-smooth on the LoRA subspace, $\|g_{\mathrm{pos}}^\perp\|_2 \le G_{\max}$, and Phase~II iterates $\theta_{r,k+1}=\theta_{r,k}-\alpha_k\tilde{g}_{\mathrm{step}}$ from $\theta_{r,0}=\theta_r^{\mathrm{anc}}$ with $0 < \alpha_k \le \alpha_{\max} \le 1/(L_{\mathrm{null}}\eta_{\mathrm{null}})$. For KKT $\lambda^\star$ of Eq.~\eqref{eq:polar_cone_qp} ($\epsilon \to 0^+$) and $\eta_{\mathrm{null}} > 0$: (1)~$\langle g_{\mathrm{null}}^{(m)}, g_{\mathrm{pos}}^\perp \rangle \ge 0$ for all $m \in \{1,\dots,M\}$; (2)~$\bar{\mathcal{L}}_{\mathrm{null}}(\theta_{r,k+1}) \le \bar{\mathcal{L}}_{\mathrm{null}}(\theta_{r,k}) - \frac{\alpha_k\eta_{\mathrm{null}}}{2}\|\bar{g}_{\mathrm{null}}\|_2^2 + \frac{L_{\mathrm{null}}\alpha_k^2}{2}\|g_{\mathrm{pos}}^\perp\|_2^2$ (valid at $\bar{g}_{\mathrm{null}}=0$), yielding the invariant tube $\bar{\mathcal{L}}_{\mathrm{null}}(\theta_{r,k}) \le \frac{L_{\mathrm{null}}\alpha_{\max}}{2\eta_{\mathrm{null}}\mu_{\mathrm{null}}}G_{\max}^2$ under $\mu_{\mathrm{null}}$-PL (whereas $\eta_{\mathrm{null}}=0$ permits worst-case $\mathcal{O}(k\alpha_{\max}^2)$ drift linear in $k$); and (3)~$\langle g_{\mathrm{pos}}, -\tilde{g}_{\mathrm{step}} \rangle = -\|g_{\mathrm{pos}}^\perp\|_2^2 - \eta_{\mathrm{null}}\langle g_{\mathrm{pos}}, \bar{g}_{\mathrm{null}} \rangle < 0$ whenever $\|g_{\mathrm{pos}}^\perp\|_2^2 > \eta_{\mathrm{null}}|\langle g_{\mathrm{pos}}, \bar{g}_{\mathrm{null}} \rangle|$.}

\begin{proof}
Let $\lambda^\star \ge 0$ minimize $\phi(\lambda) = \frac{1}{2}\lambda^\top(G_{\mathrm{anc}}^\top G_{\mathrm{anc}} + \epsilon I)\lambda + \lambda^\top G_{\mathrm{anc}}^\top g_{\mathrm{pos}}$, $g_{\mathrm{pos}}^\perp = g_{\mathrm{pos}} + G_{\mathrm{anc}}\lambda^\star$, and $\tilde{g}_{\mathrm{step}} = g_{\mathrm{pos}}^\perp + \eta_{\mathrm{null}}\bar{g}_{\mathrm{null}}$ where $\bar{g}_{\mathrm{null}} = \frac{1}{M}G_{\mathrm{anc}}\mathbf{1}_M = \nabla_\theta\bar{\mathcal{L}}_{\mathrm{null}}(\theta)$.
\begin{enumerate}
    \item \emph{KKT Feasibility:} As $\epsilon \to 0^+$, KKT stationarity gives $G_{\mathrm{anc}}^\top g_{\mathrm{pos}}^\perp \ge 0$ ($\langle g_{\mathrm{null}}^{(m)}, g_{\mathrm{pos}}^\perp\rangle \ge 0\ \forall m$, hence $\langle\bar{g}_{\mathrm{null}}, g_{\mathrm{pos}}^\perp\rangle \ge 0$) and $(\lambda^\star)^\top G_{\mathrm{anc}}^\top g_{\mathrm{pos}}^\perp = 0$. For finite ridge $\epsilon = 10^{-12}$, $G_{\mathrm{anc}}^\top g_{\mathrm{pos}}^\perp \ge -\epsilon\lambda^\star$, bounding violation by $\mathcal{O}(\epsilon\|\lambda^\star\|_2)$.
    \item \emph{Dissipative Tube \& $\eta_{\mathrm{null}} > 0$ Necessity:} By $L_{\mathrm{null}}$-smoothness at $\theta_{r,k+1} = \theta_{r,k} - \alpha_k \tilde{g}_{\mathrm{step}}$,
    \begin{align*}
    \bar{\mathcal{L}}_{\mathrm{null}}(\theta_{r,k+1}) &\le \bar{\mathcal{L}}_{\mathrm{null}}(\theta_{r,k}) - \alpha_k(1 - L_{\mathrm{null}}\alpha_k\eta_{\mathrm{null}})\langle\bar{g}_{\mathrm{null}}, g_{\mathrm{pos}}^\perp\rangle \\
    &\quad - \alpha_k\eta_{\mathrm{null}}\!\Big(1 - \frac{L_{\mathrm{null}}\alpha_k\eta_{\mathrm{null}}}{2}\Big)\|\bar{g}_{\mathrm{null}}\|_2^2 + \frac{L_{\mathrm{null}}\alpha_k^2}{2}\|g_{\mathrm{pos}}^\perp\|_2^2.
    \end{align*}
    For $0 < \alpha_k \le \frac{1}{L_{\mathrm{null}}\eta_{\mathrm{null}}}$, dropping the non-positive cross term yields Eq.~\eqref{eq:invariant_tube} (valid at $\bar{g}_{\mathrm{null}}=0$). Under $\mu_{\mathrm{null}}$-PL ($\frac{1}{2}\|\bar{g}_{\mathrm{null}}\|_2^2 \ge \mu_{\mathrm{null}}\bar{\mathcal{L}}_{\mathrm{null}}$, noting $\mu_{\mathrm{null}} \le L_{\mathrm{null}}$) and $\alpha_k \le \alpha_{\max} \le \frac{1}{L_{\mathrm{null}}\eta_{\mathrm{null}}}$, induction from Phase-II initialization $\bar{\mathcal{L}}_{\mathrm{null}}(\theta_{r,0})=0$ ($\theta_{r,0}=\theta_r^{\mathrm{anc}}$) yields $\bar{\mathcal{L}}_{\mathrm{null}}(\theta_{r,k}) \le \frac{L_{\mathrm{null}}\alpha_{\max}}{2\eta_{\mathrm{null}}\mu_{\mathrm{null}}}G_{\max}^2$. At $\eta_{\mathrm{null}}=0$, the negative contraction vanishes and the smooth upper bound accumulates $\frac{L_{\mathrm{null}}}{2}\sum_{j<k}\alpha_j^2\|g_{\mathrm{pos},j}^\perp\|_2^2$ linearly in $k$. Under diagonal \texttt{AdamW} preconditioning $P_k \succ 0$ (and momentum $\beta_1=0.9$), Euclidean orthogonality can incur worst-case preconditioned cosine violation $\frac{\kappa(P_k)-1}{\kappa(P_k)+1}$ (zero when Eq.~\eqref{eq:polar_cone_qp} is solved in $\langle u, v\rangle_{P_k}$).
    \item \emph{Positive Descent:} Complementary slackness gives $\langle g_{\mathrm{pos}}, g_{\mathrm{pos}}^\perp\rangle = \|g_{\mathrm{pos}}^\perp\|_2^2$, hence $\langle g_{\mathrm{pos}}, -\tilde{g}_{\mathrm{step}}\rangle = -\|g_{\mathrm{pos}}^\perp\|_2^2 - \eta_{\mathrm{null}}\langle g_{\mathrm{pos}}, \bar{g}_{\mathrm{null}}\rangle < 0$ whenever $g_{\mathrm{pos}}^\perp \ne 0$ and $\|g_{\mathrm{pos}}^\perp\|_2^2 > \eta_{\mathrm{null}}|\langle g_{\mathrm{pos}}, \bar{g}_{\mathrm{null}}\rangle|$ (automatically satisfied for small $\alpha_{\max}$ inside the $\mathcal{O}(\alpha_{\max})$ tube where $\|\bar{g}_{\mathrm{null}}\|_2 = \mathcal{O}(\sqrt{\alpha_{\max}})$).
\end{enumerate}
\end{proof}

\subsection{Discussion of Local Smoothness, Support Coverage, and Preconditioning}
\label{app:proof_assumptions}
Three conditions govern the practical tightness of Propositions~\ref{prop:gronwall_tr}--\ref{prop:polar_cone}:
(1)~\emph{Local Action-Expert LoRA Smoothness:} Freezing the VLM/vision encoder and updating only low-rank FP32 Action-Expert LoRA weights ($3.4\text{--}22.1$M parameters, cosine LR $\le 1.5\times 10^{-4}$, gradient clip $1.0$) restricts trajectories to a small trust-region neighborhood around $\theta_r^{\mathrm{anc}}$ where local $L_v$-Lipschitzness and $L_{\mathrm{null}}$-smoothness hold empirically.
(2)~\emph{Bridge-to-ODE Gap:} Linear conditional flow bridges match rectified ODE paths closely across $N_{\mathrm{ODE}} \in \{4, 10\}$ Euler steps, keeping $W_2(p_u^{\mathrm{ref}}, q_u^{\mathrm{ref}})$ small; $\pi_{0.5}$ suites evaluate $\mathcal{R}_{\mathrm{vel}}$ under shifted $p_{\mathrm{Beta}}$ ($C_p < 2/\sqrt{3}$), while PyTorch \textsc{SmolVLA} and \textsc{RoboTwin~2.0} evaluate negative and Phase-II $\mathcal{R}_{\mathrm{vel}}$ under $p_{\mathrm{unif}}$ ($C_p < 1$), bounding endpoint drift near $u \approx 0$ when post-divergence repulsion is active.
(3)~\emph{Minibatch Stochasticity and \texttt{AdamW} Preconditioning:} In practice, $G_{\mathrm{anc}}$ is estimated on per-anchor minibatches and stepped via \texttt{AdamW}; Appendix~\ref{app:cross_scale} (Table~\ref{tab:app_code_audit}) verifies that pre-\texttt{AdamW} Euclidean post-projection inner products satisfy $\min_m \langle g_{\mathrm{null}}^{(m)}, g_{\mathrm{pos}}^\perp \rangle = 0.0$ across logged Phase-II iterations.

%% file: sections/08_appendix_details.tex
\section{Complete Algorithmic Details, Auxiliary Formulas, and Universal Defaults}
\label{app:details}

\subsection{Universal Scale-Free Defaults and Auxiliary Equations}
\label{app:hyperparams}

Table~\ref{tab:solver_defaults} documents all scale-free defaults shared across $|\mathcal{G}|>4$ exploration suites ($10$-task $\pi_{0.5}$, $450$M \textsc{SmolVLA}, $14$-DoF \textsc{RoboTwin~2.0}), alongside the compact-suite ($|\mathcal{G}|\le 4$) and majority-solved ($\mathbb{I}_{\mathrm{exp}}=0$) regime schedules noted below.

\begin{table}[!ht]
\centering
\caption{\textbf{Universal scale-free defaults for \textsc{SOLVER}.} Zero $N_{\mathrm{params}}$ or benchmark-name switches appear in the core module; $\mathbb{I}_{\mathrm{exp}}=\mathbb{I}[\bar{p}_0\le\tfrac{1}{2}]$ gates ratio exploration ($w_{\mathrm{ratio}}/w_{\mathrm{cfm}}=0.50/0.12$ at $\mathbb{I}_{\mathrm{exp}}=1$, $0/1$ at $\mathbb{I}_{\mathrm{exp}}=0$) and repulsion ($w_{\mathrm{neg}}=0.48\,\mathbb{I}_{\mathrm{exp}}$; compact/consolidation regime schedules below).}
\label{tab:solver_defaults}
\vspace{2pt}
{\footnotesize
\renewcommand{\arraystretch}{0.88}
\begin{tabular}{@{}l c l @{\hspace{1.4em}} l c l@{}}
\toprule
\textbf{Symbol} & \textbf{Value} & \textbf{Role} & \textbf{Symbol} & \textbf{Value} & \textbf{Role} \\
\midrule
$N_0$ & $20.0$ & Global epistemic prior & $\tau_r$ & $0.25$ & CFM ratio temperature \\
$N_{\mathrm{task}}$ & $5.0$ & Per-task support prior & $\varepsilon$ & $0.20$ & Clipped ratio margin \\
$\lambda_0 / \lambda_c$ & $1.05 / 1.10$ & Base / competence TR gain & $w_{\mathrm{ratio}} / w_{\mathrm{cfm}}$ & $0.50 / 0.12$ & Ratio / CFM balance \\
$\lambda_{\mathrm{det}} / \lambda_{\mathrm{cap}}$ & $0.35 / 0.65$ & Detour gain / TR cap & $w_{\mathrm{neg}}$ & $0.48$ & Frontier divergence repulsion \\
$\kappa_{\mathrm{supp}}$ & $1.25$ & Support-reliability prior & $[a_{\min}, a_{\max}]$ & $[0.30, 1.80]$ & Advantage clip range \\
$\rho_{\mathrm{anc}}$ & $0.895$ & Relative core threshold & $f_{\min} / f_{\max}$ & $0.08 / 0.55$ & Divergence search bounds \\
$\beta_{\mathrm{anc}} / \eta_{\mathrm{null}}$ & $0.65 / 0.45$ & Phase-II mix / barrier gain & $\sigma_{\mathrm{div}} / m_{\mathrm{hor}}$ & $1.15 / 1.60$ & Envelope mult.\ / timeout cutoff \\
\bottomrule
\end{tabular}}
\end{table}

\paragraph{Auxiliary Equations ($\lambda_{\mathrm{TR}}^-$, $t_{\mathrm{commit}}$, Gripper Guard, $f_{\mathrm{det}}$).}
On failed-prefix batches $\mathcal{D}_{r,g}^{-,\mathrm{pre}}$, the velocity trust-region weight is
\begin{equation}
\label{eq:app_lambda_neg}
\lambda_{\mathrm{TR}}^-(g) =
\begin{cases}
\min\!\big(\lambda_{\mathrm{cap}},\; 0.85\lambda_0 u_g^2 + \gamma_r(0.80\lambda_c \hat{p}_g^2 + 0.50\lambda_{\mathrm{det}} f_{\mathrm{det}}(g))\big), & g \in \mathcal{G}_{\mathrm{anc}}, \\
\min\!\big(\lambda_{\mathrm{cap}},\; 0.85\,\mathbb{I}[r\ge 2 \lor N_{\mathrm{tot}}^+ \le N_0]\,\lambda_0 s_{\mathrm{epi}}^2 u_g^2\big), & g \in \mathcal{G}_{\mathrm{front}}.
\end{cases}
\end{equation}
On end-effector positions $p_t \in \mathbb{R}^3$ ($L > 24$, window $W_{\mathrm{stag}} = \min(16, \max(6, \lfloor L/10 \rfloor))$), with path length $P_t = \sum_{k=t}^{t+W_{\mathrm{stag}}-1}\|p_{k+1}-p_k\|_2$ and net displacement $D_t = \|p_{t+W_{\mathrm{stag}}} - p_t\|_2$, frame $t$ is marked stalled when $P_t < 0.015$\,m or $(P_t > 0.05\,\text{m} \land D_t / \max(P_t, 10^{-6}) < 0.35)$.
Hesitation flags trigger when the stall fraction reaches $\ge 0.18$ and $L \ge 90$ (or Cartesian separation $\delta_{\mathrm{sep}} = 0.10$\,m on $\pi_{0.5}$), placing $t_{\mathrm{commit}}$ at the last stall within $60\%$ of $L - W_{\mathrm{stag}}$ plus half-window $\lfloor W_{\mathrm{stag}}/2\rfloor$ (capped at $0.65 L$).
The proprioceptive gripper guard forces $\mathbb{I}_{\mathrm{det}} \leftarrow 0$ whenever $[0, t_{\mathrm{commit}})$ contains $\ge 6$ closed frames ($a_{\mathrm{grip}} > 0.2$) or the first $80\%$ completes a grasp--release cycle ($\ge 6$ closed followed by $\ge 4$ open $a_{\mathrm{grip}} < -0.2$; using proprioceptive gripper excursion thresholds on \textsc{SmolVLA}/\textsc{RoboTwin~2.0} and XY causal chaining on $\pi_{0.5}$ \textsc{LIBERO}), setting $f_{\mathrm{det}}(g) = |\mathcal{A}_{r,g}|^{-1}\sum_{\tau\in\mathcal{A}_{r,g}}\mathbb{I}_{\mathrm{det}}(\tau)$ (visualized on a real two-stage \textsc{LIBERO-10} rollout in Figure~\ref{fig:qualitative_embodiments}a).
For full code fidelity: on the compact $3$-task $\pi_{0.5}$ suite ($|\mathcal{G}|\le 4$), the executed schedule uses compact defaults ($\lambda_0{=}0.70, \lambda_c{=}1.15, \lambda_{\mathrm{cap}}{=}0.60, \kappa_{\mathrm{supp}}{=}2.0, \rho_{\mathrm{anc}}{=}0.80, \beta_{\mathrm{anc}}{=}0.35, w_{\mathrm{neg}}{=}0.45$, $[a_{\min},a_{\max}]{=}[0.25,2.00]$), reliability-damped $A_g^+$ scaled by $\frac{N_g^+}{N_g^++1.5}$, uniform $p_{\mathrm{rel}}^2=(\hat{p}_g/\max_k\hat{p}_k)^2$-scaled $\lambda_{\mathrm{TR}}^\pm$, smooth $\mathrm{Beta}(2,3)$ two-sided clipped suffix-repulsion weighting $w_{\mathrm{rep}}(g) = 0.45(1-u_g)\cdot 6.75\,\hat{p}_g(1-\hat{p}_g)^2$ across all tasks (including Core anchor \texttt{libero\_90:38}; fixed $\lfloor 0.55 L^-\rfloor$ negative split), and positive-only Phase~II referencing $\theta_r^{\mathrm{anc}}$ with $1:\beta_{\mathrm{anc}}$ frontier-to-anchor group weights.
On majority-solved \textsc{GR00T-3B} ($\bar{p}_0=0.607 \Rightarrow \mathbb{I}_{\mathrm{exp}}=0$, where $\mathbb{I}_{\mathrm{exp}}$ is the regime predicate selecting pure-CFM consolidation rather than an inline runtime branch), the executed consolidation runner uses raw-SR anchor partitioning ($\mathrm{SR}_g \ge \max(0.65, \mathrm{med}_k\mathrm{SR}_k)$ or $f_{\mathrm{det}}\ge 0.15\land \mathrm{SR}_g\ge 0.45$), competence-squared plus low-support velocity TR ($\lambda_{\mathrm{cap}}^\pm=0.55/0.60$), full-episode failed-rollout velocity anchoring under shifted-Beta flow-time kernel $\psi^-(u)=2u$ on $u\in[0.001,0.999]$ (rather than Subroutine~A prefix slicing), Phase-I pairwise \textsc{PCGrad}, group-normalized Phase-II mixing ($\beta_{\mathrm{anc}}{=}0.35, \eta_{\mathrm{null}}{=}0.35$) with frontier TR, Gen-$0$+latest archive merging, and $2$-tap boundary seam blending ($0.25$).

\subsection{Detailed Subroutines: Divergence Splitting and Polar-Cone Dual-QP Solver}
\label{app:subroutines}

Algorithm~\ref{alg:solver_full} provides exact implementation details for dimensionless trajectory-divergence localization (Operator~1) and the cyclic coordinate-descent solver ($S_{\mathrm{QP}} \in [50, 150]$ sweeps across runners: $50$ on $\pi_{0.5}$, $120$ on \textsc{SmolVLA}/\textsc{RoboTwin~2.0}, $150$ on \textsc{GR00T-3B}) used at every Phase-II optimization step (Operator~3). Solving the $M \times M$ dual QP ($M \le 10$) requires $<0.1$\,ms per update step on CPU/GPU and adds zero overhead at inference.

\begin{algorithm}[!t]
  \caption{\textsc{SOLVER} Subroutines: Dimensionless Divergence Split (Op.\,1) \& Dual-QP Polar-Cone Projection (Op.\,3)}
  \label{alg:solver_full}
  {\footnotesize
  \begin{algorithmic}[1]
    \STATE \textbf{Subroutine A: Dimensionless Divergence Localization} ($\tau^- = \{q_t^-\}_{t=0}^{L^--1}$, archive $\mathcal{A}_{r,g} = \{\tau_i^+\}_{i=1}^{N_g^+}$)
    \IF{$N_g^+ < 2$ \textbf{or} $L^- < 4$}
      \STATE Set $L_{\mathrm{ref}} = L^-$ ($N_g^+{=}0$) or $\min(L^-, L_1^+)$ ($N_g^+{=}1$); $t_{\mathrm{div}} \leftarrow \lfloor 0.15 L_{\mathrm{ref}} \rfloor$, $c_{\mathrm{pre}} \leftarrow \lfloor 0.45 L_{\mathrm{ref}} \rfloor$, $t_{\mathrm{end}} \leftarrow \min(L^-, \lceil m_{\mathrm{hor}} L_{\mathrm{ref}} \rceil)$; \textbf{return} $[0, c_{\mathrm{pre}}), [t_{\mathrm{div}}, t_{\mathrm{end}}), [t_{\mathrm{end}}, L^-)$.
    \ENDIF
    \STATE Compute per-channel archive std $\sigma^+ \leftarrow \max(\mathrm{std}(\mathcal{A}_{r,g}), 10^{-3})$, standardize $\tilde{q} = q / \sigma^+$, set $L_{\mathrm{ref}} = \min(L^-, L_{\mathrm{med}}^+)$, $t_{\min} \leftarrow \max(2, \lfloor f_{\min} L_{\mathrm{ref}} \rfloor)$, $t_{\max} \leftarrow \max(t_{\min}{+}1, \min(L_{\mathrm{ref}}, \lfloor f_{\max} L_{\mathrm{ref}} \rfloor))$.
    \FOR{$t = t_{\min}$ \textbf{to} $t_{\max} - 1$}
      \STATE $\bar{q}_t \leftarrow \frac{1}{N_g^+}\sum_{i=1}^{N_g^+} \tilde{q}_{\min(t, L_i^+-1)}^{(i)}$; \quad $d_t \leftarrow \min_i \|\tilde{q}_t^- - \tilde{q}_{\min(t, L_i^+-1)}^{(i)}\|_2$; \quad $\bar{\rho}_t \leftarrow \frac{1}{N_g^+}\sum_{i=1}^{N_g^+} \|\tilde{q}_{\min(t, L_i^+-1)}^{(i)} - \bar{q}_t\|_2$.
    \ENDFOR
    \STATE Compute $\rho_{\mathrm{med}} \leftarrow \mathrm{median}_t(\bar{\rho}_t)$ and threshold $\vartheta_t \leftarrow \max(\sigma_{\mathrm{div}}\bar{\rho}_t,\; \rho_{\mathrm{med}},\; 0.35)$ for $t \in [t_{\min}, t_{\max}{-}1]$.
    \STATE Set $t_{\mathrm{div}}$ to the first $t \in [t_{\min}, t_{\max}{-}3]$ with $d_t > \vartheta_t, d_{t+1} > \vartheta_{t+1}, d_{t+2} > \vartheta_{t+2}$ (fallback $t_{\max}$ if none).
    \STATE $c_{\mathrm{pre}} \leftarrow \max(t_{\mathrm{div}}, \lfloor 0.45 L_{\mathrm{ref}} \rfloor)$, \quad $t_{\mathrm{end}} \leftarrow \min(L^-, \lceil m_{\mathrm{hor}} L_{\mathrm{ref}} \rceil)$.
    \STATE \textbf{return} $\mathcal{D}^{-,\mathrm{pre}} = [0, c_{\mathrm{pre}})$, $\mathcal{D}^{-,\mathrm{fail}} = [t_{\mathrm{div}}, t_{\mathrm{end}})$, excised tail $[t_{\mathrm{end}}, L^-)$.
    \STATE \textbf{Subroutine B: Multi-Anchor Polar-Cone Dual-QP Step} ($g_{\mathrm{pos}} \in \mathbb{R}^{d_\theta}$, $G_{\mathrm{anc}} = [g_{\mathrm{null}}^{(1)}, \dots, g_{\mathrm{null}}^{(M)}] \in \mathbb{R}^{d_\theta \times M}$)
    \STATE Form Gram matrix $Q \leftarrow G_{\mathrm{anc}}^\top G_{\mathrm{anc}} + \epsilon I_M$ ($\epsilon = 10^{-12}$) and linear term $b \leftarrow G_{\mathrm{anc}}^\top g_{\mathrm{pos}}$; initialize $\lambda \leftarrow \mathbf{0}_M$.
    \FOR{$s = 1$ \textbf{to} $S_{\mathrm{QP}}$}
      \FOR{$m = 1$ \textbf{to} $M$}
        \STATE $z_m \leftarrow b_m + \sum_{j \ne m} Q_{m,j}\lambda_j$; \quad $\lambda_m \leftarrow \max\!\big(0,\; -z_m / Q_{m,m}\big)$.
      \ENDFOR
    \ENDFOR
    \STATE $g_{\mathrm{pos}}^\perp \leftarrow g_{\mathrm{pos}} + G_{\mathrm{anc}}\lambda$; \quad $\bar{g}_{\mathrm{null}} \leftarrow \frac{1}{M}\sum_{m=1}^M g_{\mathrm{null}}^{(m)}$; \quad $\tilde{g}_{\mathrm{step}} \leftarrow g_{\mathrm{pos}}^\perp + \eta_{\mathrm{null}}\bar{g}_{\mathrm{null}}$.
    \STATE \textbf{return} $\tilde{g}_{\mathrm{step}}$ for \texttt{AdamW} Action-Expert LoRA step.
  \end{algorithmic}}
\end{algorithm}

\section{Benchmarks, Task Inventory, Embodiments, and CRN Evaluation Protocol}
\label{app:benchmarks}
\label{app:arch_specs}

\begin{figure}[!ht]
  \centering
  \includegraphics[width=\textwidth]{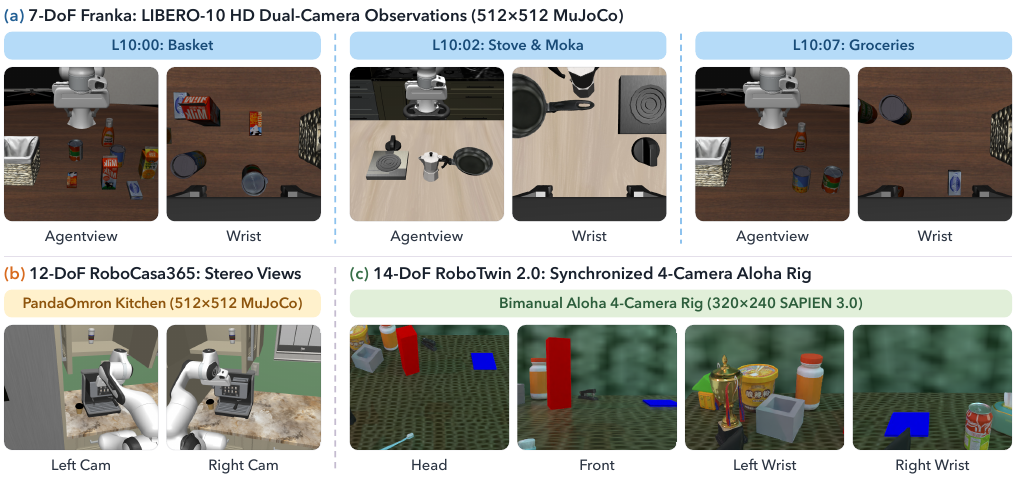}
  \vspace{-4pt}
  \caption{\textbf{Multi-camera observation and embodiment sensor atlas across evaluation suites.} \textbf{(a)}~High-resolution ($512\times 512$) third-person (\emph{Agentview}) and ego-centric (\emph{Wrist}) camera pairs across three \textsc{LIBERO-10} manipulation tasks ($0$-indexed \texttt{00}, \texttt{02}, \texttt{07}; $7$-DoF Franka, \textsc{MuJoCo}). \textbf{(b)}~Representative stereo left/right kitchen camera rig on the $12$-DoF mobile-base PandaOmron robot (\textsc{RoboCasa365}). \textbf{(c)}~Representative synchronized four-camera bimanual sensor rig (\emph{Head}, \emph{Front}, \emph{Left Wrist}, \emph{Right Wrist}) on the $14$-DoF Aloha-AgileX robot (\textsc{RoboTwin~2.0}, \textsc{SAPIEN~3.0}).}
  \label{fig:app_camera_atlas}
\end{figure}

All experiments run on dual cloud NVIDIA RTX~3090 GPUs ($48$\,GB expanded VRAM per GPU) using \texttt{AdamW} ($\beta_1=0.9, \beta_2=0.95$, gradient clip $1.0$, weight decay $10^{-10}$ on JAX $\pi_{0.5}$ and $10^{-4}$ on PyTorch suites: \textsc{GR00T-3B}, \textsc{SmolVLA}, $\pi_{0.5}$-RT) and FP32 Action-Expert LoRA weights ($16$-layer DiT head on \textsc{GR00T-3B}) with EMA tracking ($0.994/0.995/0.992$ on $\pi_{0.5}$, $0.985/0.992$ on \textsc{GR00T-3B}, $0.992$ on \textsc{SmolVLA}, $0.976$ on $\pi_{0.5}$-RT; hesitation/seam hygiene uses degree-$3$ Legendre projection on $\pi_{0.5}$ \textsc{LIBERO} [$H{=}10$, $\epsilon_{\mathrm{pre}}/\alpha_{\mathrm{seam}} = 0.45/0.15$], a local $3$-tap boundary seam kernel [$w=\frac{1}{2}(1-\alpha_{\mathrm{seam}})$, $0.25/0.35$] on $H{=}50$ suites [\textsc{SmolVLA}, \textsc{RoboTwin~2.0}], and $2$-tap seam blending [$0.25/0.25$] on \textsc{GR00T-3B} [$H{=}16$]), while keeping all vision/language encoders frozen in BF16 (\texttt{PaliGemma-2B}+\texttt{SigLIP} on $\pi_{0.5}$; \texttt{Eagle-2.5} VLM on \textsc{GR00T-N1.5-3B}; \texttt{SmolVLM2} on \textsc{SmolVLA}). Table~\ref{tab:app_benchmark_matrix} summarizes every backbone, embodiment, LoRA placement, optimization schedule, pool size, and measured runtime; Table~\ref{tab:app_task_inventory} enumerates exact task IDs and natural-language instructions across all five RSI suites plus zero-shot \textsc{LIBERO-PRO}, and Figure~\ref{fig:app_camera_atlas} displays representative multi-camera visual observations across all three robotic embodiments and both physics engines.

\begin{table}[!ht]
\centering
\caption{\textbf{Backbone, embodiment, LoRA, pool-size, and wall-clock specifications across all five RSI suites plus zero-shot \textsc{LIBERO-PRO}.} Every baseline and \textsc{SOLVER} variant shares identical backbone weights, LoRA rank/placements, rollout budgets $B_r$, unseen CRN test pools $N$, and $1.0\times$ deployment latency.}
\label{tab:app_benchmark_matrix}
\vspace{1pt}
{\scriptsize
\setlength{\tabcolsep}{2.8pt}
\renewcommand{\arraystretch}{0.94}
\resizebox{\textwidth}{!}{%
\begin{tabular}{@{}l l l c c c c l@{}}
\toprule
\textbf{Suite} & \textbf{Backbone (Stack)} & \textbf{Sim / Robot} & \textbf{$H/K_{\mathrm{rep}}/N_{\mathrm{ODE}}$} & \textbf{LoRA (Params)} & \textbf{Steps (P1+P2)} & \textbf{$B_r / N$} & \textbf{Peak LR \& Runtime\textsuperscript{$\dagger$}} \\
\midrule
\textsc{LIBERO-10} ($4$-Gen) & \textsc{GR00T-3B} (PyTorch) & \textsc{MuJoCo} / $7$-DoF Franka & $16/8/4$ & $r{=}16$ ($16$L DiT, $96$m) & $320+130$ & $48 / 80$ ($200$*) & $1.35/0.60\!\times\!10^{-4}$ (G1) \\
$3$-Task \textsc{LIBERO} & $\pi_{0.5}$ $3.3$B (JAX) & \textsc{MuJoCo} / $7$-DoF Franka & $10/5/10$ & $r{=}32$ ($22.1$M) & $850+350$ & $111 / 80$ & $5.0/2.5\!\times\!10^{-5}$; $36\text{--}40$\,m/g \\
$10$-Task \textsc{LIBERO} & $\pi_{0.5}$ $3.3$B (JAX) & \textsc{MuJoCo} / $7$-DoF Franka & $10/5/10$ & $r{=}32$ ($22.1$M) & $1000+200$ & $279 / 220$ & $5.0/2.5\!\times\!10^{-5}$; $85\text{--}101$\,m/g \\
\textsc{RoboCasa365} & \textsc{SmolVLA} $450$M (PT) & \textsc{MuJoCo} / $12$-DoF Panda & $50/15/10$ & $r{=}16$ ($3.42$M) & $90/30, 65/25$ & $72 / 120$ & $3.5/1.6\!\times\!10^{-5}$; $1.45$\,h tot. \\
\textsc{RoboTwin~2.0} & $\pi_{0.5}$-RT $3.3$B (PT) & \textsc{SAPIEN} / $14$-DoF Aloha & $50/12/10$ & $r{=}16$ ($6.93$M) & $110/25, 85/20$ & $60 / 70$ & $4.8/2.2\!\times\!10^{-5}$; $3.55$\,h tot. \\
\textsc{LIBERO-PRO} (0-S) & $\pi_{0.5}$ $3.3$B (Held-out) & \textsc{MuJoCo} / $7$-DoF Franka & $10/5/10$ & Eval-only & $0$ (0-shot) & $0 / 144$ & $24$ tasks $\times 6$ CRN eps \\
\bottomrule
\end{tabular}}\par\vspace{1.5pt}
{\scriptsize *\textsc{GR00T-3B} evaluates $N{=}80$ eps/seed on Target-$4$ ($\times 3$ seeds $= 240$ eps/gen) plus $N{=}200$ eps across all $10$ \textsc{LIBERO-10} tasks; $96$m $= 96$ LoRA linear modules across the $16$-layer DiT head. \textsuperscript{$\dagger$}Listed LRs give Gen-$1$ P1/P2 peak LRs (Gen-$2$: $3.8/1.8\!\times\!10^{-5}$ on $3$T $\pi_{0.5}$, $4.4/2.2\!\times\!10^{-5}$ on $10$T $\pi_{0.5}$, $2.2/1.6\!\times\!10^{-5}$ on \textsc{SmolVLA}, $3.4/1.6\!\times\!10^{-5}$ on \textsc{RoboTwin~2.0}; \textsc{GR00T-3B} decays to $0.75/0.35\!\times\!10^{-4}$ by Gen~$4$).}}
\end{table}

\begin{table}[!t]
\centering
\caption{\textbf{Exact task identifiers, splits, and natural-language instructions across all evaluation benchmarks.} The $3$-task $\pi_{0.5}$ suite uses the three starred tasks (\texttt{libero\_90:38,63} and \texttt{libero\_goal\_ood:08}); the $10$-task suite uses all ten rows in Panel~A.}
\label{tab:app_task_inventory}
\vspace{1pt}
{\scriptsize
\setlength{\tabcolsep}{3.5pt}
\renewcommand{\arraystretch}{0.90}
\begin{tabular}{@{}l l >{\raggedright\arraybackslash}p{9.2cm} c@{}}
\toprule
\textbf{Suite / Task ID} & \textbf{Split / Role} & \textbf{Task Description / Natural-Language Instruction} & \textbf{Test ($N$)} \\
\midrule
\multicolumn{4}{@{}l}{\textit{\textbf{A.} $\pi_{0.5}$ Multi-Task \textsc{LIBERO} ($3$-Task* $N{=}80$ [$40,20,20$], $B_r{=}111$ [$51,30,30$]; $10$-Task $N{=}220$, $B_r{=}279$)}} \\
\texttt{libero\_90:38}* & Core ($3$T \& $10$T) & ``put the right moka pot on the stove'' & $40$ \\
\texttt{libero\_90:63}* & Frontier ($3$T \& $10$T) & ``stack the left bowl on the right bowl and place them in the tray'' & $20$ \\
\texttt{libero\_goal\_ood:08}* & Goal-OOD ($3$T \& $10$T) & ``put the cream cheese on the stove'' & $20$ \\
\texttt{libero\_90:59} & In-Domain ($10$T) & ``pick up the tomato sauce and put it in the tray'' & $20$ \\
\texttt{libero\_90:60} & In-Domain ($10$T) & ``pick up the black bowl on the left and put it in the tray'' & $20$ \\
\texttt{libero\_90:64} & Mirror-Stack ($10$T) & ``stack the right bowl on the left bowl and place them in the tray'' & $20$ \\
\texttt{libero\_goal\_ood:00} & Goal-OOD ($10$T) & ``put the cream cheese in the basket'' & $20$ \\
\texttt{libero\_goal\_ood:03} & Goal-OOD ($10$T) & ``put the tomato sauce on top of the cabinet'' & $20$ \\
\texttt{libero\_goal\_ood:07} & Goal-OOD ($10$T) & ``put the cream cheese on the plate'' & $20$ \\
\texttt{libero\_spatial\_ood:08} & Spatial-OOD ($10$T) & ``put the bowl at table center on the cabinet'' & $20$ \\
\midrule
\multicolumn{4}{@{}l}{\textit{\textbf{B.} Other Four Benchmark Suites (Exact Task Splits)}} \\
\textsc{GR00T-3B LIBERO-10} & Target-$4$ / Mast.-$6$ & Target-$4$: \texttt{libero\_10:00,02,08,09}; Mastered-$6$: \texttt{01,03,04,05,06,07} & $80/120$ \\
\textsc{SmolVLA RoboCasa} & $6$ Unseen Kitchens & \texttt{CloseFridge}, \texttt{TurnOnElectricKettle}, \texttt{OpenStandMixerHead}, \texttt{SlideDishwasherRack}, \texttt{OpenDrawer}, \texttt{CloseToasterOvenDoor} & $120$ \\
\textsc{RoboTwin~2.0} & $5$ Bimanual Tasks & \texttt{adjust\_bottle}, \texttt{click\_alarmclock}, \texttt{click\_bell}, \texttt{place\_container\_plate}, \texttt{turn\_switch} & $70$ \\
\textsc{LIBERO-PRO} (0-S) & $24$ Counterfactual & $8$ \texttt{spatial\_swap} + $8$ \texttt{goal\_swap} + $8$ \texttt{spatial\_env} perturbations (held out) & $144$ \\
\bottomrule
\end{tabular}}
\end{table}

\paragraph{SHA-$256$-Locked Common Random Numbers (CRN) Protocol.}
Every evaluation seed $\mathcal{S}_g^{\mathrm{test}}$ is strictly disjoint from practice seeds $\mathcal{S}_g^{\mathrm{prac}}$ and hashed via SHA-$256$ to fix both simulator initial states and initial flow-matching Gaussian noise draws $\xi \sim \mathcal{N}(0, I_{H\times d_{\max}})$ across all compared arms. Pairing every episode identically removes Monte Carlo evaluation variance and enables exact paired Win/Loss contingency tables, exact binomial McNemar significance tests, and $10{,}000$-replicate paired multinomial Bootstrap $95\%$ confidence intervals.

\section{Extended Related Work and Fair Baseline Implementations}
\label{app:baselines}

\subsection{Extended Related Work and VLA Adaptation Positioning}
\label{app:extended_related}

To complement the concise positioning in Section~\ref{sec:related_work}, we detail how \textsc{SOLVER} contrasts with four active threads of Vision-Language-Action (VLA) modeling, reasoning, and post-training:

\noindent\textbf{Embodied VLA Architectures, Reasoning, and Data-Efficient Adaptation.}
Large cross-embodiment manipulation corpora~\citep{oneill2024openx,walke2023bridgedatav2} and reproducible simulation suites~\citep{liu2023libero,nasiriany2024robocasa,nasiriany2026robocasa365,chen2025robotwin2} have enabled generalist VLAs ranging from autoregressive transformers~\citep{brohan2023rt1,brohan2023rt2,kim2024openvla,pertsch2025fast} to text-aware, spatial, and latent-action architectures~\citep{huang2025otter,qu2025spatialvla,bu2025univla} and diffusion/flow-matching action experts~\citep{octo2024,black2024pi0,black2025pi05,bjorck2025groot,shukor2025smolvla,liu2025rdt1b,liang2026discretediffusionvla}. A parallel wave equips VLAs with explicit textual or visual Chain-of-Thought~\citep{zawalski2025ecot,wen2025diffusionvla,zhao2025cotvla,shou2026halo}, continuous latent reasoning with adaptive early exit~\citep{bai2026laravla,lei2026avavla}, parallel chunk fine-tuning~\citep{kim2025openvlaoft}, future-oriented token conditioning~\citep{nguyen2026foca}, or efficient sim-to-real video augmentation~\citep{hui2026seeingrealism}. These works primarily improve supervised representation, data synthesis, or test-time reasoning, making them orthogonal to \textsc{SOLVER}, which stabilizes multi-generation closed-loop weight self-improvement from binary outcomes alone.

\noindent\textbf{Test-Time Adaptation, World Models, and External-Verifier Post-Training.}
A major thread improves pretrained VLAs without modifying action-expert gradients from binary rollouts alone by adding auxiliary models or memory at inference or training time: retrieval-augmented VLA adaptation~\citep{jang2026ravla} caches expert trajectory segments to condition action generation at test time; video world-model flywheels~\citep{jang2025dreamgen,zhu2025wmpo,yang2026rise} roll out synthetic video futures for imagination-based training; and VLM or process-reward verifiers~\citep{kwok2025cover,dai2025racer,zhang2025rewind,liu2026lifelongrft} generate dense semantic feedback or language corrections. While effective when extra models or expert context buffers are available, these approaches incur substantial test-time latency, retrieval memory, or video-hallucination error. \textsc{SOLVER} targets the stricter $1.0\times$-inference, binary-outcome setting where the deployed policy retains exact base-VLA latency and relies solely on proprioception to isolate error windows.

\noindent\textbf{Flow/Diffusion Policy RL and Preference Optimization.}
Continuous action-chunk VLAs~\citep{black2024pi0,black2025pi05,bjorck2025groot,shukor2025smolvla,chi2023diffusion} lack closed-form action log-probabilities, motivating denoising-chain RL~\citep{zhang2025reinflow,li2026rfm,gao2026entropyfm}, latent or residual steering~\citep{xiao2025pld,wagenmaker2025dsrl}, advantage-conditioned experience~\citep{amin2025pi06}, and clipped CFM loss-reduction surrogates such as \textsc{FPO}~\citep{mcallister2025fpo}, \textsc{SimpleVLA-RL}~\citep{li2026simplevlarl,hu2026naturalcontinual}, \textsc{RIPT-VLA}~\citep{tan2025riptvla}, and \textsc{Diffusion-DPO}~\citep{wallace2024diffusiondpo}. Across iterative generations, broadcasting negative episode rewards uniformly across failed trajectories triggers Propositions~\ref{prop:prefix_asymmetry}--\ref{prop:ratchet}, eroding valid shared approach and grasp prefixes. \textsc{SOLVER} resolves this failure mode by splitting each failed rollout at $t_{\mathrm{div}}$, anchoring $[0, c_{\mathrm{pre}})$ alongside the positive archive, and applying competence-gated ($\mathbb{I}_{\mathrm{exp}}$) repulsion strictly on post-divergence windows $[t_{\mathrm{div}}, t_{\mathrm{end}})$.

\noindent\textbf{Continual Multi-Task Optimization for VLA Consolidation.}
Continual and multi-task learners guard prior skills via weight-space anchoring (\textsc{L2-SP}~\citep{li2018l2sp}), confidence-weighted imitation (\textsc{ConSFT}~\citep{zhang2026consft}), bridge priors~\citep{zhong2026resvla}, continual RL schedules~\citep{hu2026naturalcontinual,kim2026accrue}, or gradient surgery (\textsc{PCGrad}~\citep{yu2020pcgrad}, \textsc{CAGrad}~\citep{liu2021cagrad}, \textsc{GEM}/\textsc{A-GEM}~\citep{lopezpaz2017gem,chaudhry2019agem}, \textsc{GPM}~\citep{saha2021gpm}). Weight-space penalties do not directly control integrated ODE action-chunk drift, while pairwise or positive-loss gradient projections leave second-order $\mathcal{O}(\alpha_k^2)$ velocity-field drift unbounded across steps ($\eta_{\mathrm{null}}=0$). \textsc{SOLVER} couples $C_p$-admissible flow-velocity anchoring (Proposition~\ref{prop:gronwall_tr}) with an $M$-anchor velocity-drift polar-cone dual QP and explicit Lyapunov restoring barrier $\eta_{\mathrm{null}}\bar{g}_{\mathrm{null}}$ (Proposition~\ref{prop:polar_cone}).

\subsection{Fair Baseline Objectives and Shared Hygiene Controls}
\label{app:baseline_table_sec}

All seven external baselines and our Positive-Only Velocity TR ablation are implemented inside the exact same training/evaluation harness, sharing identical pretrained checkpoints $\theta_0$, identical FP32 Action-Expert-only LoRA placements (frozen BF16 VLM/vision backbone guaranteeing step-$0$ behavioral equivalence), identical active-DoF masking (Eq.~\eqref{eq:masked_cfm}), damped terminal seating ($\rho_{\mathrm{seat}}=0.85$), identical $1$-shot rollout budgets $B_r$, and identical optimizer step counts (continuous-channel Legendre replan smoothing applies only to flagged hesitation episodes under \textsc{SOLVER}). Table~\ref{tab:app_baselines} details every baseline objective and hyperparameter alignment.

\begin{table}[!ht]
\centering
\caption{\textbf{Side-by-side comparison of all seven external baselines, ablations, and \textsc{SOLVER}.} All methods share identical LoRA architectures, rollout budgets, optimizer step counts, and the four shared hygiene controls.}
\label{tab:app_baselines}
\vspace{1pt}
{\scriptsize
\setlength{\tabcolsep}{2.8pt}
\renewcommand{\arraystretch}{0.94}
\resizebox{\textwidth}{!}{%
\begin{tabular}{@{}l l c c c l@{}}
\toprule
\textbf{Method} & \textbf{Flow-Matching Adaptation \& Objective} & \textbf{$\mathcal{D}^-$} & \textbf{Vel.\ TR} & \textbf{Proj.} & \textbf{Key Hyperparameters} \\
\midrule
\textsc{ReST}~\citep{gulcehre2023rest} & Iterative CFM imitation on verified archive $\mathcal{A}_{r,g}$ & No & No & No & Shared archive, LR, EMA \\
\textsc{ReST+L2-SP}~\citep{li2018l2sp} & \textsc{ReST} + weight-space penalty $\lambda_{\mathrm{L2}}\|\theta - \theta_{\mathrm{ref}}\|_2^2$ & No & Weight & No & $\lambda_{\mathrm{L2}} = 0.025$ on LoRA \\
\textsc{ReST+PCGrad}~\citep{yu2020pcgrad} & \textsc{ReST} + pairwise $K\times K$ Gram-space surgery & No & No & Pairwise & Exact per-task projection \\
\textsc{ConSFT}~\citep{zhang2026consft} & Confidence-weighted CFM: $\mathrm{sg}[\exp(-\ell/\tau)]\cdot\ell$ & No & Implicit & No & $\tau = 0.20$ on archive \\
\textsc{SimpleVLA-RL}~\citep{li2026simplevlarl,hu2026naturalcontinual} & Clipped outcome-broadcast CFM ratio (Eq.~\eqref{eq:cfm_ratio}) $+ 0.10\ell_{\mathrm{CFM}}$ & Full $\tau^-$ & No & No & $\tau_r{=}0.25, \varepsilon{=}0.20$ \\
\textsc{FPO}~\citep{mcallister2025fpo} & Clipped CFM policy-gradient ratio $+ 0.25\ell_{\mathrm{CFM}}$* & Full $\tau^-$ & No & No & $\tau_r{=}0.50, \varepsilon{=}0.20$* \\
\textsc{Diffusion-DPO}~\citep{wallace2024diffusiondpo} & Paired flow preference on $(\tau^+, \tau^-)$ $+ 0.25\ell_{\mathrm{CFM}}$ & Full $\tau^-$ & No & No & $\beta_{\mathrm{DPO}} = 2.0$ \\
Pos.-Only Vel.\ TR & \textsc{ReST} + Phase-I velocity TR $\mathcal{R}_{\mathrm{vel}}$ on $\mathcal{D}^+$ only & No & $\mathcal{D}^+$ & No & No $\mathcal{D}^{-,\mathrm{pre}}$ \& no QP \\
\midrule
\rowcolor{solverApp}\textbf{\textsc{SOLVER}} & Op.\,1 guard + Op.\,2 $\mathbb{I}_{\mathrm{exp}}$-gated $C_p$-TR + Op.\,3 Polar-Cone & Split $\tau^-$ & $\mathcal{A}\cup\mathcal{D}^{-,\mathrm{pre}}$ & $M$-QP & Table~\ref{tab:solver_defaults} ($w_{\mathrm{neg}}{=}0.48\,\mathbb{I}_{\mathrm{exp}}$) \\
\quad w/o Failure Repulsion & \textsc{SOLVER} ablation setting $w_{\mathrm{neg}}=0$ on $\bar{p}_0\le\tfrac{1}{2}$ & Prefix & $\mathcal{A}\cup\mathcal{D}^{-,\mathrm{pre}}$ & $M$-QP & $w_{\mathrm{neg}}=0$ \\
\quad w/ Forced Repulsion & \textsc{SOLVER} ablation forcing $\mathbb{I}_{\mathrm{exp}}=1$ on \textsc{GR00T-3B} & Split $\tau^-$ & $\mathcal{A}\cup\mathcal{D}^{-,\mathrm{pre}}$ & $M$-QP & Ungated $w_{\mathrm{neg}}=0.48$ \\
\bottomrule
\end{tabular}}\par\vspace{1.5pt}
{\scriptsize *\textsc{FPO} uses $\tau_r{=}0.50, +0.25\ell_{\mathrm{CFM}}$ on $\pi_{0.5}$/\textsc{SmolVLA}, and $\tau_r{=}0.25, +0.10\ell_{\mathrm{CFM}}$ on the \textsc{GR00T-3B} runner.}}
\end{table}

\section{Full Per-Seed, Per-Task, and Statistical Reliability Breakdown}
\label{app:full_results}

\begin{figure}[!ht]
  \centering
  \includegraphics[width=\textwidth]{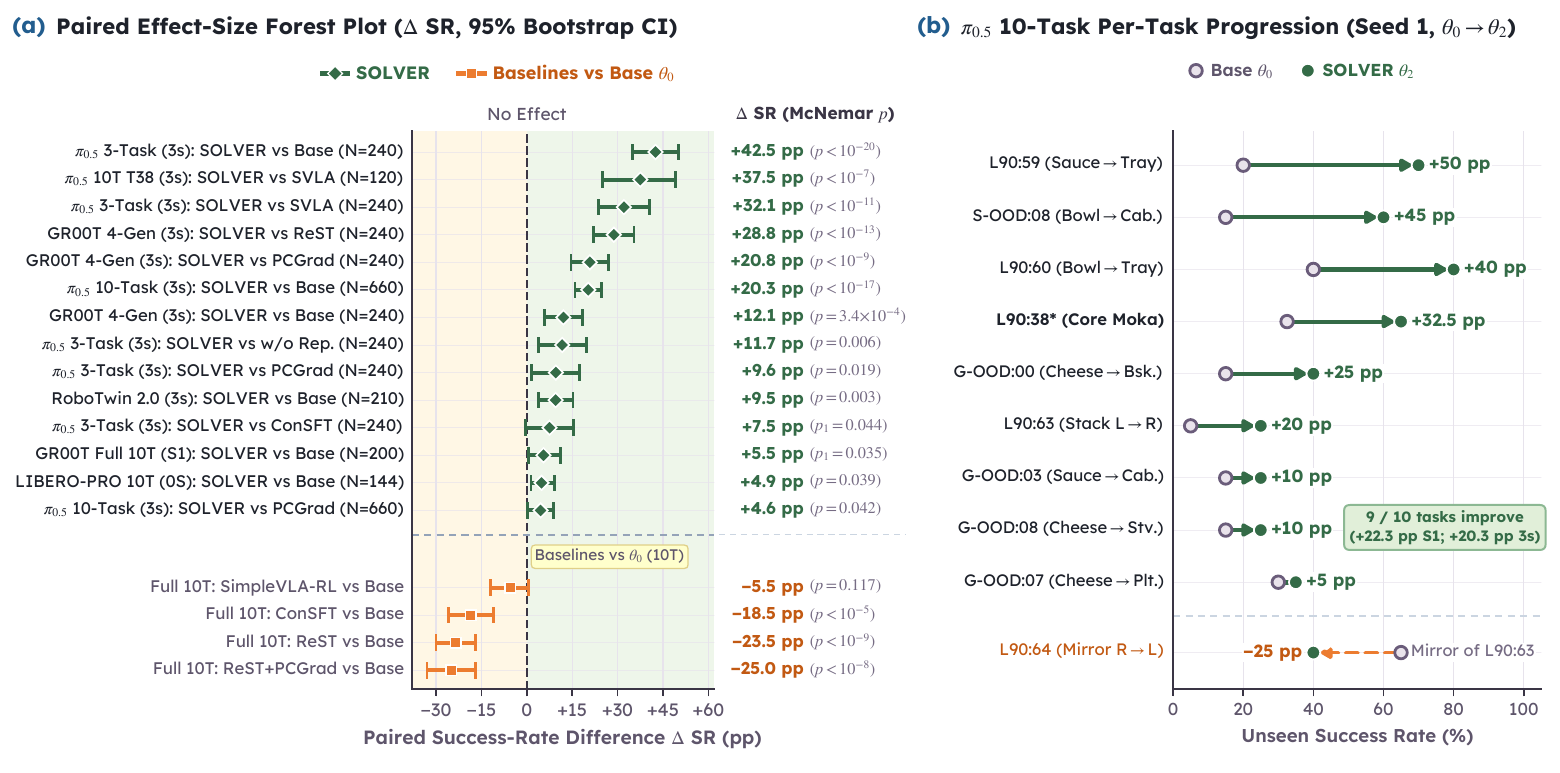}
  \vspace{-4pt}
  \caption{\textbf{Paired statistical reliability forest plot and $10$-task per-task progression.} \textbf{(a)}~Paired success-rate differences ($\Delta$\,SR) with $10{,}000$-replicate multinomial Bootstrap $95\%$ CIs and exact binomial McNemar $p$-values ($p_1$: one-sided) across all $18$ paired CRN comparisons in Table~\ref{tab:app_statistical_tests}: $13/14$ \textsc{SOLVER} $95\%$ CIs lie strictly above zero ($+4.6$ to $+42.5$\,pp; \textsc{SOLVER} vs.\ \textsc{ConSFT} spans $[-0.42,+15.42]$, one-sided $p_1=0.044$), whereas all four baseline point estimates on full $10$-task \textsc{GR00T-3B} drop below $\theta_0$ ($-5.5$ to $-25.0$\,pp). \textbf{(b)}~Seed-$1$ per-task unseen progression ($\theta_0 \to \theta_2$, $N=220$) on $\pi_{0.5}$ $10$-task \textsc{LIBERO} (Table~\ref{tab:app_per_task_suites}A): \textsc{SOLVER} advances $9/10$ tasks ($+5$ to $+50$\,pp, $+22.3$\,pp S1 micro; $+20.3$\,pp $3$-seed), regressing only on the left--right mirror task \texttt{L90:64} (Appendix~\ref{app:failures}).}
  \label{fig:app_stats_pertask}
\end{figure}

\begin{figure}[!ht]
  \centering
  \includegraphics[width=\textwidth]{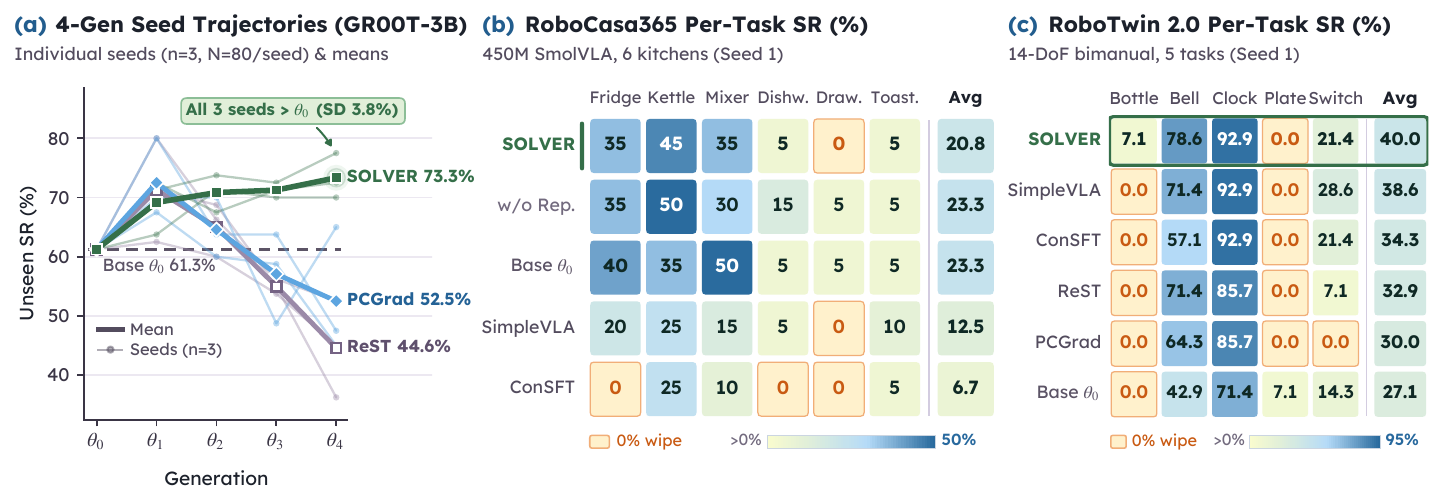}
  \vspace{-4pt}
  \caption{\textbf{Seed-level monotonicity and cross-embodiment per-task heatmaps.} \textbf{(a)}~All $3$ individual training seeds (thin lines) and means (bold) across $4$ recursive generations on \textsc{GR00T-3B} Target-$4$ (Table~\ref{tab:app_per_seed}A): every \textsc{SOLVER} seed remains strictly above $\theta_0$ with tight dispersion ($73.3\% \pm 3.8\%$), while all \textsc{ReST} and $2/3$ \textsc{ReST+PCGrad} seeds collapse below $\theta_0$. \textbf{(b)}~Seed-$1$ per-task matrix on $450$M \textsc{SmolVLA} across $6$ unseen \textsc{RoboCasa365} kitchens (Table~\ref{tab:app_per_task_suites}B; $3$-seed \textsc{SOLVER} mean $19.7\%$), highlighting $0\%$ wipes under \textsc{ConSFT} ($4/6$ tasks) vs.\ skill preservation and gains on \texttt{Kettle} ($45\%\text{--}50\%$) under \textsc{SOLVER}. \textbf{(c)}~Seed-$1$ per-task matrix on $14$-DoF bimanual \textsc{RoboTwin~2.0} (Table~\ref{tab:app_per_task_suites}C; $3$-seed \textsc{SOLVER} mean $36.7\%$), where \textsc{SOLVER} leads at $40.0\%$ and uniquely solves \texttt{adjust\_bottle}.}
  \label{fig:app_seeds_heatmaps}
\end{figure}

To complement the aggregated curves in Figure~\ref{fig:main_results} and main Tables~\ref{tab:cross_backbone_embodiment}--\ref{tab:libero_pro}, Tables~\ref{tab:app_per_seed}--\ref{tab:app_per_task_suites} report every underlying seed outcome, paired statistical significance test, and per-task success rate directly from our frozen experimental ledger. Figure~\ref{fig:app_stats_pertask} visualizes all $18$ paired Bootstrap effect-size intervals from Table~\ref{tab:app_statistical_tests} alongside the $\pi_{0.5}$ $10$-task per-task progression ($\theta_0 \to \theta_2$, Seed~$1$), while Figure~\ref{fig:app_seeds_heatmaps} exposes individual $3$-seed trajectories on $4$-generation \textsc{GR00T-3B} and Seed-$1$ per-task performance matrices on \textsc{RoboCasa365} and \textsc{RoboTwin~2.0}.

\begin{table}[!ht]
\centering
\caption{\textbf{Complete per-seed raw outcomes across all multi-seed experiments.} Every cell gives exact unseen episode counts and percentages under identical CRN pools.}
\label{tab:app_per_seed}
\vspace{1pt}
{\scriptsize
\setlength{\tabcolsep}{3.5pt}
\renewcommand{\arraystretch}{0.86}
\resizebox{\textwidth}{!}{%
\begin{tabular}{@{}l l c c c c@{}}
\toprule
\textbf{Suite \& Method} & \textbf{Gen.} & \textbf{Seed~1} & \textbf{Seed~2} & \textbf{Seed~3} & \textbf{3-Seed Mean $\pm$ SD (Pooled)} \\
\midrule
\multicolumn{6}{@{}l}{\textit{\textbf{A.} $3.0$B \textsc{GR00T-N1.5-3B} $4$-Gen \textsc{LIBERO-10} Target-$4$ ($N{=}80$/seed, Base $\theta_0 = 61.25\%$ [$49/80$])}} \\
\textsc{ReST} & $\theta_1 / \theta_2 / \theta_3 / \theta_4$ & $57/80 \to 55/80 \to 44/80 \to 29/80$ & $50/80 \to 48/80 \to 43/80 \to 36/80$ & $64/80 \to 53/80 \to 45/80 \to 42/80$ & $\theta_4$: $44.58\% \pm 8.13\%$ ($107/240$) \\
\textsc{ReST + PCGrad} & $\theta_1 / \theta_2 / \theta_3 / \theta_4$ & $54/80 \to 48/80 \to 47/80 \to 36/80$ & $64/80 \to 51/80 \to 51/80 \to 38/80$ & $56/80 \to 56/80 \to 39/80 \to 52/80$ & $\theta_4$: $52.50\% \pm 10.90\%$ ($126/240$) \\
\rowcolor{solverApp}\textbf{\textsc{SOLVER}} & $\theta_1 / \theta_2 / \theta_3 / \theta_4$ & $57/80 \to 59/80 \to 58/80 \to \mathbf{62/80}$ & $51/80 \to 57/80 \to 56/80 \to 56/80$ & $58/80 \to 54/80 \to 57/80 \to 58/80$ & $\theta_4$: $\mathbf{73.33\% \pm 3.82\%}$ ($\mathbf{176/240}$) \\
\midrule
\multicolumn{6}{@{}l}{\textit{\textbf{B.} $3.3$B $\pi_{0.5}$ $3$-Task \textsc{LIBERO} ($N{=}80$/seed, Base $\theta_0 = 21.25\%$ [$17/80$])}} \\
\textsc{ReST} & $\theta_1 \to \theta_2$ & $28/80 \to 34/80$ ($42.50\%$) & $33/80 \to 35/80$ ($43.75\%$) & $30/80 \to 31/80$ ($38.75\%$) & $\theta_2$: $41.67\% \pm 2.60\%$ ($100/240$) \\
\textsc{SimpleVLA-RL} & $\theta_1 \to \theta_2$ & $44/80 \to 22/80$ ($27.50\%$) & $41/80 \to 18/80$ ($22.50\%$) & $42/80 \to 36/80$ ($45.00\%$) & $\theta_2$: $31.67\% \pm 11.81\%$ ($76/240$) \\
\textsc{ReST + PCGrad} & $\theta_1 \to \theta_2$ & $39/80 \to 42/80$ ($52.50\%$) & $33/80 \to 42/80$ ($52.50\%$) & $39/80 \to 46/80$ ($57.50\%$) & $\theta_2$: $54.17\% \pm 2.89\%$ ($130/240$) \\
\textsc{ConSFT} & $\theta_1 \to \theta_2$ & $31/80 \to 42/80$ ($52.50\%$) & $35/80 \to 40/80$ ($50.00\%$) & $35/80 \to 53/80$ ($66.25\%$) & $\theta_2$: $56.25\% \pm 8.75\%$ ($135/240$) \\
\quad w/o Failure Repulsion ($w_{\mathrm{neg}}{=}0$) & $\theta_1 \to \theta_2$ & $37/80 \to 44/80$ ($55.00\%$) & $41/80 \to 37/80$ ($46.25\%$) & $41/80 \to 44/80$ ($55.00\%$) & $\theta_2$: $52.08\% \pm 5.05\%$ ($125/240$) \\
\rowcolor{solverApp}\textbf{\textsc{SOLVER}} & $\theta_1 \to \theta_2$ & $42/80 \to 53/80$ ($66.25\%$) & $49/80 \to \mathbf{54/80}$ ($67.50\%$) & $38/80 \to 46/80$ ($57.50\%$) & $\theta_2$: $\mathbf{63.75\% \pm 5.45\%}$ ($\mathbf{153/240}$) \\
\midrule
\multicolumn{6}{@{}l}{\textit{\textbf{C.} $3.3$B $\pi_{0.5}$ $10$-Task \textsc{LIBERO} ($N{=}220$/seed, Base $\theta_0 = 25.91\%$ [$57/220$])}} \\
\textsc{ReST + PCGrad} & $\theta_1 \to \theta_2$ & $87/220 \to 87/220$ ($39.55\%$) & $87/220 \to 98/220$ ($44.55\%$) & $84/220 \to 90/220$ ($40.91\%$) & $\theta_2$: $41.67\% \pm 2.58\%$ ($275/660$) \\
\textsc{SimpleVLA-RL} & $\theta_1 \to \theta_2$ & $107/220 \to 107/220$ ($48.64\%$) & $100/220 \to 80/220$ ($36.36\%$) & $97/220 \to 102/220$ ($46.36\%$) & $\theta_2$: $43.79\% \pm 6.53\%$ ($289/660$) \\
\quad w/o Failure Repulsion ($w_{\mathrm{neg}}{=}0$) & $\theta_1 \to \theta_2$ & $78/220 \to 91/220$ ($41.36\%$) & $87/220 \to 85/220$ ($38.64\%$) & $81/220 \to 82/220$ ($37.27\%$) & $\theta_2$: $39.09\% \pm 2.08\%$ ($258/660$) \\
\rowcolor{solverApp}\textbf{\textsc{SOLVER}} & $\theta_1 \to \theta_2$ & $90/220 \to \mathbf{106/220}$ ($48.18\%$) & $89/220 \to 97/220$ ($44.09\%$) & $90/220 \to 102/220$ ($46.36\%$) & $\theta_2$: $\mathbf{46.21\% \pm 2.05\%}$ ($\mathbf{305/660}$) \\
\midrule
\multicolumn{6}{@{}l}{\textit{\textbf{D.} $450$M \textsc{SmolVLA} \textsc{RoboCasa365} ($N{=}120$/seed, Base $23.33\%$) \& $14$-DoF \textsc{RoboTwin~2.0} ($N{=}70$/seed, Base $27.14\%$)}} \\
\rowcolor{solverApp}\textbf{\textsc{SOLVER} (\textsc{SmolVLA} $450$M)}* & $\theta_1 \to \theta_2$ & $23/120 \to 25/120$ ($20.83\%$) & $26/120 \to 25/120$ ($20.83\%$) & $23/120 \to 21/120$ ($17.50\%$) & $\theta_2$: $\mathbf{19.72\% \pm 1.92\%}$ ($\mathbf{71/360}$) \\
\rowcolor{solverApp}\textbf{\textsc{SOLVER} (\textsc{RoboTwin~2.0})} & $\theta_1 \to \theta_2$ & $20/70 \to \mathbf{28/70}$ ($40.00\%$) & $21/70 \to 25/70$ ($35.71\%$) & $21/70 \to 24/70$ ($34.29\%$) & $\theta_2$: $\mathbf{36.67\% \pm 2.97\%}$ ($\mathbf{77/210}$) \\
\bottomrule
\end{tabular}}\par\vspace{1.5pt}
{\scriptsize *\textsc{SmolVLA} Seed~$1$ used an earlier core revision admitting two anchors (\texttt{OpenStandMixerHead}, \texttt{TurnOnElectricKettle}), whereas Seeds~$2\text{--}3$ used the frozen Table~\ref{tab:solver_defaults} core (\texttt{TurnOnElectricKettle} single Gen-$1$ anchor; Gen-$2$: \texttt{MixerHead}+\texttt{Kettle} on S2, \texttt{MixerHead} on S3); all three seeds beat all seven baselines ($17.50\%\text{--}20.83\%$ vs.\ $6.67\%\text{--}15.00\%$).}}
\end{table}

\begin{table}[!ht]
\centering
\caption{\textbf{Paired statistical reliability audit across primary comparisons.} All intervals use $10{,}000$-replicate paired multinomial Bootstrap on SHA-$256$-locked CRN episodes; $p$-values use exact binomial McNemar tests on paired Win/Loss ($W/L$) counts.}
\label{tab:app_statistical_tests}
\vspace{1pt}
{\scriptsize
\setlength{\tabcolsep}{3.8pt}
\renewcommand{\arraystretch}{0.79}
\resizebox{\textwidth}{!}{%
\begin{tabular}{@{}l l c c c c c@{}}
\toprule
\textbf{Benchmark Suite} & \textbf{Paired Comparison} & \textbf{Episodes ($N$)} & \textbf{$\Delta$ SR (pp)} & \textbf{95\% Bootstrap CI} & \textbf{Paired W/L} & \textbf{Exact McNemar ($p_{\mathrm{1s}}$ / $p_{\mathrm{2s}}$)} \\
\midrule
\rowcolor{solverApp}\textsc{GR00T-3B} Target-$4$ (G4, 3s) & \textsc{SOLVER} vs.\ Base $\theta_0$ & $240$ & $\mathbf{+12.08}$ & $[+5.83, +18.33]$ & $46 / 17$ & $1.68\!\times\!10^{-4}$ / $3.37\!\times\!10^{-4}$ \\
\rowcolor{solverApp}\textsc{GR00T-3B} Target-$4$ (G4, 3s) & \textsc{SOLVER} vs.\ \textsc{ReST+PCGrad} & $240$ & $\mathbf{+20.83}$ & $[+14.58, +27.08]$ & $59 / 9$ & $<10^{-9}$ / $<10^{-9}$ \\
\rowcolor{solverApp}\textsc{GR00T-3B} Target-$4$ (G4, 3s) & \textsc{SOLVER} vs.\ \textsc{ReST} & $240$ & $\mathbf{+28.75}$ & $[+22.08, +35.42]$ & $78 / 9$ & $<10^{-13}$ / $<10^{-13}$ \\
\midrule
\rowcolor{solverApp}\textsc{GR00T-3B} Full $10$-Task (G4) & \textsc{SOLVER} vs.\ Base $\theta_0$ & $200$ & $\mathbf{+5.50}$ & $[+0.50, +11.00]$ & $21 / 10$ & $0.0354$ / $0.0708$ \\
\textsc{GR00T-3B} Full $10$-Task (G4) & \textsc{SimpleVLA-RL} vs.\ Base $\theta_0$ & $200$ & $-5.50$ & $[-12.00, +0.50]$ & $15 / 26$ & $0.9702$ / $0.1173$ \\
\textsc{GR00T-3B} Full $10$-Task (G4) & \textsc{ConSFT} vs.\ Base $\theta_0$ & $200$ & $-18.50$ & $[-26.00, -11.00]$ & $14 / 51$ & $1.0000$ / $4.5\!\times\!10^{-6}$ \\
\textsc{GR00T-3B} Full $10$-Task (G4) & \textsc{ReST} vs.\ Base $\theta_0$ & $200$ & $-23.50$ & $[-30.00, -17.00]$ & $6 / 53$ & $1.0000$ / $<10^{-9}$ \\
\textsc{GR00T-3B} Full $10$-Task (G4) & \textsc{ReST+PCGrad} vs.\ Base $\theta_0$ & $200$ & $-25.00$ & $[-33.00, -17.00]$ & $14 / 64$ & $1.0000$ / $<10^{-8}$ \\
\midrule
\rowcolor{solverApp}$\pi_{0.5}$ $3$-Task \textsc{LIBERO} (G2, 3s) & \textsc{SOLVER} vs.\ Base $\theta_0$ & $240$ & $\mathbf{+42.50}$ & $[+35.00, +50.00]$ & $115 / 13$ & $<10^{-21}$ / $<10^{-20}$ \\
\rowcolor{solverApp}$\pi_{0.5}$ $3$-Task \textsc{LIBERO} (G2, 3s) & \textsc{SOLVER} vs.\ \textsc{SimpleVLA-RL} & $240$ & $\mathbf{+32.08}$ & $[+23.75, +40.42]$ & $103 / 26$ & $2.4\!\times\!10^{-12}$ / $4.9\!\times\!10^{-12}$ \\
\rowcolor{solverApp}$\pi_{0.5}$ $3$-Task \textsc{LIBERO} (G2, 3s) & \textsc{SOLVER} vs.\ w/o Failure Repulsion & $240$ & $\mathbf{+11.67}$ & $[+3.75, +19.58]$ & $62 / 34$ & $0.0028$ / $0.0056$ \\
\rowcolor{solverApp}$\pi_{0.5}$ $3$-Task \textsc{LIBERO} (G2, 3s) & \textsc{SOLVER} vs.\ \textsc{ReST+PCGrad} & $240$ & $\mathbf{+9.58}$ & $[+1.67, +17.50]$ & $56 / 33$ & $0.0096$ / $0.0192$ \\
\rowcolor{solverApp}$\pi_{0.5}$ $3$-Task \textsc{LIBERO} (G2, 3s) & \textsc{SOLVER} vs.\ \textsc{ConSFT} & $240$ & $\mathbf{+7.50}$ & $[-0.42, +15.42]$ & $59 / 41$ & $0.0443$ / $0.0886$ \\
\rowcolor{solverApp}$\pi_{0.5}$ $10$-Task \textsc{LIBERO} (G2, 3s) & \textsc{SOLVER} vs.\ Base $\theta_0$ & $660$ & $\mathbf{+20.30}$ & $[+15.91, +24.70]$ & $193 / 59$ & $4.3\!\times\!10^{-18}$ / $8.5\!\times\!10^{-18}$ \\
\rowcolor{solverApp}$\pi_{0.5}$ $10$-Task \textsc{LIBERO} (G2, 3s) & \textsc{SOLVER} vs.\ \textsc{ReST+PCGrad} & $660$ & $\mathbf{+4.55}$ & $[+0.30, +8.79]$ & $117 / 87$ & $0.0210$ / $0.0421$ \\
\rowcolor{solverApp}$\pi_{0.5}$ $10$-Task T38 (G2, 3s) & \textsc{SOLVER} vs.\ \textsc{SimpleVLA-RL} & $120$ & $\mathbf{+37.50}$ & $[+25.00, +49.17]$ & $58 / 13$ & $3.1\!\times\!10^{-8}$ / $6.3\!\times\!10^{-8}$ \\
\rowcolor{solverApp}\textsc{RoboTwin~2.0} $14$-DoF (G2, 3s) & \textsc{SOLVER} vs.\ Base $\theta_0$ & $210$ & $\mathbf{+9.52}$ & $[+3.81, +15.24]$ & $31 / 11$ & $0.0014$ / $0.0029$ \\
\rowcolor{solverApp}\textsc{LIBERO-PRO} $10$-Task (0-Shot) & \textsc{SOLVER} vs.\ Base $\theta_0$ & $144$ & $\mathbf{+4.86}$ & $[+1.39, +9.03]$ & $8 / 1$ & $0.0195$ / $0.0391$ \\
\bottomrule
\end{tabular}}}
\vspace{-4pt}
\end{table}

\begin{table}[!ht]
\centering
\caption{\textbf{Per-task unseen success rate breakdowns across $\pi_{0.5}$ $10$-task \textsc{LIBERO}, $450$M \textsc{SmolVLA} \textsc{RoboCasa365}, and $14$-DoF \textsc{RoboTwin~2.0}.} Bold highlights the highest per-task accuracy in each column (*Core anchor \texttt{libero\_90:38}, $N{=}40$; all other nine tasks in Panel~A use $N{=}20$).}
\label{tab:app_per_task_suites}
\vspace{1pt}
{\scriptsize
\setlength{\tabcolsep}{3.0pt}
\renewcommand{\arraystretch}{0.80}
\resizebox{\textwidth}{!}{%
\begin{tabular}{@{}l c c c c c c c c c c c@{}}
\toprule
\multicolumn{12}{@{}l}{\textit{\textbf{A.} $\pi_{0.5}$ $10$-Task \textsc{LIBERO} ($N{=}220$, S1; $3$-seed mean $46.21\%\pm 2.05\%$): \textsc{SOLVER} Per-Task Progression ($\theta_0 \to \theta_1 \to \theta_2$, \%)}} \\
\textbf{Gen.} & \texttt{L90:38*} & \texttt{L90:59} & \texttt{L90:60} & \texttt{L90:63} & \texttt{L90:64} & \texttt{G-OOD:00} & \texttt{G-OOD:03} & \texttt{G-OOD:07} & \texttt{G-OOD:08} & \texttt{S-OOD:08} & \textbf{Micro / Macro} \\
\midrule
Base $\theta_0$ & $32.5$ & $20.0$ & $40.0$ & $5.0$ & $\mathbf{65.0}$ & $15.0$ & $15.0$ & $30.0$ & $15.0$ & $15.0$ & $25.91\%$ / $25.25\%$ \\
\textsc{SOLVER} $\theta_1$ & $\mathbf{72.5}$ & $50.0$ & $70.0$ & $10.0$ & $25.0$ & $25.0$ & $\mathbf{30.0}$ & $\mathbf{35.0}$ & $10.0$ & $50.0$ & $40.91\%$ / $37.75\%$ \\
\rowcolor{solverApp}\textbf{\textsc{SOLVER} $\theta_2$} & $65.0$ & $\mathbf{70.0}$ & $\mathbf{80.0}$ & $\mathbf{25.0}$ & $40.0$ & $\mathbf{40.0}$ & $25.0$ & $\mathbf{35.0}$ & $\mathbf{25.0}$ & $\mathbf{60.0}$ & $\mathbf{48.18\%}$ / $\mathbf{46.50\%}$ \\
\bottomrule
\end{tabular}}}

\vspace{1pt}
{\scriptsize
\setlength{\tabcolsep}{3.6pt}
\renewcommand{\arraystretch}{0.82}
\resizebox{\textwidth}{!}{%
\begin{tabular}{@{}l c c c c c c c@{}}
\toprule
\multicolumn{8}{@{}l}{\textit{\textbf{B.} $450$M \textsc{SmolVLA} on $12$-DoF Unseen-Kitchen \textsc{RoboCasa365} ($N{=}120$, S1, $20$ eps/task, Gen-$2$ $\theta_2$, \%)}} \\
\textbf{Method} & \texttt{CloseFridge} & \texttt{Kettle} & \texttt{MixerHead} & \texttt{Dishwasher} & \texttt{OpenDrawer} & \texttt{ToasterDoor} & \textbf{Overall (Count)} \\
\midrule
Base $\theta_0$ & $\mathbf{40.0}$ ($8/20$) & $35.0$ ($7/20$) & $\mathbf{50.0}$ ($10/20$) & $5.0$ ($1/20$) & $\mathbf{5.0}$ ($1/20$) & $5.0$ ($1/20$) & $\mathbf{23.33\%}$ ($\mathbf{28/120}$) \\
\textsc{ConSFT} & $0.0$ ($0/20$) & $25.0$ ($5/20$) & $10.0$ ($2/20$) & $0.0$ ($0/20$) & $0.0$ ($0/20$) & $5.0$ ($1/20$) & $6.67\%$ ($8/120$) \\
\textsc{SimpleVLA-RL} & $20.0$ ($4/20$) & $25.0$ ($5/20$) & $15.0$ ($3/20$) & $5.0$ ($1/20$) & $0.0$ ($0/20$) & $\mathbf{10.0}$ ($2/20$) & $12.50\%$ ($15/120$) \\
\rowcolor{solverApp}\textbf{\textsc{SOLVER}} & $35.0$ ($7/20$) & $45.0$ ($9/20$) & $35.0$ ($7/20$) & $5.0$ ($1/20$) & $0.0$ ($0/20$) & $5.0$ ($1/20$) & $20.83\%$ ($25/120$) \\
\quad w/o Failure Repulsion ($w_{\mathrm{neg}}{=}0$) & $35.0$ ($7/20$) & $\mathbf{50.0}$ ($10/20$) & $30.0$ ($6/20$) & $\mathbf{15.0}$ ($3/20$) & $\mathbf{5.0}$ ($1/20$) & $5.0$ ($1/20$) & $\mathbf{23.33\%}$ ($\mathbf{28/120}$) \\
\bottomrule
\end{tabular}}}

\vspace{1pt}
{\scriptsize
\setlength{\tabcolsep}{4.0pt}
\renewcommand{\arraystretch}{0.82}
\resizebox{\textwidth}{!}{%
\begin{tabular}{@{}l c c c c c c@{}}
\toprule
\multicolumn{7}{@{}l}{\textit{\textbf{C.} $3.3$B $\pi_{0.5}$-RT on $14$-DoF Bimanual \textsc{RoboTwin~2.0} (\textsc{SAPIEN~3.0}, $N{=}70$, S1, $14$ eps/task, Gen-$2$ $\theta_2$, \%)}} \\
\textbf{Method} & \texttt{adjust\_bottle} & \texttt{click\_bell} & \texttt{click\_alarmclock} & \texttt{place\_plate} & \texttt{turn\_switch} & \textbf{Overall (Count)} \\
\midrule
Base $\theta_0$ & $0.0$ ($0/14$) & $42.9$ ($6/14$) & $71.4$ ($10/14$) & $\mathbf{7.1}$ ($1/14$) & $14.3$ ($2/14$) & $27.14\%$ ($19/70$) \\
\textsc{ReST + PCGrad} & $0.0$ ($0/14$) & $64.3$ ($9/14$) & $85.7$ ($12/14$) & $0.0$ ($0/14$) & $0.0$ ($0/14$) & $30.00\%$ ($21/70$) \\
\textsc{ReST} & $0.0$ ($0/14$) & $71.4$ ($10/14$) & $85.7$ ($12/14$) & $0.0$ ($0/14$) & $7.1$ ($1/14$) & $32.86\%$ ($23/70$) \\
\textsc{ConSFT} & $0.0$ ($0/14$) & $57.1$ ($8/14$) & $\mathbf{92.9}$ ($13/14$) & $0.0$ ($0/14$) & $21.4$ ($3/14$) & $34.29\%$ ($24/70$) \\
\textsc{SimpleVLA-RL} & $0.0$ ($0/14$) & $71.4$ ($10/14$) & $\mathbf{92.9}$ ($13/14$) & $0.0$ ($0/14$) & $\mathbf{28.6}$ ($4/14$) & $38.57\%$ ($27/70$) \\
\rowcolor{solverApp}\textbf{\textsc{SOLVER}} & $\mathbf{7.1}$ ($1/14$) & $\mathbf{78.6}$ ($11/14$) & $\mathbf{92.9}$ ($13/14$) & $0.0$ ($0/14$) & $21.4$ ($3/14$) & $\mathbf{40.00\%}$ ($\mathbf{28/70}$) \\
\bottomrule
\end{tabular}}}
\vspace{-4pt}
\end{table}

\section{Mechanistic Verification, Compute Efficiency, and Operating Regimes}
\label{app:cross_scale}

\paragraph{Code-Level Mechanistic Reproduction Audit.}
To confirm exact alignment between the theoretical operators in Section~\ref{sec:method} and executed training checkpoints, Table~\ref{tab:app_code_audit} audits the logged Empirical-Bayes statistics ($\hat{p}_g, \lambda_{\mathrm{TR}}^+, w_{\mathrm{rep}}$), Core/Frontier partitions, and Phase-II Polar-Cone KKT feasibility across $10$-task \textsc{LIBERO} and $14$-DoF \textsc{RoboTwin~2.0}. Every partition matches $100\%$ identically, scalar weight discrepancies stay below $5\times 10^{-5}$ ($4$-decimal JSON log rounding), and pre-\texttt{AdamW} Euclidean post-projection inner products satisfy $\min_m \langle g_{\mathrm{null}}^{(m)}, g_{\mathrm{pos}}^\perp \rangle = 0.0$ without violation.

\begin{table}[!ht]
\centering
\caption{\textbf{Code-to-theory mechanistic audit on executed training runs.} Closed-form equations from Section~\ref{sec:method} match logged runtime weights to $<5\times 10^{-5}$ and enforce exact Polar-Cone KKT non-interference.}
\label{tab:app_code_audit}
\vspace{1pt}
{\scriptsize
\setlength{\tabcolsep}{4.5pt}
\renewcommand{\arraystretch}{0.82}
\begin{tabular}{@{}l c c c c c@{}}
\toprule
\textbf{Logged Run / Generation} & \textbf{Max $|\Delta \hat{p}_g|$} & \textbf{Max $|\Delta \lambda_{\mathrm{TR}}^+|$} & \textbf{Max $|\Delta w_{\mathrm{rep}}|$} & \textbf{Core/Frontier Match} & \textbf{Min $\langle g_{\mathrm{null}}^{(m)}, g_{\mathrm{pos}}^\perp \rangle$} \\
\midrule
\rowcolor{solverApp}$\pi_{0.5}$ $10$-Task \textsc{LIBERO} (Gen~1) & $0.0$ & $1.5\times 10^{-5}$ & $4.9\times 10^{-5}$ & Exact (\texttt{libero\_90:38}) & $0.0000$ \\
\rowcolor{solverApp}$\pi_{0.5}$ $10$-Task \textsc{LIBERO} (Gen~2) & $0.0$ & --- & --- & Exact (\texttt{libero\_90:38}) & $0.0000$ \\
\rowcolor{solverApp}$\pi_{0.5}$-RT \textsc{RoboTwin~2.0} (Gen~1) & $4.3\times 10^{-5}$ & $4.2\times 10^{-5}$ & $1.7\times 10^{-5}$ & Exact ($N_{\mathrm{tot}}^+$ exact) & --- \\
\rowcolor{solverApp}$\pi_{0.5}$-RT \textsc{RoboTwin~2.0} (Gen~2) & $4.3\times 10^{-5}$ & $4.4\times 10^{-5}$ & $3.9\times 10^{-5}$ & Exact ($N_{\mathrm{tot}}^+$ exact) & --- \\
\bottomrule
\end{tabular}\par\vspace{1.5pt}
{\scriptsize \textsc{LIBERO} $|\Delta\hat{p}_g|{=}0.0$ compares $4$-decimal-rounded values ($\le 5.0\times 10^{-5}$ unrounded). ``---'' marks fields omitted from offline audit traces (per-task cumulative $N_g^+$ in \textsc{LIBERO} Gen~$2$ \texttt{train\_spec.json}; \texttt{min\_post\_proj\_inner} in \textsc{RoboTwin~2.0} \texttt{train\_meta.json}).}}
\vspace{-4pt}
\end{table}

\paragraph{Compute Overhead and $1.0\times$ Deployment Parity.}
Offline training on dual RTX~3090 GPUs takes $36.0\text{--}39.6$\,min/gen on $3$-task $\pi_{0.5}$ (vs.\ $23.8\text{--}27.6$\,min/gen for \textsc{ReST}) and $85.2\text{--}101.3$\,min/gen on $10$-task $\pi_{0.5}$ (vs.\ $41.3\text{--}43.4$\,min/gen for \textsc{ReST + PCGrad}), a $1.4\text{--}2.3\times$ offline factor dominated by reference-policy velocity-anchor forward passes rather than the dual QP ($<0.1$\,ms/step). Full $2$-generation runs complete in $1.45$\,h on $450$M \textsc{SmolVLA} (\textsc{RoboCasa365}) and $3.55$\,h on $3.3$B $\pi_{0.5}$-RT (\textsc{RoboTwin~2.0}). Because all updates merge into one Action-Expert LoRA, deployment preserves exact $1.0\times$ base VLA latency with zero extra neural modules or VLM verifier calls.

\paragraph{LoRA Rank Sensitivity and $4$-Generation Regime Boundary.}
On $10$-task $\pi_{0.5}$ ($w_{\mathrm{neg}}=0$ consolidation probe, $N=220$, S1, shared $90/220$ Gen-$1$ checkpoint), reducing effective LoRA rank via SVD projection from matched $r=32$ ($39.55\%$, $87/220$) to $r_{\mathrm{eff}}=8$ ($44.09\%$, $97/220$) improves Gen-$2$ generalization by $+4.55$\,pp, confirming low-rank regularization complementarity with velocity anchoring.
Table~\ref{tab:four_gen_boundary} probes $4$ generations ($\theta_0\to\theta_4$, S1, $N=80$) on low-interference $3$-task $\pi_{0.5}$ ($B_r=111$): in this small-task, high-practice regime, cumulative archiving lets \textsc{ReST}/\textsc{PCGrad} climb ($51.25\%$/$63.75\%$ by Gen~$4$) while zero-repulsion ablation ($w_{\mathrm{neg}}=0$) plateaus conservatively at $53.75\%\text{--}55.00\%$ (whereas \textsc{SOLVER} already reaches $66.25\%$ S1 / $63.75\%$ $3$-seed by Gen~$2$). Once task interference ($10$-task), recursion depth ($4$-gen \textsc{GR00T-3B}), or model capacity ($450$M \textsc{SmolVLA}) tightens, both baselines collapse sharply below $\theta_0$ while \textsc{SOLVER} remains stable.

\begin{table}[!t]
\centering
\vspace{-4pt}
\caption{\textbf{Verified $4$-generation ($\theta_0 \to \theta_4$) regime-boundary progression on $\pi_{0.5}$ $3$-task \textsc{LIBERO} ($N=80$, S1).} On a small $3$-task suite with abundant practice ($B_r=111$), cumulative archiving lets \textsc{ReST}/\textsc{PCGrad} climb over $4$ rounds, contrasting with their collapse on $4$-gen \textsc{GR00T-3B}, full $10$-task \textsc{LIBERO-10}, and $450$M \textsc{SmolVLA}.}
\label{tab:four_gen_boundary}
{\scriptsize
\renewcommand{\arraystretch}{0.78}
\begin{tabular}{@{}l c c c c c@{}}
\toprule
\textbf{Method ($\pi_{0.5}$ $3$-Task, S1)} & \textbf{Base $\theta_0$} & \textbf{Gen~1 ($\theta_1$)} & \textbf{Gen~2 ($\theta_2$)} & \textbf{Gen~3 ($\theta_3$)} & \textbf{Gen~4 ($\theta_4$)} \\
\midrule
\rowcolor{solverApp}\textsc{SOLVER} w/o Failure Repulsion ($w_{\mathrm{neg}}{=}0$) & $21.25\%$ & $46.25\%$ & $55.00\%$ & $53.75\%$ & $55.00\%$ \\
\textsc{ReST + PCGrad} & $21.25\%$ & $48.75\%$ & $52.50\%$ & $57.50\%$ & $63.75\%$ \\
\textsc{ReST} & $21.25\%$ & $35.00\%$ & $42.50\%$ & $56.25\%$ & $51.25\%$ \\
\bottomrule
\end{tabular}}
\end{table}

\vspace{-6pt}
\section{Baseline Collapse Taxonomy and Remaining Failure Modes}
\label{app:failures}

\begin{figure}[!ht]
  \centering
  \includegraphics[width=\textwidth]{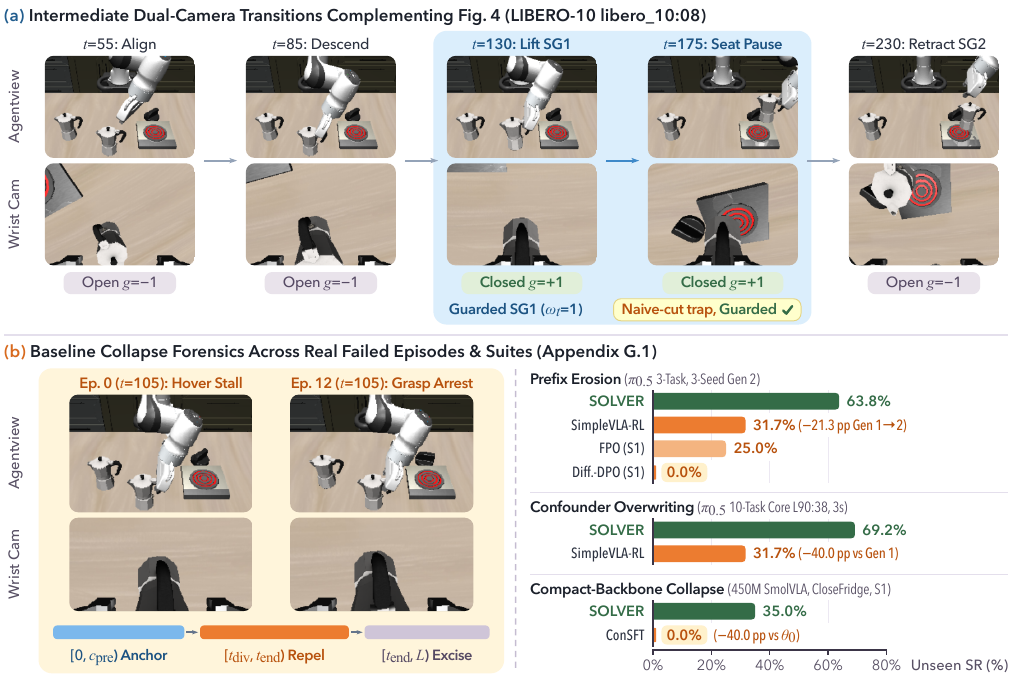}
  \vspace{-8pt}
  \caption{\textbf{Intermediate dual-camera rollout micro-transitions and baseline failure-cliff forensics.} \textbf{(a)}~Five intermediate steps ($t\in\{55, 85, 130, 175, 230\}$) complementing Figure~\ref{fig:qualitative_embodiments}a on \textsc{LIBERO-10} \texttt{libero\_10:08} (\emph{both moka pots on stove}): at $t=175$, the closed gripper ($g=+1$) during burner seating prevents false Subgoal~$1$ truncation. \textbf{(b)}~\emph{Left:} Two Gen-$2$ baseline failure-cliff episodes on \texttt{libero\_90:38} ($t=105$, \emph{Hover Stall} and \emph{Grasp Arrest}) aligned with Operator~1's three-segment Divergence Split (\emph{Anchor} / \emph{Repel} / \emph{Excise}). \emph{Right:} Collapse signatures across three suites (\textsc{SimpleVLA-RL}, \textsc{FPO}, \textsc{Diffusion-DPO}, and \textsc{ConSFT} vs.\ \textsc{SOLVER}).}
  \label{fig:app_failure_forensics}
  \vspace{-6pt}
\end{figure}

\noindent\textbf{G.1 Observed Baseline Failure Modes.}
Paired CRN rollout traces and camera frames (Figures~\ref{fig:qualitative_embodiments}a and~\ref{fig:app_failure_forensics}) expose four baseline collapse modes:
\begin{enumerate}[leftmargin=1.4em,itemsep=0pt,topsep=1pt,parsep=0pt]
    \item \emph{Shared-Prefix Erosion and Gen-$2$ Cliff (\textup{\textsc{SimpleVLA-RL}}, \textup{\textsc{FPO}}, \textup{\textsc{Diffusion-DPO}}):} Broadcasting negative advantages across entire failed trajectories pushes down valid initial approaches and grasps once positive ratios clip at $1+\varepsilon$ (Propositions~\ref{prop:prefix_asymmetry}--\ref{prop:ratchet}; unclipped \textsc{Diffusion-DPO} collapses already in Gen~$1$). Empirically, \textsc{Diffusion-DPO} drops to $0.00\%$ on $3$-task \textsc{LIBERO}, \textsc{FPO} falls to $25.00\%$ (Task~$38$: $5.0\%$), and $3$-seed \textsc{SimpleVLA-RL} drops $-21.25$\,pp ($52.92\%\to 31.67\%$, $68.6\%$ forgetting) by failing mid-grasp at the early cliff in Figure~\ref{fig:qualitative_embodiments}a ($t=95$).
    \item \emph{Subgoal-$1$ Mis-Truncation Without Gripper Guard:} On two-stage \textsc{LIBERO-10} rollouts (e.g., $0$-indexed \texttt{libero\_10:08} \emph{put both moka pots on the stove} in Figures~\ref{fig:qualitative_embodiments}a and~\ref{fig:app_failure_forensics}a, and \texttt{libero\_10:09} \emph{mug in microwave}), end-effector pauses during precision seating resemble hesitation in position space alone; ablating the proprioceptive gripper guard causes a $-5.00$\,pp Gen-$1{\to}2$ Target-$4$ regression ($66.25\% \to 61.25\%$, trailing guarded S1 \textsc{SOLVER} $73.75\%$ by $-12.50$\,pp, with \texttt{libero\_10:09} Gen-$2$ SR dropping from $70\%$ to $40\%$ vs.\ $75\%$ guarded).
    \item \emph{Multi-Task Confounder Overwriting (\textup{\textsc{ReST}}, \textup{\textsc{ReST+PCGrad}}, \textup{\textsc{SimpleVLA-RL}}):} Without velocity anchoring on mastered tasks, Gen-$2$ updates skew toward frontier episodes: on $3$-seed $10$-task \textsc{LIBERO}, \textsc{SimpleVLA-RL} crashes Core \texttt{libero\_90:38} by $-40.0$\,pp ($71.7\%\to 31.7\%\pm 27.4\%$, $0.0\%$ Seed-$2$ wipe vs.\ \textsc{SOLVER} $69.2\%\pm 3.8\%$), and on $4$-gen \textsc{GR00T-3B}, \textsc{ReST+PCGrad} incurs $33.62\%$ Mastered-$6$ fgt.\ ($6.5\times$ \textsc{SOLVER}).\looseness=-1
    \item \emph{Compact-Backbone Catastrophic Collapse ($450$M \textup{\textsc{SmolVLA}}):} Under tight Action-Expert capacity on unseen \textsc{RoboCasa365} kitchens (Table~\ref{tab:app_per_task_suites}B), unregularized updates overwrite pretrained skills---\textsc{ConSFT} collapses \texttt{CloseFridge} ($40.0\%\to 0.0\%$) and \texttt{OpenStandMixerHead} ($50.0\%\to 10.0\%$, $71.43\%$ fgt.), whereas \textsc{SOLVER}'s epistemic shrinkage preserves $35.0\%$ on \texttt{CloseFridge} and advances \texttt{TurnOnElectricKettle} ($35.0\%\to 45.0\%$, $50.0\%$ at $w_{\mathrm{neg}}=0$).\looseness=-1
\end{enumerate}

\noindent\textbf{G.2 Remaining Failure Modes of \textsc{SOLVER}.}
Three residual limitations appear in our per-task breakdowns (Table~\ref{tab:app_per_task_suites}):
(1)~\emph{Mirror-Symmetry Interference:} On $10$-task \textsc{LIBERO}, \textsc{SOLVER} advances $9/10$ tasks ($+5$ to $+50$\,pp) but regresses on \texttt{libero\_90:64} ($65.0\%\to 40.0\%$ S1, $48.3\%$ $3$-seed), the exact left--right mirror of \texttt{libero\_90:63} (\emph{stack right-on-left} vs.\ \emph{left-on-right} bowls), which was not a Gen-$1$ Core anchor.
(2)~\emph{Near-Zero Base Support:} On $14$-DoF \textsc{RoboTwin~2.0} \texttt{place\_container\_plate} (Base $1/14 = 7.1\%$), sparse $1$-shot practice ($B_r=60$ across $5$ tasks) yields insufficient positive trajectories to build a divergence reference, leaving all tested methods at $0/14$ in Gen~$2$.
(3)~\emph{Tight-Capacity Ceiling:} On $450$M \textsc{SmolVLA}, automatic epistemic shrinkage prevents collapse ($19.72\%\pm 1.92\%$ $3$-seed / $20.83\%$ S1 vs.\ $6.67\%\text{--}15.00\%$; $23.33\%$ at $w_{\mathrm{neg}}=0$) without net gain over $\theta_0$ in two $1$-shot rounds.\looseness=-1

\vspace{-6pt}
\section{Reproducibility, Software Assets, and Safety Considerations}
\label{app:reproducibility}

\noindent\textbf{Reproducibility and Artifact Availability.}
All experiments use fixed SHA-$256$ CRN seed pools, logged JSON traces, and deterministic hyperparameters (Tables~\ref{tab:solver_defaults}, \ref{tab:app_benchmark_matrix}); code, seed hashes, and evaluation harnesses will be released openly.\looseness=-1

\noindent\textbf{Third-Party Assets and Licenses.}
Models and simulators follow their licenses: \textsc{MuJoCo}, \textsc{LeRobot}/\textsc{SmolVLA}, and $\pi_{0.5}$/\texttt{openpi} (Apache-2.0); \textsc{SAPIEN~3.0} (MIT/Academic); \textsc{LIBERO}/\textsc{LIBERO-PRO}, \textsc{RoboCasa365}, and \textsc{RoboTwin~2.0} (MIT); and \textsc{GR00T-N1.5-3B} (NVIDIA Open Model License).\looseness=-1

\noindent\textbf{Physical Deployment Safety.}
While \textsc{SOLVER} removes external VLM judges and test-time search, autonomous physical-robot RSI requires workspace collision boundaries, joint torque/velocity limits, force-compliant grippers, and human-monitored E-stop hardware to prevent damage during exploration.\looseness=-1